%% file: main.tex
\documentclass{gtnv} 
\usepackage{hyperref}
\usepackage{url}
\usepackage{booktabs}
\usepackage{adjustbox}     
\usepackage{microtype}
\usepackage{xcolor}
\usepackage{subcaption}
\usepackage[most]{tcolorbox}
\usepackage{wrapfig}
\usepackage[T1]{fontenc}

\input{subtex/package}

\input{subtex/math}

\input{subtex/macro}

\usepackage{multirow}
\usepackage{colortbl}      
\makeatletter\providecommand\insert@pcolumn{\insert@column}\makeatother 

\definecolor{RoyalBlue}{rgb}{0.25, 0.41, 0.88}

\colorlet{myred}{red!85!black}
\newcommand{\cmark}{{\color{mygreen}\ding{51}}}%
\newcommand{\xmark}{{\color{myred}\ding{55}}}%
\newcommand{\tmark}{{\color{myyellow1}$\bm{\triangle}$}}%
\newcommand{\specialcell}[2][c]{%
  \begin{tabular}[#1]{@{}c@{}}#2\end{tabular}}

\newcommand{\specialcelll}[2][l]{%
  \begin{tabular}[#1]{@{}l@{}}#2\end{tabular}}
\usepackage{enumitem} 
\usepackage[capitalise]{cleveref}

\crefname{equation}{}{}
\crefname{figure}{Fig.}{Figs.}
\crefname{section}{Sec.}{Secs.}
\crefname{appendix}{App.}{Apps.}
\crefname{table}{Tab.}{Tabs.}
\crefname{theorem}{Thm.}{Thms.}
\crefname{lemma}{Lem.}{Lems.}
\crefname{assumption}{Assump.}{Assumps.}
\crefname{proposition}{Prop.}{Props.}
\crefname{corollary}{Cor.}{Cors.}
\crefname{definition}{Def.}{Defs.}
\crefname{remark}{Rmk.}{Rmks.}
\theoremstyle{remark}
\crefname{algocf}{Alg.}{Algs.}
\crefname{algorithm}{Alg.}{Algs.}

\usepackage{color,soul}

\usepackage{multirow}
\usepackage{colortbl}      
\definecolor{RoyalBlue}{rgb}{0.25, 0.41, 0.88}

\definecolor{resultbest}{HTML}{CFE3ED}
\definecolor{resultsecond}{HTML}{EDF4F8}
\newcommand{\cellbest}{\cellcolor{resultbest}}

\definecolor{familygray}{HTML}{F2F2F2}
\newcommand{\famrow}{\cellcolor{familygray}}      
\definecolor{oursrow}{HTML}{F3F8FC}
\makeatletter\newcommand{\oursfull}[1]{\multicolumn{#1}{l}{\cellcolor{oursrow}} \\ \noalign{\vskip-\ht\@arstrutbox\vskip-\dp\@arstrutbox}}\makeatother      
\newcommand{\oursband}{& \oursfull{7}}      

\definecolor{resultall}{HTML}{F5DE8C}
\newcommand{\cellfam}{\cellcolor{resultbest}}
\newcommand{\cellall}{\cellcolor{resultall}}
\newcommand{\piold}{\pi_{\mathrm{old}}}
\newcommand{\piref}{\pi_{\mathrm{ref}}}

\newcommand{\pitheta}{\pi_{\theta}}

\newcommand{\vref}{\bm{v}_{\mathrm{ref}}}
\newcommand{\vold}{\bm{v}_{\mathrm{old}}}
\newcommand{\vtgt}{\bm{v}_{\mathrm{tgt}}}
\newcommand{\vtgti}{\bm{v}^{i}_{\mathrm{tgt}}}

\colorlet{citeteal}{blue!60!green}
\hypersetup{citecolor=citeteal,urlcolor=citeteal}
\setcitestyle{authoryear,round,citesep={;},aysep={,},yysep={;}}

\usepackage{tikz}
\usetikzlibrary{positioning}

\usepackage{color,soul}

\usepackage{pifont}
\usepackage{ifsym}
\colorlet{myred}{red!85!black}
\usepackage{enumitem} 
\usepackage[capitalise]{cleveref}

\newcommand{\cL}{\mathcal{L}}

\renewcommand{\E}{\operatorname{\mathbb{E}}}

\newcommand{\normal}{\mathcal{N}}
\newcommand{\unif}{\operatorname{Unif}}
\newcommand{\x}{\bm{x}}
\renewcommand{\v}{\bm{v}}
\newcommand{\I}{\bm{I}}
\newcommand{\zero}{\bm{0}}
\newcommand{\beps}{\bm{\epsilon}}

\DeclareTextFontCommand{\tabbf}{\bfseries}
\AtBeginEnvironment{tabular}{\let\textbf\tabbf}
\AtBeginEnvironment{tabular*}{\let\textbf\tabbf}
\definecolor{ctrain}{HTML}{0C9060}
\definecolor{csg}{HTML}{6048CC}
\definecolor{canchor}{HTML}{2478CC}
\definecolor{cstep}{HTML}{CC5418}
\newcommand{\ctr}[1]{\textcolor{ctrain}{#1}}
\newcommand{\csg}[1]{\textcolor{csg}{#1}}
\newcommand{\can}[1]{\textcolor{canchor}{#1}}
\newcommand{\cst}[1]{\textcolor{cstep}{#1}}
\definecolor{creward}{HTML}{8A4A00}
\definecolor{cforce}{HTML}{B8282E}
\newcommand{\crt}[1]{\textcolor{creward}{#1}}
\newcommand{\caf}[1]{\textcolor{cforce}{#1}}
\newtcolorbox{graythm}{breakable,colback=mygray,colframe=mygray,boxrule=0pt,sharp corners,boxsep=0pt,left=0pt,right=0pt,top=1.5pt,bottom=0pt,before skip=6pt,after skip=6pt}
\theoremstyle{plain}
\newtheorem*{restatedresult}{\restatedname}
\newcommand{\restatedname}{}
\newenvironment{restated}[1]{\renewcommand{\restatedname}{#1}\begin{restatedresult}}{\end{restatedresult}}
\theoremstyle{remark}

\title{A Tale of Two Centers: Understanding and Improving Reward Fine-Tuning of Flow Models}

\author[1]{Jaemoo Choi}
\author[1]{Wei Guo}
\author[1]{Molei Tao}
\author[2]{Arash Vahdat}
\author[2]{Julius Berner}
\author[1]{Yongxin Chen}
\affiliation[1]{Georgia Institute of Technology}
\affiliation[2]{NVIDIA}
\metadata[Project page]{\url{https://jaemoo-choi.github.io/FlowCentering}}

\DeclareRobustCommand{\revblue}[1]{\ifmmode{\color{blue}#1}\else{\color{blue}\hypersetup{linkcolor=blue,citecolor=blue,urlcolor=blue}#1}\fi}
\newcommand{\nbh}{\mathcal{B}^i}
\DeclareRobustCommand{\revred}[1]{\ifmmode{\color{red}#1}\else{\color{red}\hypersetup{linkcolor=red,citecolor=red,urlcolor=red}#1}\fi}

\begin{document}

\abstract{%
    Reward-based fine-tuning has become a central tool for aligning flow models and their distilled few-step counterparts with human preferences and improving their performance on downstream tasks. In practice, it is important to support rollouts with classifier-free guidance (CFG), off-policy rollouts, and few-step models. CFG substantially improves sample quality, off-policy training allows multiple updates on the same samples, and few-step models enable real-time generation. However, the settings that make reward fine-tuning more practical also make it more challenging, since the rollouts are generated by a guided velocity, an earlier policy, or a few large jumps, not by the velocity of the current model. An update computed relative to this velocity can then contain a force unrelated to the reward and destabilize training. To prevent this, the update should move in directions that improve the reward for each sample. Inspired by Score Centering, we formalize this as two desirable properties, namely \emph{offset invariance} and \emph{pointwise reward ascent}. The former requires the expected update at each intermediate state to vanish when the rewards used for it are equal. The latter requires the update to move each sample in a direction that increases its own reward. We develop two methods, \textbf{FlowSFC} and \textbf{FlowSEC}, that satisfy both properties. They improve the sampling policy by \emph{centering} each direction before weighting it by the reward. For FlowSFC, we introduce Sampler marginal vector Field Centering (SFC), which centers the flow-matching target at the marginal vector field of the rollout procedure (the sampler), estimated by an auxiliary model. For FlowSEC, we introduce Sampler Endpoint Centering (SEC), which uses each rollout's endpoint and reward as the center for neighboring rollouts. Without requiring an auxiliary model, FlowSEC satisfies offset invariance by construction and pointwise reward ascent to first order. Interestingly, we show that these two approaches also include various recent methods. Experiments on SD3.5-M and Wan2.1-T2V-1.3B show that both methods train stably with CFG and off-policy rollouts. Furthermore, FlowSEC achieves strong performance on few-step models.
}
\maketitle

\section{Introduction}
Reward-based fine-tuning has become an important approach for aligning diffusion and flow models with human preferences~\citep{wu2023human, xu2023imagereward} and improving their performance on downstream criteria such as subtask accuracy, semantic alignment, visual quality, and motion~\citep{liu2025flow, xue2025dancegrpo, choi2026scaling}. These criteria are equally important for their distilled few-step counterparts, including flow maps~\citep{boffi2024flow, sabour2025align} and students trained via distribution matching distillation (DMD)~\citep{yin2023onestep, yin2024improved}. In this work, we study reward-based fine-tuning of both flow and few-step models in the general setting where we have access to reward values but not their gradients.

\begin{figure}[t]
    \centering
    \includegraphics[width=\linewidth]{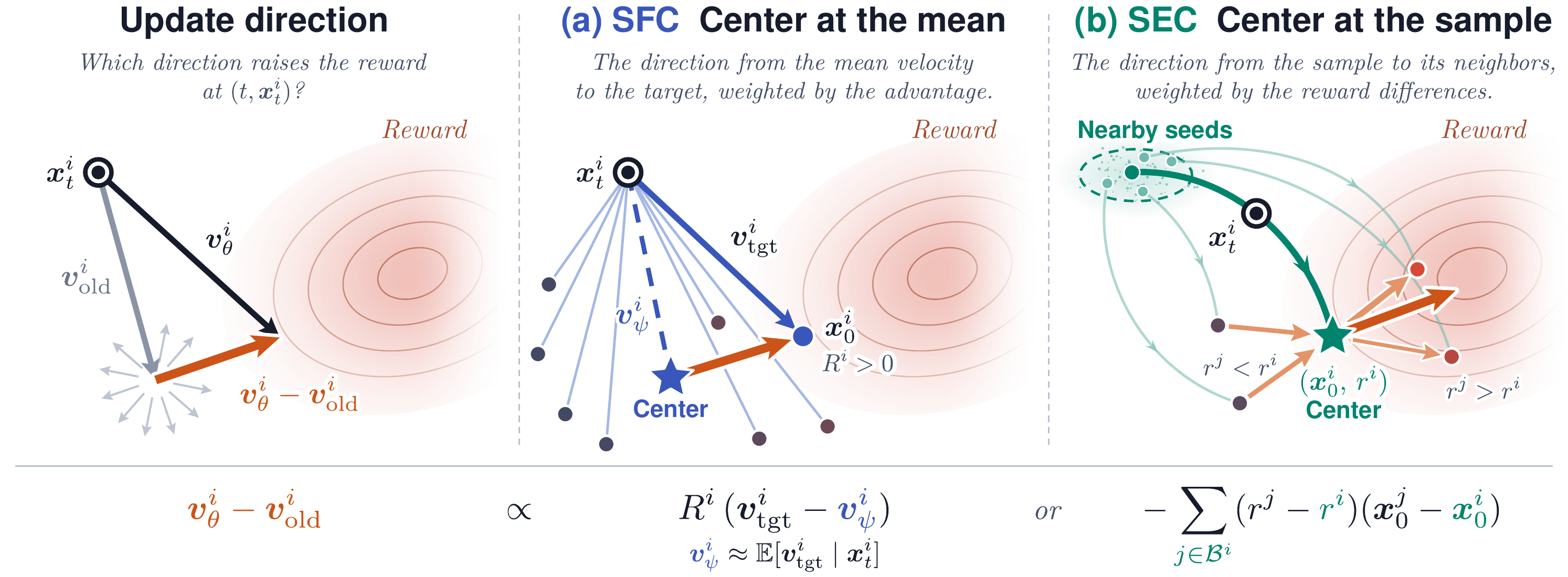}
    \caption{\textbf{Overview of the two types of centering.} \textbf{(a)} SFC centers at the mean endpoint $\bm{x}_t^i-t\bm{v}^i_\psi$ given by the auxiliary velocity. \textbf{(b)} SEC centers at the sample's own endpoint and reward.}
    \label{fig:teaser}
\end{figure}

In real-world applications, it is desirable for reward fine-tuning methods to support \emph{rollouts with classifier-free guidance (CFG)}~\citep{ho2022classifierfree}, \emph{off-policy rollouts}, and \emph{few-step models}. CFG substantially improves sample quality, particularly at the beginning of fine-tuning. Off-policy training allows multiple updates on the same samples and is an important factor for stable training~\citep{zheng2025diffusionnft}. Few-step models enable real-time applications such as streaming video~\citep{huang2025selfforcing} and also reduce the cost of rollouts. Despite their importance, few methods are designed for these settings~\citep[e.g.,][]{liu2026guidancenft, huang2026meanflownft}.

However, the settings that make reward fine-tuning more practical also make it more challenging, since the rollouts do not follow the velocity of the current model. CFG rollouts are generated by a guided velocity, off-policy rollouts by an earlier policy, and few-step rollouts by a few large jumps. An update computed relative to the velocity of the current model can then contain a force unrelated to the reward. Its effect can accumulate and destabilize training when the rollouts are reused.

To prevent this, the update should move in directions that improve the reward for each sample. Inspired by Score Centering~\citep{marek2026score}, we formalize this as two desirable properties, namely \emph{offset invariance} and \emph{pointwise reward ascent}. Offset invariance requires the expected update at each intermediate state $\bm{x}_t$ to remain unchanged under a constant shift in the rewards used for it, since such a shift preserves the relative preferences among samples. In particular, when these rewards are all equal, the expected update should vanish. Pointwise reward ascent requires the update to move each sample in a direction that increases its own reward, and not only the average reward, since different samples may require different directions.

We develop two methods, \textbf{FlowSFC} and \textbf{FlowSEC}, that satisfy both properties. They improve the sampling policy by \emph{centering} each direction before weighting it by the reward. For FlowSFC, we introduce Sampler marginal vector Field Centering (SFC), which centers the flow-matching target at its conditional mean given the intermediate state $\bm{x}_t$. As illustrated in \cref{fig:teaser}, this conditional mean defines the marginal vector field, which an auxiliary model learns from the samples of the rollout procedure (the sampler). For FlowSEC, we introduce Sampler Endpoint Centering (SEC), which uses each rollout's endpoint $\bm{x}_0$ and reward as the center for neighboring rollouts, obtained from nearby initial noises. This centering yields an update direction specific to each sample. Without requiring an auxiliary model, FlowSEC satisfies offset invariance by construction and pointwise reward ascent to first order. Interestingly, we show that these two approaches also include various recent methods~\citep{anonymous2026flowtrpo, liu2026guidancenft, wan2026diffusionart}.

We evaluate these methods along four axes, namely reward performance, efficiency, diversity, and stability, on the text-to-image (T2I) OCR task with Stable Diffusion 3.5-Medium (SD3.5-M)~\citep{esser2024scaling} and on text-to-video (T2V) generation with Wan2.1-T2V-1.3B~\citep{wan2025wan}. Overall, our \textbf{main contributions} are as follows.
\begin{itemize}[leftmargin=*]
    \item We formalize two desirable properties of the update, namely offset invariance and pointwise reward ascent. We develop two centering methods, FlowSFC and FlowSEC, that satisfy both properties.
    \item We unify recent reward fine-tuning methods in the form of the SFC and SEC losses. This unified view identifies the center as a principal design choice and reveals how it affects both properties.
    \item We demonstrate that both methods train stably with CFG and off-policy rollouts. FlowSEC also performs well on few-step models. Moreover, it trains efficiently without an auxiliary model and helps preserve sample diversity.
\end{itemize}

\section{Background}\label{sec:background}

\subsection{Flow Models and Distilled Few-Step Models}
\paragraph{Flow matching models}
Diffusion and flow-based models~\citep{song2020score, lipman2023flow, albergo2023stochastic, liu2023flow} learn a data distribution $\pdata$ on $\R^{d}$. Given clean data $\x_0\sim\pdata$ and independent noise $\beps\sim\normal(\zero,\I)$, they define the interpolation $\x_t=(1-t)\x_0+t\beps$ at time $t\in[0,1]$, or equivalently $\x_t\mid\x_0\sim\normal\big((1-t)\x_0,t^2\I\big)$. A network with parameters $\theta$ learns a velocity field $\vtheta(\x_t,t)$ through the regression $\min_\theta\E_{t,\x_0,\beps}\big[\|\vtheta(\x_t,t)-\vtgt\|_2^2\big]$, where $t\sim\unif(0,1)$ and $\vtgt:=\beps-\x_0$ is the time derivative of the interpolation. At each state $\x_t$, the minimizer is the \emph{marginal vector field} of flow matching, $\E_{\pdata}[\vtgt\mid\x_t]$~\citep{lipman2023flow}. To generate samples, one simulates the ODE $\dot\x_t=\vtheta(\x_t,t)$ from $\x_1\sim\normal(\zero,\I)$ at $t=1$ to $\x_0$ at $t=0$.

\paragraph{Classifier-free guidance}
Let $c$ be the conditional input, such as a text prompt. Instead of the conditional velocity $\vtheta(\x_t,t,c)$, conditional models are commonly sampled with the guided velocity~\citep{ho2022classifierfree}
{\setlength{\abovedisplayskip}{3pt}\setlength{\belowdisplayskip}{3pt}%
\begin{align}\label{eq:cfg}
\bm{v}^w_\theta(\x_t,t,c)=\vtheta(\x_t,t,\varnothing)+w\big(\vtheta(\x_t,t,c)-\vtheta(\x_t,t,\varnothing)\big),
\end{align}}%
where $\varnothing$ is an empty or negative prompt and $\vtheta(\x_t,t,\varnothing)$ is the unconditional velocity. A superscript $w$ on a velocity denotes this guidance with scale $w$. For the sampling policy $\piold$ with velocity $\vold$, introduced in the next subsection, $\pi^w_{\mathrm{old}}$ is the distribution of the samples generated with $\bm{v}^w_{\mathrm{old}}$. Hereafter we omit the conditional input. A velocity written $\vtheta(\x_t,t)$ denotes the conditional velocity $\vtheta(\x_t,t,c)$, and $\bm{v}^w_\theta(\x_t,t)$ denotes the guided velocity. The unconditional velocity is written only with $\varnothing$.

\paragraph{Flow maps}
A flow map predicts the solution of the sampling ODE between two times in one evaluation~\citep{boffi2024flow, boffi2025how, geng2025mean, sabour2025align}. It is parameterized as
{\setlength{\abovedisplayskip}{3pt}\setlength{\belowdisplayskip}{3pt}%
\begin{align}\label{eq:flowmap}
\bm{f}_\theta(\x_t,t,s)=\x_t+(s-t)\,\bm{F}_\theta(\x_t,t,s),
\end{align}}%
where $s\le t$ is the target time and $\bm{F}_\theta(\x_t,t,s)$ is the predicted average velocity of the ODE between $t$ and $s$. Its diagonal is the velocity, $\bm{F}_\theta(\x_t,t,t)=\vtheta(\x_t,t)$, and the map is consistent if $\bm{f}_\theta(\bm{f}_\theta(\x_t,t,u),u,s)=\bm{f}_\theta(\x_t,t,s)$ for every $s\le u\le t$. We regress the map through
{\setlength{\abovedisplayskip}{3pt}\setlength{\belowdisplayskip}{3pt}%
\begin{align}\label{eq:map}
\cL_{\mathrm{map}}=\E_{t,s,\x_t}\Big[\big\|\bm{f}_\theta(\x_t,t,s)-\operatorname{sg}\big[\bm{f}_\theta\big(\x_t-h\,\bm{F}_\theta(\x_t,t,t),\,t-h,\,s\big)\big]\big\|_2^2\Big], \tag{FM}
\end{align}}%
where $\x_t$ is the interpolation above with $t\sim\unif(h,1)$, $s\sim\unif(0,t-h)$, $\operatorname{sg}$ is the stop-gradient operator, and $h>0$ is a small step. After distillation, one evaluation of the map jumps from time $t$ to time $s$ along the learned ODE.

\paragraph{Distribution matching distillation}
A student trained by distribution matching distillation (DMD)~\citep{yin2023onestep, yin2024improved} generates in a few denoising steps and is distilled from a frozen teacher with velocity $\vref$. At a state $\x_t$ visited by the student, it predicts the clean sample $\hat{\bm{x}}_0=\x_t-t\vtheta(\x_t,t)$, where $\vtheta(\x_t,t)$ acts as the average velocity between $t$ and $0$. Distillation descends the KL divergence from the student's distribution to the teacher's~\citep{yin2023onestep}, so that this prediction follows the distribution of $\x_0$. Given the predicted clean sample, the loss is
{\setlength{\abovedisplayskip}{3pt}\setlength{\belowdisplayskip}{3pt}%
\begin{align}\label{eq:dmd}
\cL_{\mathrm{dmd}}=\E_{\x_t,\tau,\beps}\Big[t^2\Big\|\vtheta(\x_t,t)-\operatorname{sg}\Big[\vtheta(\x_t,t)+\frac{\tau}{t\,\mathrm{MAE}}\big(\vref(\bm{x}_\tau,\tau)-\bm{v}_\psi(\bm{x}_\tau,\tau)\big)\Big]\Big\|_2^2\Big], \tag{DMD}
\end{align}}%
where $\bm{x}_\tau=(1-\tau)\hat{\bm{x}}_0+\tau\beps$ is $\hat{\bm{x}}_0$ noised again at a random time $\tau\in(0,1)$ with fresh noise $\beps\sim\normal(\zero,\I)$. The learnable auxiliary velocity $\bm{v}_\psi$ is fit online to the student's samples by flow matching, and $\mathrm{MAE}=\frac{1}{d}\big\|\hat{\bm{x}}_0-\bm{x}_\tau+\tau\vref(\bm{x}_\tau,\tau)\big\|_1$ is the mean absolute error between the clean samples predicted by the student and by the teacher.

\subsection{Reward Fine-Tuning}
\paragraph{Training procedure}
Reward fine-tuning treats a generative model as a policy $\pitheta$ and raises the reward $r$ of its samples. In each iteration, a sampling policy $\piold$ with velocity $\vold$ draws a group of $G$ rollouts for each prompt. A rollout is a run of the sampler from noise at $t=1$ to $t=0$. The endpoint $\bm{x}_0^i$ of the $i$-th rollout receives reward $r^i=r(\bm{x}_0^i)$, and a loss updates $\theta$ for one or more steps at states $\bm{x}_t^i$, taken either along the rollout or by noising $\bm{x}_0^i$ forward. Then $\piold$ is refreshed from the updated model. The rollouts are on-policy when $\piold$ is the model being updated, and off-policy otherwise. Methods differ in the loss and in this choice of states.

\begin{table}[t]
\centering
\caption{\textbf{Desirable properties that each method satisfies.} \tmark{} and $^\dagger$ hold when the auxiliary velocity is exact and without normalization or clipping, and $^\ddagger$ holds to first order. \colorbox{oursrow}{Light blue} rows are our methods.}
\label{tab:analysis}
\small
\setlength{\tabcolsep}{6pt}
\begin{adjustbox}{max width=\textwidth}
\begin{tabular}{l c c c c}
\toprule
Method & Offset invariance & Pointwise reward ascent & Reward gradient not required & Auxiliary model not required \\
\midrule
\multicolumn{5}{l}{\famrow\emph{RVM family}} \\
RVM~{\scriptsize\citep{choi2026scaling}} & \xmark & \xmark & \cmark & \cmark \\
DiffusionNFT~{\scriptsize\citep{zheng2025diffusionnft}} & \xmark & \xmark & \cmark & \cmark \\
RAM~{\scriptsize\citep{bergmeister2026reinforceadjointmatchingscaling}} & \xmark & \xmark & \cmark & \cmark \\
\midrule
\multicolumn{5}{l}{\famrow\emph{Reward-gradient methods}} \\
DiffusionOPSD~{\scriptsize\citep{zhou2026onpolicy}} & \cmark & \cmark$^\ddagger$ & \xmark & \cmark \\
EAM~{\scriptsize\citep{shin2026efficient}} & \cmark & \xmark & \xmark & \cmark \\
\midrule
\multicolumn{5}{l}{\famrow\emph{SFC family}} \\
FlowSRL~{\scriptsize\citep{anonymous2026flowtrpo}} & \tmark & \cmark$^\dagger$ & \cmark & \xmark \\
GuidanceNFT~{\scriptsize\citep{liu2026guidancenft}} & \tmark & \cmark$^\dagger$ & \cmark & \xmark \\
\rowcolor{oursrow} \textbf{FlowSFC} & \tmark & \cmark$^\dagger$ & \cmark & \xmark \\
\midrule
\multicolumn{5}{l}{\famrow\emph{SEC family}} \\
DiffusionART~{\scriptsize\citep{wan2026diffusionart}} & \cmark & \xmark & \cmark & \cmark \\
\rowcolor{oursrow} \textbf{FlowSEC} & \cmark & \cmark$^\ddagger$ & \cmark & \cmark \\
\bottomrule
\end{tabular}
\end{adjustbox}
\end{table}

\paragraph{Reward-based velocity matching (RVM) family}
The methods of the RVM family, namely DiffusionNFT~\citep{zheng2025diffusionnft}, RVM~\citep{choi2026scaling}, AWM~\citep{xue2025advantage}, and RAM~\citep{bergmeister2026reinforceadjointmatchingscaling}, noise the generated samples $\bm{x}_0^{1:G}$ again and minimize losses with the same gradient, up to positive multiplication, as the following loss,
{\setlength{\abovedisplayskip}{3pt}\setlength{\belowdisplayskip}{3pt}%
\begin{align}\label{eq:rvm}
\cL_{\mathrm{rvm}}
=\E_{\bm{x}^{1:G}_0\sim\piold}
\Big[\tfrac{1}{2}\big\|\ctr{\bm{v}^i_\theta}-\csg{\operatorname{sg}\big[\bm{v}^i_\theta+}\cst{R^i\big(\vtgti-\bm{v}^i_{\{\theta~\text{or}~\mathrm{old}\}}\big)}\csg{\big]}\big\|_2^2+\tfrac{\beta(R^i)}{2}\big\|\ctr{\bm{v}^i_\theta}-\csg{\operatorname{sg}\big[}\can{\bm{v}^i_{\mathrm{anc}}}\csg{\big]}\big\|_2^2\Big], \tag{RVM}
\end{align}}%
where $\bm{x}_t^i=(1-t)\bm{x}_0^i+t\bm{\epsilon}^i$ is the forward-noised state of the $i$-th sample, with $\bm{\epsilon}^i\sim\normal(\zero,\I)$, and $\vtgti=\bm{\epsilon}^i-\bm{x}_0^i$ is its flow-matching target. We abbreviate $\bm{v}^i_{\{\theta,\mathrm{old},\mathrm{anc}\}}:=\v_{\{\theta,\mathrm{old},\mathrm{anc}\}}(\bm{x}_t^i,t)$. The weight $R^i$ is the advantage of the $i$-th sample. Unless a method specifies another form, it is the normalized reward $r^i_{\mathrm{grpo}}:=(r^i-\operatorname{mean}(r^{1:G}))/\operatorname{std}(r^{1:G})$ or its clipped form $\operatorname{clip}(\kappa r^i_{\mathrm{grpo}},-1,1)$ with a scale $\kappa>0$. 
The first term moves the velocity toward the flow-matching target in proportion to this advantage. The anchor term regularizes the velocity toward an anchor field $\bm{v}_{\mathrm{anc}}$ with a coefficient $\beta(R^i)$.

\paragraph{Methods using an auxiliary model}
FlowSRL~\citep{anonymous2026flowtrpo} and GuidanceNFT~\citep{liu2026guidancenft} employ an auxiliary velocity $\bm{v}_\psi$, a learnable model fit to the samples of $\piold$ by flow matching,
{\setlength{\abovedisplayskip}{3pt}\setlength{\belowdisplayskip}{3pt}%
\begin{align}\label{eq:fit}
\min_\psi\;\E_{\bm{x}^{1:G}_0\sim\piold}\Big[\big\|\bm{v}_\psi(\bm{x}_t^i,t)-\vtgti\big\|_2^2\Big]
\implies
\bm{v}_{\psi^\star}(\bm{x}_t^i,t)=\E_{\piold}[\vtgti\mid\bm{x}_t^i].
\end{align}}%
They incorporate $\bm{v}_\psi$ into the loss to make reward fine-tuning more stable for flow maps and with CFG, respectively. Instead of the update direction of \cref{eq:rvm}, they use $\cst{R^i\big(\vtgti-\bm{v}_\psi(\bm{x}_t^i,t)\big)}$.

\paragraph{DiffusionART}
DiffusionART~\citep{wan2026diffusionart} takes a different approach. It determines the update direction by comparing the rewards of the endpoints as follows,
{\setlength{\abovedisplayskip}{3pt}\setlength{\belowdisplayskip}{3pt}%
\begin{align}\label{eq:art}
\cL_{\mathrm{art}}=\E_{\bm{x}^{1:G}\sim\piold}\left[\,t\,\Big\|\ctr{\vtheta(\bm{x}_t^i,t)}-\csg{\operatorname{sg}\Big[}\can{\vold(\bm{x}_t^i,t)}\cst{-\frac{\Cov(r,\bm{x}_0)}{\mathrm{RMS}}}\csg{\Big]}\Big\|_2^2\right], \tag{ART}
\end{align}}%
where $\bm{x}^{1:G}$ are the trajectories of the rollouts, $\Cov(r,\bm{x}_0)=\frac{1}{G}\sum_{i=1}^G(r^i-\operatorname{mean}(r^{1:G}))(\x^i_0-\operatorname{mean}(\x_0^{1:G}))$ is the covariance between the reward and the endpoint over the $G$ samples of the prompt, and $\mathrm{RMS}$ is its root mean square over its entries. This loss regresses the velocity at every state $\bm{x}_t^i$ \textit{along the sampling trajectory} toward the direction that moves the endpoint along the covariance.

\section{Two Types of Centering}\label{sec:types}
\paragraph{Motivation}
To support CFG and off-policy rollouts, we consider both the direction and the limit of the reward update. We suggest that the direction should satisfy two desirable properties, \emph{offset invariance} and \emph{pointwise reward ascent}, and that the limit should come from \emph{anchoring} the update at $\vold$.
\begin{itemize}[leftmargin=*]
    \item \textbf{Offset invariance} requires the expected update at a state to be zero when the samples used for the update have the same reward. Otherwise, the update can contain a force unrelated to the reward, which makes the training unstable with these rollouts.
    \item \textbf{Pointwise reward ascent} requires the update to move each sample in a direction that increases its own reward. Otherwise, the update can lower the reward of some samples. Here, a sample is an intermediate state $\bm{x}_t^i$ with the expected reward of its endpoint, or a sampled endpoint $\bm{x}_0^i$ with its reward.
    \item \textbf{Anchoring} keeps the update near $\vold$ when the model is updated several times on the same rollouts. Without it, the repeated updates can make the training unstable.
\end{itemize}
With these considerations in mind, we develop two methods, FlowSFC and FlowSEC, based on two centering strategies, Sampler marginal vector Field Centering (SFC) and Sampler Endpoint Centering (SEC), respectively. Both methods employ centering to achieve the two desirable properties of the update direction and anchoring to control the update magnitude. \Cref{tab:analysis} summarizes the desirable properties of each method.

\subsection{Sampler Marginal Vector Field Centering}\label{sec:sfc}
\paragraph{Sampler Marginal Vector Field Centering (SFC)}
Instead of centering the flow-matching target at the current velocity $\vtheta(\bm{x}_t^i,t)$, as in \cref{eq:rvm}, we center it at the marginal vector field of flow matching for the samples of $\piold$~\citep{lipman2023flow}. We call this \emph{Sampler marginal vector Field Centering} (SFC).
Centering at a velocity $\bm{v}$ means that the advantage $R^i$ multiplies the residual $\vtgti-\bm{v}$, rather than $\vtgti$ itself.
At each state $\bm{x}_t^i$, the marginal vector field is the conditional mean of the flow-matching target given $\bm{x}_t^i$. SFC estimates it by the auxiliary velocity of \cref{eq:fit}, $\bm{v}_\psi(\bm{x}_t^i,t)\approx\E_{\piold}[\vtgti\mid\bm{x}_t^i]$, and regresses $\bm{v}^i_\theta$ toward the anchor plus the advantage-weighted residual,

\graybox{%
{\setlength{\abovedisplayskip}{3pt}\setlength{\belowdisplayskip}{3pt}%
\begin{align}\label{eq:gen}
\cL_{\mathrm{SFC}}=\E_{\bm{x}^{1:G}_0\sim\piold}\Big[\tfrac{1}{2}\big\|\ctr{\bm{v}^i_\theta}-\csg{\operatorname{sg}\big[}\can{\bm{v}^i_{\mathrm{old}}}+\lambda\,\cst{R^i\big(\vtgti-\bm{v}^i_\psi\big)}\csg{\big]}\big\|_2^2\Big], \tag{SFC}
\end{align}}%
}

where $\lambda>0$ is the update strength and $\bm{v}^i_\psi=\bm{v}_\psi(\bm{x}_t^i,t)$. The forward-noised state, the target $\vtgti$, and the superscript $i$ are those following \cref{eq:rvm}.

\paragraph{Decomposition of the reward update}
The loss $\cL_{\mathrm{SFC}}$ averages over all rollouts and noises that pass through the same state. Therefore, its negative functional derivative satisfies
{\setlength{\abovedisplayskip}{3pt}\setlength{\belowdisplayskip}{3pt}%
\begin{align*}
-\frac{\delta\cL_{\mathrm{SFC}}}{\delta\vtheta(\bm{x}_t^i,t)}\propto\lambda\,\cst{\E_{\piold}\big[R^i(\vtgti-\bm{v}_\psi)\mid\bm{x}_t^i\big]}+\can{\vold-\vtheta},
\end{align*}}%
where every velocity is evaluated at $(\bm{x}_t^i,t)$. The first term is the mean of the reward update $\cst{R^i(\vtgti-\bm{v}_\psi)}$, which splits into a covariance and a product of expectations, as in Score Centering~\citep{marek2026score},

\graybox{%
{\setlength{\abovedisplayskip}{3pt}\setlength{\belowdisplayskip}{3pt}%
\begin{align}\label{eq:split}
\cst{\E_{\piold}[R^i(\vtgti-\bm{v}_\psi)\mid\bm{x}_t^i]}=\underbrace{\crt{\Cov_{\piold}(R^i,\vtgti\mid\bm{x}_t^i)}}_{\text{reward term}}+\underbrace{\caf{\E_{\piold}[R^i\mid\bm{x}_t^i](\E_{\piold}[\vtgti\mid\bm{x}_t^i]-\bm{v}_\psi)}}_{\text{additional force}}.
\end{align}}%
}

The reward term alone satisfies the following two properties. The second term can violate both of them, so we call it an \emph{additional force}. Detailed derivation of \cref{eq:split} is in \cref{app:proofs}.

\paragraph{Offset invariance}
The second term of \cref{eq:split} is the conditional mean advantage times the error of the center. It is present at a state whenever $\bm{v}_\psi$ differs from the conditional mean and the mean advantage there is nonzero, even when all rollouts through the state have the same reward. This term does not compare rewards across samples, so it violates offset invariance. The normalization in $r^i_{\mathrm{grpo}}$ does not remove this term, since the advantages average to zero over the group but not given $\bm{x}_t^i$. This term vanishes for every reward if and only if $\bm{v}_\psi(\bm{x}_t^i,t)$ is learned precisely, as \cref{prop:valid} shows.

\paragraph{Pointwise reward ascent}
Along a rollout, the chain rule gives the change in the expected reward of the endpoint,
{\setlength{\abovedisplayskip}{3pt}\setlength{\belowdisplayskip}{3pt}%
\begin{align}\label{eq:desired}
\tfrac{\rd}{\rd t}\E_{\piold}[R^i\mid\bm{x}_t^i]=\partial_t\E_{\piold}[R^i\mid\bm{x}_t^i]+\big\langle\nabla_{\bm{x}_t^i}\E_{\piold}[R^i\mid\bm{x}_t^i],\,\vtheta(\bm{x}_t^i,t)\big\rangle.
\end{align}}%
Only the inner product depends on the velocity. Since sampling decreases $t$, the expected reward rises fastest when the state moves along the gradient $\nabla_{\bm{x}_t^i}\E_{\piold}[R^i\mid\bm{x}_t^i]$, which we call the desirable direction. Pointwise reward ascent requires every state to move in a direction that has a nonnegative inner product with this gradient. When $\bm{v}_\psi$ is the conditional mean, the additional force vanishes and the mean reward update moves the state along this gradient by \cref{eq:fake_grad}. Otherwise, the additional force can move the state against it and lower its expected reward.

\begin{graythm}
\begin{proposition}[Offset invariance and pointwise reward ascent of SFC]\label[proposition]{prop:valid}
Let $R^i$ be a bounded function of the endpoint $\bm{x}_0^i$. The mean reward update of \cref{eq:gen} is offset-invariant, i.e., unchanged by adding a constant to $R^i$, if and only if $\bm{v}_\psi(\bm{x}_t^i,t)=\E_{\piold}[\vtgti\mid\bm{x}_t^i]$ at every state $\bm{x}_t^i$. In this case, for $t\in(0,1)$, the mean reward update of \cref{eq:gen} is a gradient with respect to the state,
{\setlength{\abovedisplayskip}{3pt}\setlength{\belowdisplayskip}{3pt}%
\begin{align}\label{eq:fake_grad}
\cst{\E_{\piold}\big[R^i(\vtgti-\bm{v}_\psi)\mid\bm{x}_t^i\big]}=\crt{\Cov_{\piold}(R^i,\vtgti\mid\bm{x}_t^i)}=-\frac{t}{1-t}\,\nabla_{\bm{x}_t^i}\E_{\piold}\big[R^i\mid\bm{x}_t^i\big],
\end{align}}%
and \cref{eq:gen} satisfies pointwise reward ascent,
{\setlength{\abovedisplayskip}{3pt}\setlength{\belowdisplayskip}{3pt}%
\begin{align}\label{eq:fake_inner}
\big\langle\cst{-\E_{\piold}\big[R^i(\vtgti-\bm{v}_\psi)\mid\bm{x}_t^i\big]},\nabla_{\bm{x}_t^i}\E_{\piold}\big[R^i\mid\bm{x}_t^i\big]\big\rangle=\frac{t}{1-t}\,\big\|\nabla_{\bm{x}_t^i}\E_{\piold}\big[R^i\mid\bm{x}_t^i\big]\big\|_2^2\ge0.
\end{align}}%
\end{proposition}
\end{graythm}

\Cref{app:proofs} derives the desirable direction and proves \cref{prop:valid}.

\begin{remark}[Role of centering]\label{rem:sfc_centering}
Centering at the marginal vector field eliminates the additional force in \cref{eq:split}. The remaining covariance term is invariant to reward shifts, i.e. offset invariance, and induces pointwise gradient ascent on the conditional expected reward by \cref{eq:fake_grad}.
\end{remark}

\begin{remark}[CFG rollouts need their own center]\label{rem:sfc_cfg}
With CFG rollouts, the desired center is the marginal vector field of the samples of $\pi^w_{\mathrm{old}}$, i.e., $\E_{\pi^w_{\mathrm{old}}}[\vtgti\mid\bm{x}_t^i]$. The guided velocity $\vold^w$ in \cref{eq:cfg}, which combines the conditional and unconditional velocities, generates these samples. However, even when both velocities are learned optimally, $\vold^w(\bm{x}_t^i,t)\neq\E_{\pi^w_{\mathrm{old}}}[\vtgti\mid\bm{x}_t^i]$ in general, since a combination of two marginal vector fields need not be a marginal vector field. Consequently, centering at either $\vold$ or $\vold^w$ can introduce the additional force in \cref{eq:split}, compromising both properties.
\end{remark}

\begin{remark}[Off-policy rollouts need a fixed center]\label{rem:sfc_offpolicy}
When the same rollouts are reused for multiple updates, their marginal vector field $\E_{\piold}[\vtgti\mid\bm{x}_t^i]$ remains fixed. After reward fine-tuning, $\vold(\bm{x}_t^i,t)\neq\E_{\piold}[\vtgti\mid\bm{x}_t^i]$ in general, since $\vold$ is not fit to its own samples by flow matching. Moreover, even when $\vold$ equals this field, $\vtheta(\bm{x}_t^i,t)\neq\E_{\piold}[\vtgti\mid\bm{x}_t^i]$ after the first update, since $\vtheta$ changes at every update. Consequently, centering at either $\vtheta$ or $\vold$ can introduce the additional force in \cref{eq:split}, whose effect can accumulate over successive updates and destabilize training.
\end{remark}

In both CFG rollout and off-policy settings, SFC directly estimates the desired center by fitting the auxiliary velocity $\bm{v}_\psi$ to the rollout samples through \cref{eq:fit}.

\paragraph{Anchoring}
The two properties above concern the direction of the reward update. With off-policy rollouts, it is also desirable to control how far the updated model deviates from the sampling policy. Since the rollouts are sampled from $\piold$, the update direction estimated from these rollouts may become less reliable as $\vtheta$ moves farther from $\vold$. To control this deviation, we anchor the regression target of \cref{eq:gen} at $\vold$. For fixed rollouts and auxiliary velocity, the target does not depend on $\vtheta$, so successive updates move $\vtheta(\bm{x}_t^i,t)$ toward the conditional mean of the regression target, $\vold(\bm{x}_t^i,t)+\lambda\,\cst{\E_{\piold}\left[R^i(\vtgti-\bm{v}_\psi)\mid\bm{x}_t^i\right]}$. Thus, $\lambda$ controls the displacement of the regression target from $\vold$.

\subsection{Sampler Endpoint Centering}\label{sec:method}
\paragraph{Motivation}
Although SFC provides a principled approach to reward fine-tuning, its reliance on an auxiliary model introduces two limitations. First, inaccurate estimation of the marginal vector field of the rollouts can introduce the additional force in \cref{eq:split}, potentially destabilizing training. Second, estimating this field requires training an auxiliary model at every iteration, increasing the computational cost of fine-tuning. To address these limitations, we introduce FlowSEC, which constructs the reward update directly from the generated endpoints and their rewards without relying on an auxiliary model.

The key idea of FlowSEC is to construct an update direction for each sample by weighting endpoint differences by the corresponding reward differences. To this end, we first obtain neighboring endpoints for each sample through a localized sampling procedure.

\paragraph{Localized sampling}
Since the ODE sampler maps each initial noise continuously to an endpoint, nearby noises lead to nearby endpoints. Therefore, we generate the neighbors of a sample from initial noises near its own. We split the $G$ samples of a prompt into $G/n$ \emph{noise neighborhoods} of $n$ samples and denote the one that contains the $i$-th sample by $\nbh$. The samples in $\nbh$ share a common noise $\bm{z}_{\nbh}$, and each of them adds its own noise $\bm{\epsilon}^j$,
{\setlength{\abovedisplayskip}{3pt}\setlength{\belowdisplayskip}{3pt}%
\begin{align}\label{eq:noise}
\bm{x}_1^j=\sqrt{1-s^2}\,\bm{z}_{\nbh}+s\,\bm{\epsilon}^j,\qquad j\in\nbh,
\end{align}}%
where $\bm{z}_{\nbh}$ and $\bm{\epsilon}^j$ are drawn independently from $\normal(\zero,\I)$. The parameter $s\in(0,1]$ controls how close the neighbors are. A small $s$ gives similar samples, whereas $s=1$ gives independent samples. For every $s$, each $\bm{x}_1^j$ alone still follows $\normal(\zero,\I)$, so each rollout is an ordinary sample of $\piold$.

\paragraph{Sampler Endpoint Centering (SEC)}
As illustrated in \cref{fig:teaser}(b), FlowSEC moves each endpoint $\bm{x}_0^i$ toward its neighbors with higher rewards and away from its neighbors with lower rewards. To this end, it weights the difference $\bm{x}_0^j-\bm{x}_0^i$ to each neighbor by the reward difference $r^j-r^i$ and averages over the neighborhood to obtain the update direction. Both differences subtract the sample itself, so its endpoint $\bm{x}_0^i$ and reward $r^i$ are the center. We call this centering \emph{Sampler Endpoint Centering} (SEC) and define the FlowSEC loss as

\graybox{%
{\setlength{\abovedisplayskip}{3pt}\setlength{\belowdisplayskip}{3pt}%
\begin{align}
\cL_{\mathrm{SEC}}=\E_{\bm{x}^{1:G}\sim\piold}\Big[t\Big\|\ctr{\vtheta(\bm{x}_t^i,t)}-\csg{\operatorname{sg}\Big[}\can{\vold(\bm{x}_t^i,t)}\cst{-\tfrac{\lambda}{n\,\mathrm{RMS}}\sum_{j\in\nbh}(r^j-r^i)(\bm{x}_0^j-\bm{x}_0^i)}\csg{\Big]}\Big\|_2^2\Big],\label{eq:target}\tag{SEC}
\end{align}}%
}

where $\bm{x}^{1:G}$ are the ODE trajectories of $\piold$ from the initial noises in \cref{eq:noise}, $\bm{x}_t^i$ is the state of the $i$-th trajectory at time $t$, and $\lambda>0$ is the update strength. $\mathrm{RMS}$ is the root mean square, over all coordinates and all $G$ samples of the prompt, of the averaged direction $\frac1n\sum_{j\in\nbh}(r^j-r^i)(\bm{x}_0^j-\bm{x}_0^i)$.

\paragraph{Offset invariance}
Up to a positive factor, the negative functional derivative for a given neighborhood satisfies
{\setlength{\abovedisplayskip}{3pt}\setlength{\belowdisplayskip}{3pt}%
\begin{align*}
-\frac{\delta\cL_{\mathrm{SEC}}}{\delta\vtheta(\bm{x}_t^i,t)}\propto\cst{-\tfrac{\lambda}{n\,\mathrm{RMS}}\sum_{j\in\nbh}(r^j-r^i)(\bm{x}_0^j-\bm{x}_0^i)}+\can{\big(\vold(\bm{x}_t^i,t)-\vtheta(\bm{x}_t^i,t)\big)}.
\end{align*}}%
Since the rewards enter the update only through their pairwise differences, adding a constant to all rewards in a neighborhood leaves the update unchanged. Moreover, when all samples in a neighborhood have the same reward, the corresponding reward update vanishes. Thus, FlowSEC satisfies offset invariance by construction. Notably, the update is formed from the endpoints and rewards alone, so FlowSEC does not train an auxiliary model and does not incur the additional force of an inexact center.

\paragraph{Pointwise reward ascent}
FlowSEC computes its update direction at the endpoint $\bm{x}_0^i$ and applies it to every state $\bm{x}_t^i$ along the trajectory. We assume that a direction that increases the reward of the endpoint is also an ascent direction for the states that lead to it. Under this assumption, we examine pointwise reward ascent at the endpoint. The average of the weighted endpoint differences in \cref{eq:target} is an ascent direction to first order, since it is the reward gradient multiplied by a positive semidefinite matrix,

\graybox{%
{\setlength{\abovedisplayskip}{3pt}\setlength{\belowdisplayskip}{3pt}%
\begin{align}
\cst{\bm{d}^i:=\bm{M}^i\,\nabla r(\bm{x}_0^i)}\approx\frac{1}{n}\sum_{j\in\nbh}(r^j-r^i)(\bm{x}_0^j-\bm{x}_0^i),\label{eq:local}
\end{align}}%
}

where $\bm{M}^i=\tfrac{1}{n}\sum_{j\in\nbh}(\bm{x}_0^j-\bm{x}_0^i)(\bm{x}_0^j-\bm{x}_0^i)^\top$. The inner product of $\bm{d}^i$ with the reward gradient at this endpoint is nonnegative,
{\setlength{\abovedisplayskip}{3pt}\setlength{\belowdisplayskip}{3pt}\setlength{\abovedisplayshortskip}{3pt}\setlength{\belowdisplayshortskip}{3pt}%
\begin{align}\label{eq:regain_ascent}
\big\langle\cst{\bm{d}^i},\nabla r(\bm{x}_0^i)\big\rangle=\frac{1}{n}\sum_{j\in\nbh}\big(\nabla r(\bm{x}_0^i)^\top(\bm{x}_0^j-\bm{x}_0^i)\big)^2\ge0.
\end{align}}%
Therefore, FlowSEC satisfies pointwise reward ascent at each sampled endpoint to first order. As shown in \cref{app:proofs}, the error of \cref{eq:local} is small when the neighboring endpoints are close, which motivates the localized sampling in \cref{eq:noise}. The analysis assumes a differentiable reward, whereas FlowSEC uses only reward values.

\paragraph{Anchoring}
As in \cref{sec:sfc}, we anchor the regression target of \cref{eq:target} at $\vold$. Since the update direction is divided by its RMS, the target lies at a root mean square distance of $\lambda$ from $\vold$ over the samples of each prompt. \Cref{app:losses} gives the details.

\subsection{Few-Step Models}\label{sec:fewstep}
\paragraph{Motivation}
Few-step models distilled from diffusion models are widely used, since they generate a sample in a few network evaluations~\citep{yin2024improved, ge2025senseflow, sabour2025align}. Real-time applications such as streaming video generation also rely on them~\citep{huang2025selfforcing}. Moreover, sampling the rollouts with the few-step model itself makes reward fine-tuning substantially more efficient, since each rollout takes only a few network evaluations. To fine-tune a few-step model, we add the reward fine-tuning loss $\cL\in\{\cL_{\mathrm{SFC}},\cL_{\mathrm{SEC}}\}$ to the distillation loss weighted by $\beta>0$, i.e. $\cL+\beta\cL_{\{\mathrm{map}, \mathrm{dmd}\}}$ for a flow map and for a DMD student, respectively.
\paragraph{Flow maps}
The reward fine-tuning loss $\cL$ updates the instantaneous velocity $\vtheta(\x_t,t)=\bm{F}_\theta(\x_t,t,t)$ to increase the expected reward of the generated samples. The consistency loss $\cL_{\mathrm{map}}$ in \cref{eq:map} trains the jumps $\bm{f}_\theta(\x_t,t,s)$ with $s<t$ to follow the trajectories of the updated velocity field.

\paragraph{DMD students}
While DMD trains a few-step student to match the distribution of a pretrained teacher, the teacher does not necessarily assign higher probability to samples with higher rewards. Therefore, we use the reward fine-tuning loss $\cL$ to favor such samples while retaining $\cL_{\mathrm{dmd}}$ to regularize the student's distribution toward that of the teacher. This combination is motivated by reward maximization with a KL penalty relative to the teacher distribution~\citep{jiang2025distribution,huang2026reinforcing}. Unlike the velocity $\vold$ of the sampling policy, which is refreshed throughout fine-tuning, the teacher velocity $\vref$ remains fixed. Thus, the DMD loss discourages the student's distribution from drifting away from the teacher's over successive updates.

\paragraph{Benefit of centering}
Under the assumptions of \cref{prop:valid} and \cref{sec:method}, centering helps the model update in a reward ascent direction, and the reward update vanishes when the rewards express no preference among samples. This matters for few-step models. Their rollouts are generated by a few large jumps, so $\vold$ is in general not their marginal vector field. Centering at it can introduce the additional force in \cref{eq:split}, which would also change the jump target in \cref{eq:map} or the clean-sample prediction $\hat{\bm{x}}_0=\x_t-t\vtheta(\x_t,t)$ in \cref{eq:dmd}. For a DMD student, FlowSEC moves this prediction directly along the update direction.

\section{Analysis of Existing Losses}\label{sec:analysis}

\subsection{RVM Family and Sampler Marginal Vector Field Centering}\label{sec:simple}
We express the gradients of RVM, DiffusionNFT, FlowSRL, and GuidanceNFT in terms of \cref{eq:gen} to identify how each method centers the flow-matching target. We retain each method's $R^i$, including any reward clipping. We omit FlowSRL's target clipping $\operatorname{clip}_\rho$ and the per-sample loss normalization in RVM, DiffusionNFT, and GuidanceNFT. \Cref{tab:losses} summarizes the losses, and \cref{app:losses} gives the full objectives.

\begin{table}[t]
\centering
\caption{\textbf{Reward fine-tuning losses.} Each loss is written as a regression with the same gradient, without the normalization, clipping, and regularization terms of \cref{app:losses}. Colors mark the \ctr{trainable} velocity, the \csg{stop-gradient}, the \can{anchor}, and the \cst{update direction}.}
\label{tab:losses}
\small
\setlength{\tabcolsep}{6pt}
\renewcommand{\arraystretch}{1.55}
\begin{adjustbox}{max width=\textwidth}
\begin{tabular}{l l l}
\toprule
Family & Loss & Methods \\
\midrule
RVM family & $\tfrac12\,\big\|\ctr{\bm{v}^i_\theta}-\csg{\operatorname{sg}\big[}\can{\bm{v}^i_{\mathrm{anc}}}+\cst{\lambda R^i(\vtgti-\bm{v}^i_{\{\theta~\text{or}~\mathrm{old}\}})}\csg{\big]}\big\|_2^2$ & \specialcelll{RVM~{\scriptsize\citep{choi2026scaling}}, DiffusionNFT~{\scriptsize\citep{zheng2025diffusionnft}},\\RAM~{\scriptsize\citep{bergmeister2026reinforceadjointmatchingscaling}}, AWM~{\scriptsize\citep{xue2025advantage}}} \\
\midrule
SFC family & $\tfrac12\,\big\|\ctr{\bm{v}^i_\theta}-\csg{\operatorname{sg}\big[}\can{\bm{v}^i_{\mathrm{old}}}+\lambda\,\cst{R^i(\vtgti-\bm{v}^i_\psi)}\csg{\big]}\big\|_2^2$ & \specialcelll{FlowSRL~{\scriptsize\citep{anonymous2026flowtrpo}}, GuidanceNFT~{\scriptsize\citep{liu2026guidancenft}},\\\textbf{FlowSFC (Ours)}} \\
\midrule
\multirow{2}{*}{SEC family} & $t\,\big\|\ctr{\bm{v}^i_\theta}-\csg{\operatorname{sg}\big[}\can{\bm{v}^i_{\mathrm{old}}}\cst{-\Cov(r,\bm{x}_0)/\mathrm{RMS}}\csg{\big]}\big\|_2^2$ & DiffusionART~{\scriptsize\citep{wan2026diffusionart}} \\
 & $t\,\big\|\ctr{\bm{v}^i_\theta}-\csg{\operatorname{sg}\big[}\can{\bm{v}^i_{\mathrm{old}}}\cst{-\frac{\lambda}{n\,\mathrm{RMS}}\sum_{j\in\nbh}(r^j-r^i)(\bm{x}_0^j-\bm{x}_0^i)}\csg{\big]}\big\|_2^2$ & \textbf{FlowSEC (Ours)} \\
\bottomrule
\end{tabular}
\end{adjustbox}
\end{table}

\begin{graythm}
\begin{theorem}[Gradient-level unification of the RVM family and SFC]\label[theorem]{thm:one}
Consider derivatives at fixed samples, with $R^i$ and $\bm{v}_\psi$ detached. The negative derivative of \cref{eq:gen} with respect to $\vtheta(\bm{x}_t^i,t)$ is
{\setlength{\abovedisplayskip}{3pt}\setlength{\belowdisplayskip}{3pt}%
\begin{align}\label{eq:gen_grad}
\lambda\underbrace{\cst{R^i\big(\vtgti-\bm{v}_\psi(\bm{x}_t^i,t)\big)}}_{\text{reward update}}+\underbrace{\can{\vold(\bm{x}_t^i,t)-\vtheta(\bm{x}_t^i,t)}}_{\text{regularization}}.
\end{align}}%
In the following settings, \cref{eq:gen} reduces to each method, with the same gradient up to positive multiplication.
\begin{enumerate}[label=(\roman*),widest=iv,leftmargin=*]
    \item \textbf{RVM.} With $R^i=r^i_{\mathrm{grpo}}$, $\bm{v}_\psi=\vtheta$, and $\lambda=1/\beta$, \cref{eq:gen} reduces to RVM, \cref{eq:rvm}, with the anchor field $\bm{v}_{\mathrm{anc}}=\vold$ and the constant anchor coefficient $\beta(R^i)=\beta$.
    \item \textbf{DiffusionNFT.} With $R^i=\operatorname{clip}(\kappa r^i_{\mathrm{grpo}},-1,1)$ for a scale $\kappa>0$, $\bm{v}_\psi=\vold$, and $\lambda=1/\beta$, \cref{eq:gen} reduces to DiffusionNFT with the guidance strength $\beta>0$.
    \item \textbf{FlowSRL.} With $R^i=\operatorname{clip}(\kappa r^i_{\mathrm{grpo}},-1,1)$ and $\bm{v}_\psi$ the auxiliary velocity fit by \cref{eq:fit}, the gradient of \cref{eq:gen} divided by $\lambda$ tends, as $\lambda\to\infty$, to that of FlowSRL without its clipping, that is, with $\rho\to\infty$.
    \item \textbf{GuidanceNFT.} With $R^i=\operatorname{clip}(\kappa r^i_{\mathrm{grpo}},-1,1)$, $\bm{v}_\psi$ the auxiliary velocity fit by \cref{eq:fit}, $\lambda=1/\beta$, and all velocities conditional, \cref{eq:gen} reduces to GuidanceNFT with the guidance strength $\beta>0$.
\end{enumerate}
\end{theorem}
\end{graythm}

Detailed proof is in \cref{app:proofs}.

\paragraph{The SFC family shares one reward update up to normalization}
By \cref{thm:one}, FlowSRL, GuidanceNFT, and FlowSFC share the reward update $\cst{R^i(\vtgti-\bm{v}_\psi)}$. When $\bm{v}_\psi$ solves \cref{eq:fit} exactly, the residual $\vtgti-\bm{v}_\psi$ has zero mean given $\bm{x}_t^i$, and both properties hold by \cref{prop:valid}. In practice, FlowSRL clips its target around $\vref$, GuidanceNFT divides each of its two squared errors by its own mean absolute error, and FlowSFC divides the residual by its mean absolute value, as in \cref{app:losses}. These operations can change the relative contributions of samples at the same state. Consequently, adding a constant to $R^i$ can change the expected reward update, violating offset invariance. Moreover, the modified update does not necessarily satisfy \cref{eq:fake_grad}, so pointwise reward ascent is no longer guaranteed.

\paragraph{The RVM family does not center at the marginal vector field}
Both properties depend on the center that a method subtracts from $\vtgti$. By \cref{prop:valid}, the desired center is the marginal vector field of the rollouts, $\E_{\piold}[\vtgti\mid\bm{x}_t^i]$. However, \cref{thm:one} shows that RVM centers at $\vtheta$ and DiffusionNFT at $\vold$. Neither velocity is fit to the rollouts by flow matching. Although $\vold$ generates the rollouts, it is generally not their marginal vector field after reward fine-tuning, as discussed in \cref{rem:sfc_offpolicy}. The same holds for the guided velocity $\vold^w$ with CFG rollouts, as discussed in \cref{rem:sfc_cfg}. Moreover, $\vtheta$ changes at every update on the same rollouts, while their marginal vector field stays fixed. This mismatch leaves the additional force in \cref{eq:split}, which violates offset invariance and can also violate pointwise reward ascent.

\subsection{Existing Methods of Sampler Endpoint Centering}\label{sec:art}
\begin{figure}[t]
    \centering
    \begin{subfigure}[t]{0.49\textwidth}
        \centering
        \includegraphics[width=\linewidth,trim=0 0 403.4 25,clip]{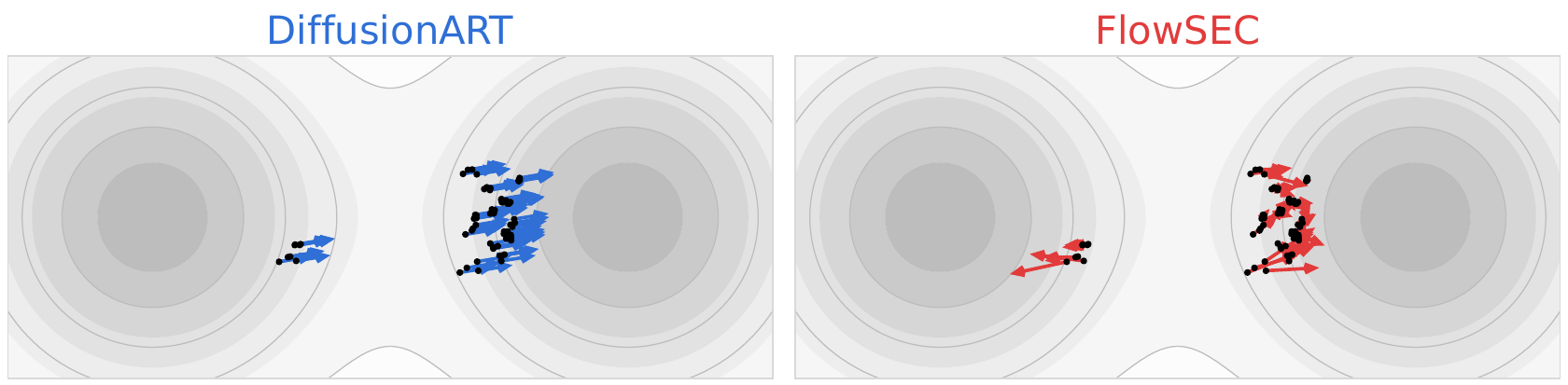}

        \vspace{2pt}
        \includegraphics[width=\linewidth,trim=0 20 0 17,clip]{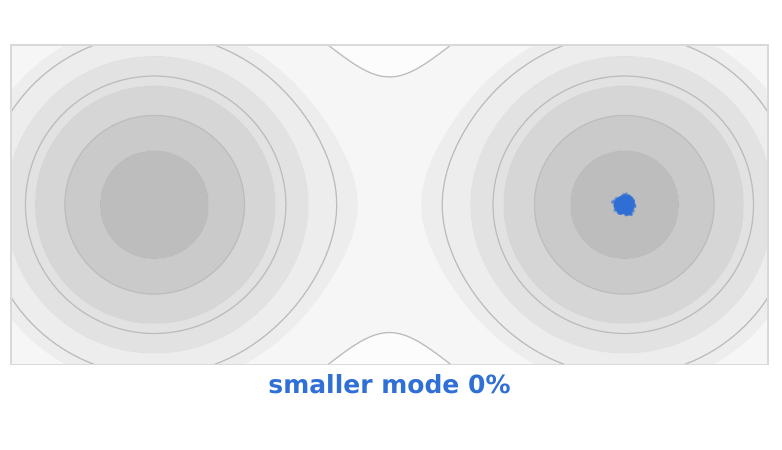}
        \caption{DiffusionART}
    \end{subfigure}
    \hfill
    \begin{subfigure}[t]{0.49\textwidth}
        \centering
        \includegraphics[width=\linewidth,trim=403 0 0 25,clip]{figs/toy/twobump_shift.pdf}

        \vspace{2pt}
        \includegraphics[width=\linewidth,trim=0 20 0 17,clip]{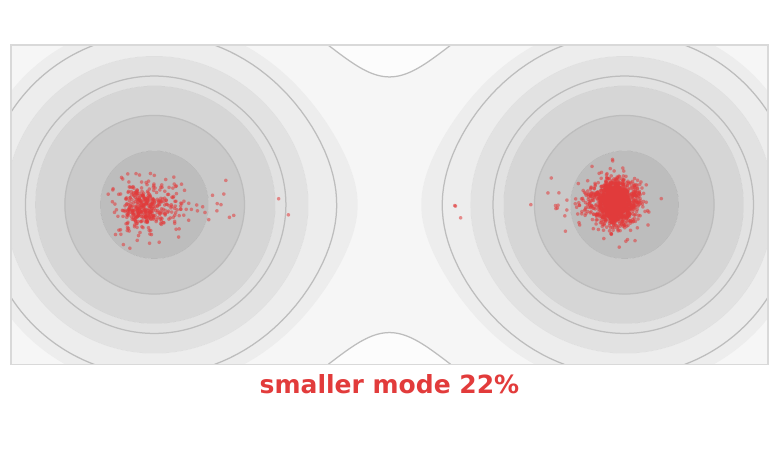}
        \caption{FlowSEC}
    \end{subfigure}
    \caption{\textbf{First update and samples after reward fine-tuning on a toy reward with two bumps.} \textbf{Top}, the first update of each sample. \textbf{Bottom}, the samples after $1{,}000$ iterations, labeled with the share of samples in the smaller mode.}
    \label{fig:twobump}
\end{figure}
\paragraph{DiffusionART centers at the group mean}
DiffusionART belongs to the SEC family, since \cref{eq:art} centers the rewards and endpoints at their means over the $G$ samples of a prompt. The update direction is their covariance $\cst{\Cov(r,\bm{x}_0)}$, which is the same for every sample. As in \cref{sec:method}, we examine this direction at the endpoints.


\paragraph{Offset invariance}
The covariance uses $r^i$ only through its difference from the mean of the group, so it is zero when the samples of the group have the same reward. Therefore, DiffusionART is offset-invariant.

\paragraph{DiffusionART does not satisfy pointwise reward ascent}
Pointwise reward ascent requires the update direction to have a nonnegative inner product with the reward gradient at every endpoint. Since DiffusionART centers at the group mean, its direction is the same for every sample, whereas the reward gradient $\nabla r(\bm{x}_0^i)$ differs from sample to sample. A shared direction is effective when the reward gradients of the samples are aligned. However, when those of two samples point in opposite directions, no shared direction increases the reward of both. Therefore, this requirement does not hold in general,
{\setlength{\abovedisplayskip}{3pt}\setlength{\belowdisplayskip}{3pt}%
\begin{align}\label{eq:art_ascent}
\big\langle\cst{\Cov(r,\bm{x}_0)},\nabla r(\bm{x}_0^i)\big\rangle\ngeq0\quad\text{for some }i.
\end{align}}%

\begin{remark}[Counterexample to pointwise reward ascent]\label{rem:art_one}
Let the endpoints of $\piold$ follow $\normal(1/2,1)$ and let $r(x)=e^{-x^2/2}$, whose only peak is at $x=0$. Since this peak lies to the left of the mean, $\cst{\Cov(r,x)}$ is negative and DiffusionART moves every sample to the left. The samples with $x<0$, about $31\%$ of all samples, thus move away from the peak, and their reward decreases. Therefore, DiffusionART violates pointwise reward ascent even when the endpoints are Gaussian and the reward is unimodal.
\end{remark}

\begin{remark}[DiffusionART can lose modes of high reward]\label{rem:art_modes}
In \cref{fig:twobump}, the reward has two bumps of equal height. DiffusionART moves every sample to the right, toward the bump with more samples, so the samples near the left bump move downhill. After $1{,}000$ iterations, the smaller mode contains $0\%$ of the samples, compared with $26\%$ for the base model. FlowSEC centers at each sample and moves it toward its nearer bump, and $22\%$ of the samples remain in the smaller mode.
\end{remark}

\paragraph{Expected reward ascent}
Although DiffusionART moves every sample in one direction, a small step still increases the expected reward when the endpoints of $\piold$ are Gaussian, since this direction then agrees with the mean reward gradient. We call this property \emph{expected reward ascent} and prove it in \cref{app:proofs}.

\begin{graythm}
\begin{proposition}[Expected reward ascent of DiffusionART]\label[proposition]{prop:art}
Let $r$ be bounded and differentiable with integrable gradient, and let the distribution $\piold$ of the endpoints be a smooth density that vanishes at infinity. With covariances taken over $\piold$,
{\setlength{\abovedisplayskip}{3pt}\setlength{\belowdisplayskip}{3pt}%
\begin{align}\label{eq:stein}
\E_{\piold}[\nabla r]=-\cst{\Cov\big(r,\nabla\log\piold\big)}.
\end{align}}%
If $\piold=\normal(\bm{\mu},\bm{\Sigma})$, then $\nabla\log\piold=-\bm{\Sigma}^{-1}(\bm{x}_0-\bm{\mu})$, and \cref{eq:stein} becomes
{\setlength{\abovedisplayskip}{3pt}\setlength{\belowdisplayskip}{3pt}%
\begin{align}\label{eq:cov_grad}
\cst{\Cov(r,\bm{x}_0)}=\bm{\Sigma}\,\E_{\piold}[\nabla r],
\end{align}}%
which has a nonnegative inner product with the mean reward gradient,
{\setlength{\abovedisplayskip}{3pt}\setlength{\belowdisplayskip}{3pt}%
\begin{align}\label{eq:art_expected}
\big\langle\cst{\Cov(r,\bm{x}_0)},\E_{\piold}[\nabla r]\big\rangle=\E_{\piold}[\nabla r]^\top\bm{\Sigma}\,\E_{\piold}[\nabla r]\ge0.
\end{align}}%
\end{proposition}
\end{graythm}

\paragraph{Summary}
The methods in \cref{tab:losses} differ in their centers. The RVM family centers the flow-matching target at $\vtheta$ or $\vold$ and satisfies neither property. The SFC family centers it at the auxiliary velocity $\bm{v}_\psi$ and satisfies both properties when $\bm{v}_\psi$ is exact. DiffusionART centers the endpoints at the group mean, so it satisfies offset invariance but not pointwise reward ascent. FlowSEC centers them at each sample, so it satisfies offset invariance by construction and pointwise reward ascent to first order without an auxiliary model.


\section{Experiments}\label{sec:exp}
We evaluate FlowSFC, FlowSEC, and existing methods on T2I and T2V generation. \Cref{subsec:results} compares their performance with CFG rollouts, with off-policy rollouts, and on few-step models. \Cref{subsec:effdiv} compares their diversity, efficiency, and stability.



\begin{figure}[t]
    \centering
    \includegraphics[width=\linewidth]{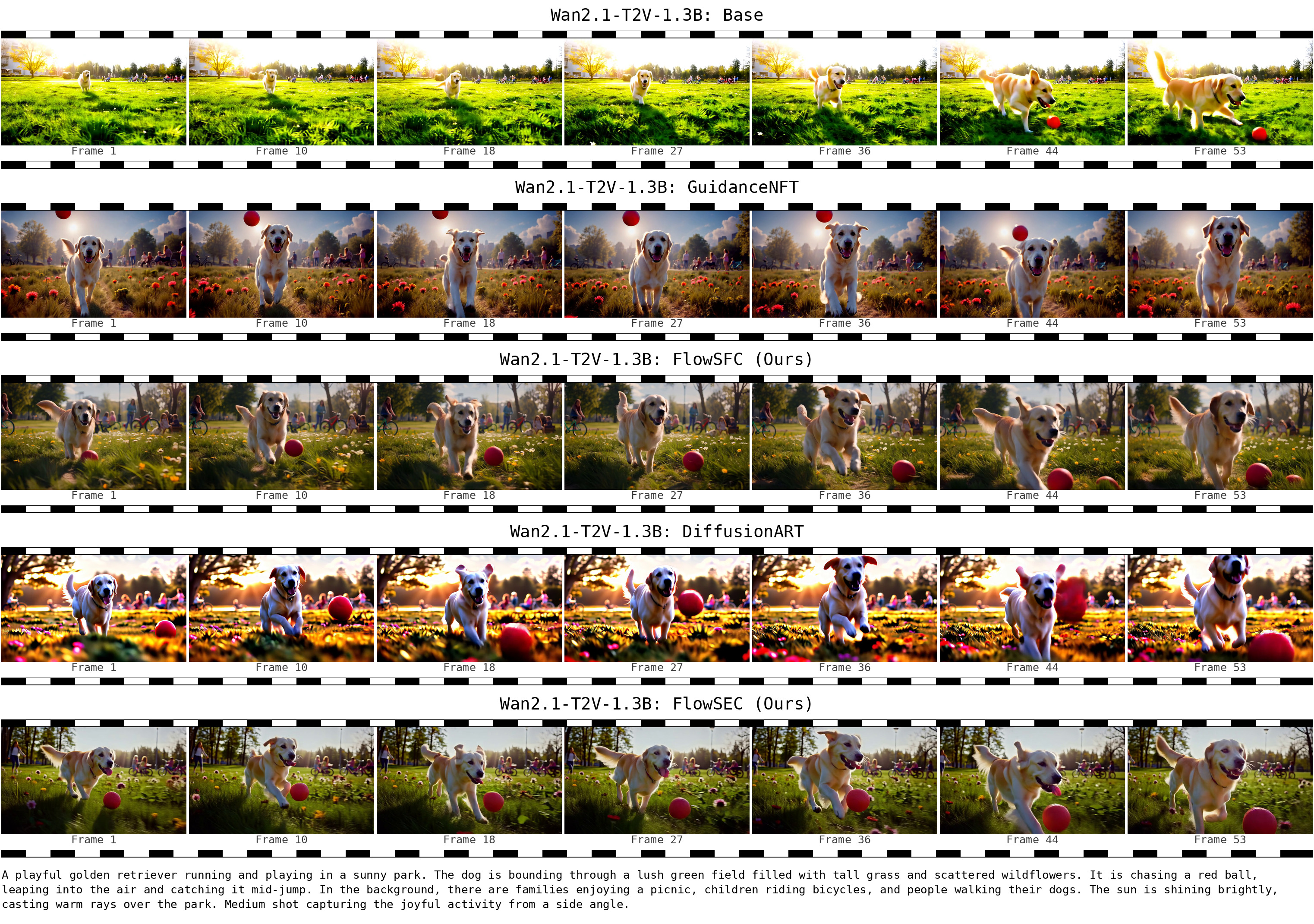}
    \caption{\textbf{Qualitative comparison on Wan2.1-T2V-1.3B with CFG rollouts.} Frames $1, 10, 18, 27, 36, 44, 53$ of each method for a selected prompt and the same initial noise, at the checkpoints of \cref{tab:wan}. \Cref{app:qualitative} provides more samples.}
    \label{fig:wan_main}
\end{figure}

\subsection{Experimental Setup}\label{subsec:setup}

\paragraph{Settings}
We follow the default configurations of RVM~\citep{choi2026scaling} for the T2I OCR task with SD3.5-M~\citep{esser2024scaling} and for T2V generation with Wan2.1-T2V-1.3B~\citep{wan2025wan}. For CFG rollouts, we use the CFG scale $3$ on SD3.5-M and $5$ on Wan2.1. For off-policy rollouts, the model takes $4$ passes over the samples of each iteration instead of one. For few-step models, we fine-tune a 4-jump flow map distilled from SD3.5-M~\citep{huang2026meanflownft} and the 4-step DMD student SenseFlow~\citep{ge2025senseflow}. \Cref{app:impl} gives the full configurations.

\begin{figure*}[!t]
\centering
\captionsetup[table]{font=small,skip=4pt}
\begingroup
\captionof{table}{\textbf{Evaluation results on SD3.5-M.} We report the OCR text-to-image fine-tuning task without CFG, with CFG rollouts, and with off-policy CFG rollouts. \colorbox{oursrow}{Light blue} rows are our methods, and \colorbox{resultbest}{blue} marks the highest score per setting and column, including ties. Hyphens replace the last two scores of runs with an OCR accuracy below $0.7$.}
\label{tab:main}
\scriptsize
\setlength{\tabcolsep}{4pt}
\renewcommand{\arraystretch}{1}
\begin{tabular*}{\textwidth}{@{\extracolsep{\fill}}l l cccc cc}
\toprule
& & \multicolumn{4}{c}{Used in training} & \multicolumn{2}{c}{Not used in training} \\
\cmidrule(lr){3-6}\cmidrule(lr){7-8}
Setting & Method & OCR & PickScore & CLIPScore & HPSv2.1 & ImageReward & Aesthetic \\
\midrule
\multirow{10}{*}[-7.2pt]{\specialcelll{SD3.5-M\\without CFG}}
& Base & $0.121$ & $0.777$ & $0.272$ & $0.188$ & $-0.302$ & $5.273$ \\
\cmidrule{2-8}
& \multicolumn{7}{l}{\famrow\textit{RVM family}} \\
& DiffusionNFT & $0.836$ & $0.761$ & $0.248$ & $0.121$ & $-1.526$ & $4.496$ \\
& RVM & \cellbest$0.958$ & $0.849$ & $0.303$ & $0.269$ & $0.788$ & $5.218$ \\
\cmidrule{2-8}
& \multicolumn{7}{l}{\famrow\textit{SFC family}} \\
& GuidanceNFT & $0.950$ & $0.876$ & $0.315$ & $0.288$ & $1.112$ & $5.523$ \\
\oursband
& \textbf{FlowSFC} & $0.955$ & $0.879$ & $0.313$ & \cellbest$0.303$ & $1.157$ & \cellbest$5.574$ \\
\cmidrule{2-8}
& \multicolumn{7}{l}{\famrow\textit{SEC family}} \\
& DiffusionART & $0.925$ & $0.864$ & $0.310$ & $0.294$ & $0.993$ & $5.374$ \\
\oursband
& \textbf{FlowSEC} & $0.957$ & \cellbest$0.885$ & \cellbest$0.319$ & $0.299$ & \cellbest$1.179$ & $5.562$ \\
\midrule
\multirow{11}{*}[-7.2pt]{\specialcelll{SD3.5-M\\with CFG}}
& Base & $0.500$ & $0.857$ & $0.320$ & $0.266$ & $0.991$ & $5.405$ \\
\cmidrule{2-8}
& \multicolumn{7}{l}{\famrow\textit{RVM family}} \\
& DiffusionNFT & $0.871$ & $0.854$ & $0.310$ & $0.254$ & $0.753$ & $5.260$ \\
& RVM & $0.220$ & $0.786$ & $0.300$ & $0.205$ & - & - \\
\cmidrule{2-8}
& \multicolumn{7}{l}{\famrow\textit{SFC family}} \\
& FlowSRL & $0.137$ & $0.773$ & $0.273$ & $0.172$ & - & - \\
& GuidanceNFT & $0.970$ & $0.885$ & $0.315$ & $0.304$ & $1.295$ & $5.366$ \\
\oursband
& \textbf{FlowSFC} & \cellbest$0.972$ & $0.884$ & $0.313$ & $0.310$ & $1.295$ & \cellbest$5.514$ \\
\cmidrule{2-8}
& \multicolumn{7}{l}{\famrow\textit{SEC family}} \\
& DiffusionART & $0.933$ & $0.880$ & $0.319$ & \cellbest$0.313$ & $1.325$ & $5.477$ \\
\oursband
& \textbf{FlowSEC} & $0.969$ & \cellbest$0.889$ & \cellbest$0.321$ & $0.310$ & \cellbest$1.383$ & $5.479$ \\
\midrule
\multirow{8}{*}[-4.8pt]{\specialcelll{SD3.5-M\\off-policy\\with CFG}}
& \multicolumn{7}{l}{\famrow\textit{RVM family}} \\
& RVM & $0.000$ & $0.631$ & $0.115$ & $0.089$ & - & - \\
\cmidrule{2-8}
& \multicolumn{7}{l}{\famrow\textit{SFC family}} \\
& GuidanceNFT & \cellbest$0.963$ & $0.856$ & $0.316$ & $0.274$ & $1.056$ & $5.097$ \\
\oursband
& \textbf{FlowSFC} & $0.949$ & \cellbest$0.858$ & \cellbest$0.321$ & $0.276$ & \cellbest$1.151$ & $5.153$ \\
\cmidrule{2-8}
& \multicolumn{7}{l}{\famrow\textit{SEC family}} \\
& DiffusionART & $0.930$ & $0.778$ & $0.278$ & $0.192$ & $-1.141$ & $4.167$ \\
\oursband
& \textbf{FlowSEC} & $0.936$ & $0.857$ & $0.314$ & \cellbest$0.285$ & $1.127$ & \cellbest$5.157$ \\
\bottomrule
\end{tabular*}
\endgroup

\vspace{10pt}
\begingroup
\captionof{table}{\textbf{Evaluation results on Wan2.1-T2V-1.3B.} We report VBench scores of the text-to-video fine-tuning task with CFG rollouts. KL denotes the training KL divergence from the pretrained model. RVM and FlowSEC are at iteration $45$, and the other methods at iteration $36$. Overall weights Quality and Semantic $4{:}1$, as in VBench. \colorbox{oursrow}{Light blue} rows are ours, and \colorbox{resultbest}{blue} and \colorbox{resultall}{gold} mark the best score within each family and among all methods, respectively.}
\label{tab:wan}
\scriptsize
\setlength{\tabcolsep}{5pt}
\begin{tabular*}{\textwidth}{l@{\extracolsep{\fill}} ccccc}
\toprule
Method & Dyn.\ Degree & Quality & Semantic & Overall & KL $\downarrow$ \\
\midrule
Base & $65.28$ & $83.72$ & $80.64$ & $83.10$ & $0.000$ \\
\midrule
\multicolumn{6}{l}{\famrow\textit{RVM family}} \\
RVM & $0.00$ & $71.12$ & $19.92$ & $60.88$ & $6.189$ \\
\midrule
\multicolumn{6}{l}{\famrow\textit{SFC family}} \\
GuidanceNFT & $68.06$ & $85.21$ & $78.21$ & $83.81$ & $0.190$ \\
\oursfull{6}
\textbf{FlowSFC} & \cellfam$75.00$ & \cellfam$85.27$ & \cellall$80.86$ & \cellfam$84.39$ & \cellfam$0.068$ \\
\midrule
\multicolumn{6}{l}{\famrow\textit{SEC family}} \\
DiffusionART & \cellall$83.33$ & \cellall$85.87$ & $77.34$ & $84.17$ & $0.195$ \\
\oursfull{6}
\textbf{FlowSEC} & $81.94$ & $85.54$ & \cellfam$79.97$ & \cellall$84.42$ & \cellall$0.055$ \\
\bottomrule
\end{tabular*}
\endgroup
\end{figure*}

\paragraph{Evaluation metrics}
On the OCR task, we report OCR accuracy, PickScore~\citep{kirstain2023pick}, CLIPScore~\citep{hessel2021clipscore}, and HPSv2.1~\citep{wu2023hpsv2}, which are used in training. We also report ImageReward~\citep{xu2023imagereward} and the LAION aesthetic score, which are not used in training. These scores are averaged over $1{,}018$ evaluation prompts with $8$ seeds each. On Wan2.1, we report VBench~\citep{huang2024vbench} and the KL divergence from the pretrained model during training. We measure efficiency in GPU-hours of training. We measure diversity within each prompt by the Vendi score~\citep{friedman2022vendi} of DINOv2~\citep{oquab2023dinov2} and CLIP~\citep{radford2021learning} image embeddings. We also measure diversity by the recall~\citep{kynkaanniemi2019improved} and coverage~\citep{naeem2020reliable} of DINOv2 image embeddings against samples of the base model. \Cref{app:metrics} gives the details.

\paragraph{Baselines}
We compare FlowSFC and FlowSEC with the pretrained models and with existing methods of each family. These are DiffusionNFT~\citep{zheng2025diffusionnft} and RVM~\citep{choi2026scaling} from the RVM family, GuidanceNFT~\citep{liu2026guidancenft} from the SFC family, and DiffusionART~\citep{wan2026diffusionart} from the SEC family. On few-step models, we compare with RVM and GuidanceNFT. DiffusionART and FlowSEC scale the directions of each prompt to RMS $1$, so they take the same average step. RVM follows its own recipe, whose states and optimization also differ, as listed in \cref{app:hparams}.




\subsection{Main Results}\label{subsec:results}\label{subsec:ocr}
\paragraph{FlowSFC and FlowSEC achieve high performance and scale to CFG and off-policy rollouts}\label{subsec:cfg}
A suitable center makes reward fine-tuning effective even in settings that are otherwise challenging. With CFG rollouts, FlowSFC and FlowSEC perform well on both text-to-image and text-to-video generation. On the SD3.5-M OCR task, they nearly double the OCR accuracy from $0.500$ to $0.972$ and $0.969$, respectively, and one of the two achieves the highest score on five of the six metrics in \cref{tab:main}. Within their families, FlowSFC matches or outperforms GuidanceNFT on four of the six metrics, and FlowSEC outperforms DiffusionART on five. On Wan2.1-T2V-1.3B, FlowSEC achieves the highest Overall score of $84.42$ at the checkpoints of \cref{tab:wan}, followed by FlowSFC with $84.39$, compared with $83.10$ for the base model. FlowSFC outperforms GuidanceNFT on all four VBench scores, and FlowSEC achieves a higher Semantic score than DiffusionART, both with a lower KL divergence from the pretrained model. The videos in \cref{fig:wan_main} show this improvement, with motion that follows the prompt. Remarkably, both methods remain effective when the model is updated $16$ times on the same rollouts, with high OCR accuracy of $0.949$ and $0.936$. FlowSFC outperforms GuidanceNFT on five of the six metrics, and FlowSEC outperforms DiffusionART on all six. \Cref{app:curves} provides training curves, and \cref{app:qualitative} provides more samples.

\paragraph{SFC and SEC families outperform the RVM family}
With CFG rollouts, both families outperform the RVM family by a large margin. On the SD3.5-M OCR task, every method of the two families except FlowSRL surpasses the RVM family on all six metrics in \cref{tab:main}, with an OCR accuracy of at least $0.933$ compared with at most $0.871$. On Wan2.1-T2V-1.3B, both families improve the Overall score of the base model in \cref{tab:wan}, whereas RVM lowers it from $83.10$ to $60.88$. With off-policy rollouts, the OCR accuracy of both families is at least $0.930$, whereas that of RVM falls to $0.000$. Even without CFG, where RVM achieves the highest OCR accuracy, both families surpass the RVM family on the other five metrics. On the 4-jump flow map in \cref{tab:fewstep}, the OCR accuracy of both families is at least $0.882$, whereas that of RVM falls to $0.000$. This gap can be attributed in part to the center of the RVM family. As discussed in \cref{sec:fewstep,sec:simple}, this center differs from the marginal vector field of the rollouts with CFG, after repeated updates, and on few-step models. The resulting additional force is unrelated to the reward and can accumulate until training collapses. \Cref{app:curves,app:qualitative} provide training curves and samples of the RVM family.

\begin{figure*}[t]
\centering
\captionsetup[table]{font=small,skip=4pt}
\begingroup
\captionof{table}{\textbf{Evaluation results on few-step models.} We report the OCR text-to-image fine-tuning task without CFG on a 4-jump flow map and a 4-step DMD student distilled from SD3.5-M. \colorbox{oursrow}{Light blue} rows are our methods, and \colorbox{resultbest}{blue} marks the highest score per setting and column, including ties. Hyphens are as in \cref{tab:main}.}
\label{tab:fewstep}
\scriptsize
\setlength{\tabcolsep}{4pt}
\renewcommand{\arraystretch}{1}
\begin{tabular*}{\textwidth}{@{\extracolsep{\fill}}l l cccc cc}
\toprule
& & \multicolumn{4}{c}{Used in training} & \multicolumn{2}{c}{Not used in training} \\
\cmidrule(lr){3-6}\cmidrule(lr){7-8}
Setting & Method & OCR & PickScore & CLIPScore & HPSv2.1 & ImageReward & Aesthetic \\
\midrule
\multirow{4}{*}{\specialcelll{4-jump flow map\\without CFG}}
& RVM & $0.000$ & $0.653$ & $0.153$ & $0.071$ & - & - \\
& GuidanceNFT & $0.910$ & $0.830$ & $0.309$ & $0.268$ & \cellbest$0.939$ & $4.999$ \\
\oursband
& \textbf{FlowSFC} & $0.882$ & $0.801$ & $0.303$ & $0.246$ & $0.379$ & $4.772$ \\
\oursband
& \textbf{FlowSEC} & \cellbest$0.933$ & \cellbest$0.841$ & \cellbest$0.311$ & \cellbest$0.284$ & $0.873$ & \cellbest$5.291$ \\
\midrule
\multirow{4}{*}{\specialcelll{4-step DMD student\\without CFG}}
& RVM & $0.785$ & $0.869$ & $0.317$ & $0.288$ & $1.224$ & $5.222$ \\
& GuidanceNFT & $0.798$ & $0.875$ & \cellbest$0.319$ & $0.296$ & $1.314$ & \cellbest$5.308$ \\
\oursband
& \textbf{FlowSFC} & $0.837$ & \cellbest$0.878$ & \cellbest$0.319$ & $0.296$ & \cellbest$1.336$ & $5.305$ \\
\oursband
& \textbf{FlowSEC} & \cellbest$0.874$ & $0.877$ & \cellbest$0.319$ & \cellbest$0.297$ & $1.314$ & $5.287$ \\
\bottomrule
\end{tabular*}
\endgroup
\end{figure*}

\begin{figure}[t]
    \centering
    \begin{subfigure}[t]{0.24\textwidth}
        \centering
        \includegraphics[width=\linewidth,trim=0 12 0 12,clip]{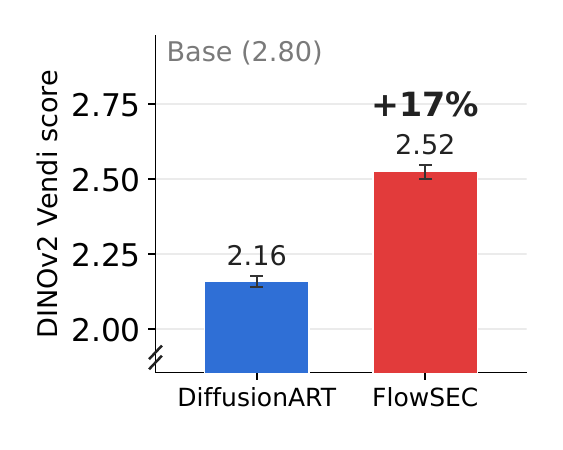}
        \caption{DINOv2 Vendi score}
    \end{subfigure}
    \hfill
    \begin{subfigure}[t]{0.24\textwidth}
        \centering
        \includegraphics[width=\linewidth,trim=0 12 0 12,clip]{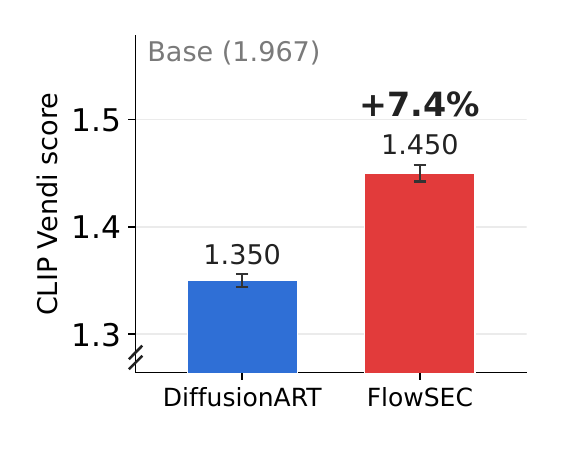}
        \caption{CLIP Vendi score}
    \end{subfigure}
    \hfill
    \begin{subfigure}[t]{0.24\textwidth}
        \centering
        \includegraphics[width=\linewidth,trim=0 12 0 12,clip]{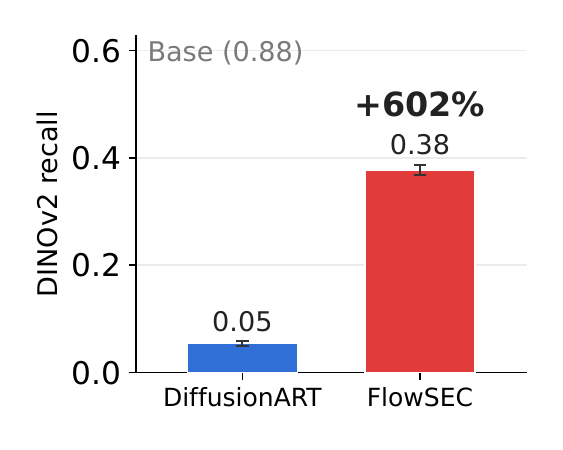}
        \caption{DINOv2 recall}
    \end{subfigure}
    \hfill
    \begin{subfigure}[t]{0.24\textwidth}
        \centering
        \includegraphics[width=\linewidth,trim=0 12 0 12,clip]{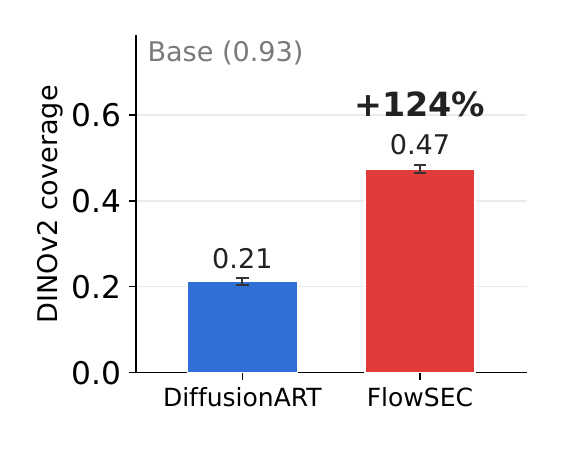}
        \caption{DINOv2 coverage}
    \end{subfigure}
    \caption{\textbf{Diversity of the SEC family on the SD3.5-M OCR task.} We report runs with CFG rollouts at OCR accuracy $0.93$. Error bars mark standard errors over prompts, and bold numbers mark the gain over DiffusionART.}
    \label{fig:famdiv_sec}

    \vspace{12pt}
    \begin{subfigure}[t]{0.24\textwidth}
        \centering
        \includegraphics[width=\linewidth,trim=0 12 0 12,clip]{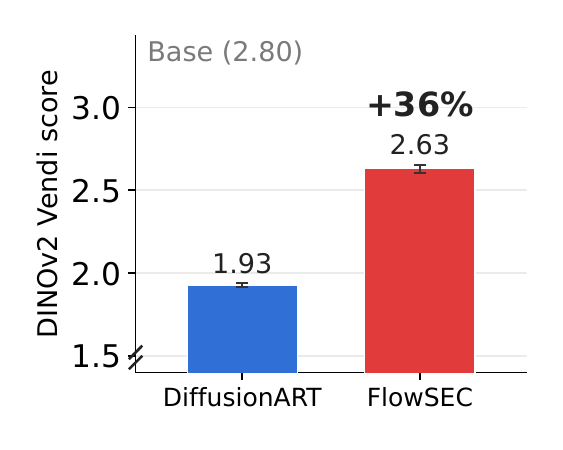}
        \caption{DINOv2 Vendi score}
    \end{subfigure}
    \hfill
    \begin{subfigure}[t]{0.24\textwidth}
        \centering
        \includegraphics[width=\linewidth,trim=0 12 0 12,clip]{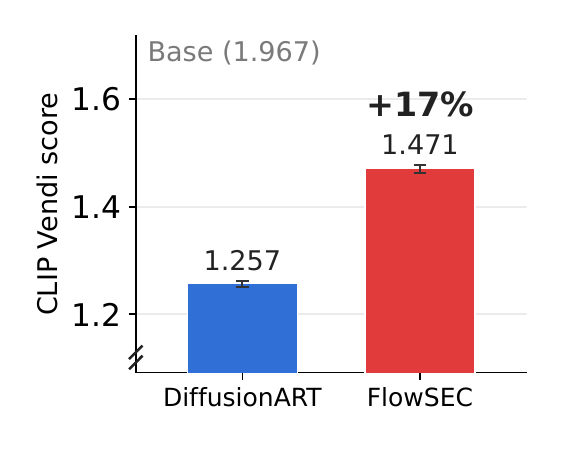}
        \caption{CLIP Vendi score}
    \end{subfigure}
    \hfill
    \begin{subfigure}[t]{0.24\textwidth}
        \centering
        \includegraphics[width=\linewidth,trim=0 12 0 12,clip]{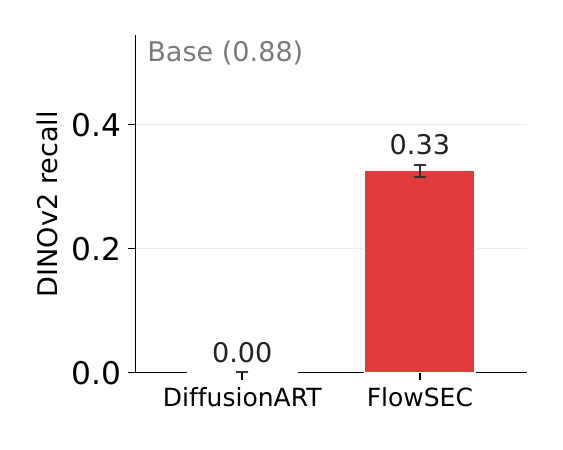}
        \caption{DINOv2 recall}
    \end{subfigure}
    \hfill
    \begin{subfigure}[t]{0.24\textwidth}
        \centering
        \includegraphics[width=\linewidth,trim=0 12 0 12,clip]{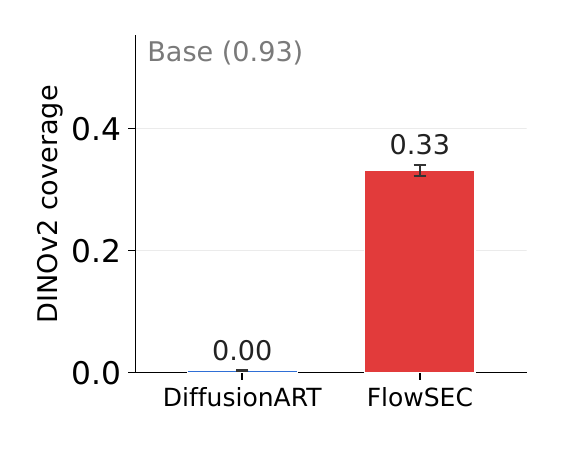}
        \caption{DINOv2 coverage}
    \end{subfigure}
    \caption{\textbf{Diversity of the SEC family with off-policy rollouts on the SD3.5-M OCR task.} We report runs with off-policy CFG rollouts at the checkpoints of \cref{tab:main}. Error bars and bold numbers are as in \cref{fig:famdiv_sec}.}
    \label{fig:famdiv_sec_off}

    \vspace{12pt}
    \includegraphics[width=0.92\linewidth]{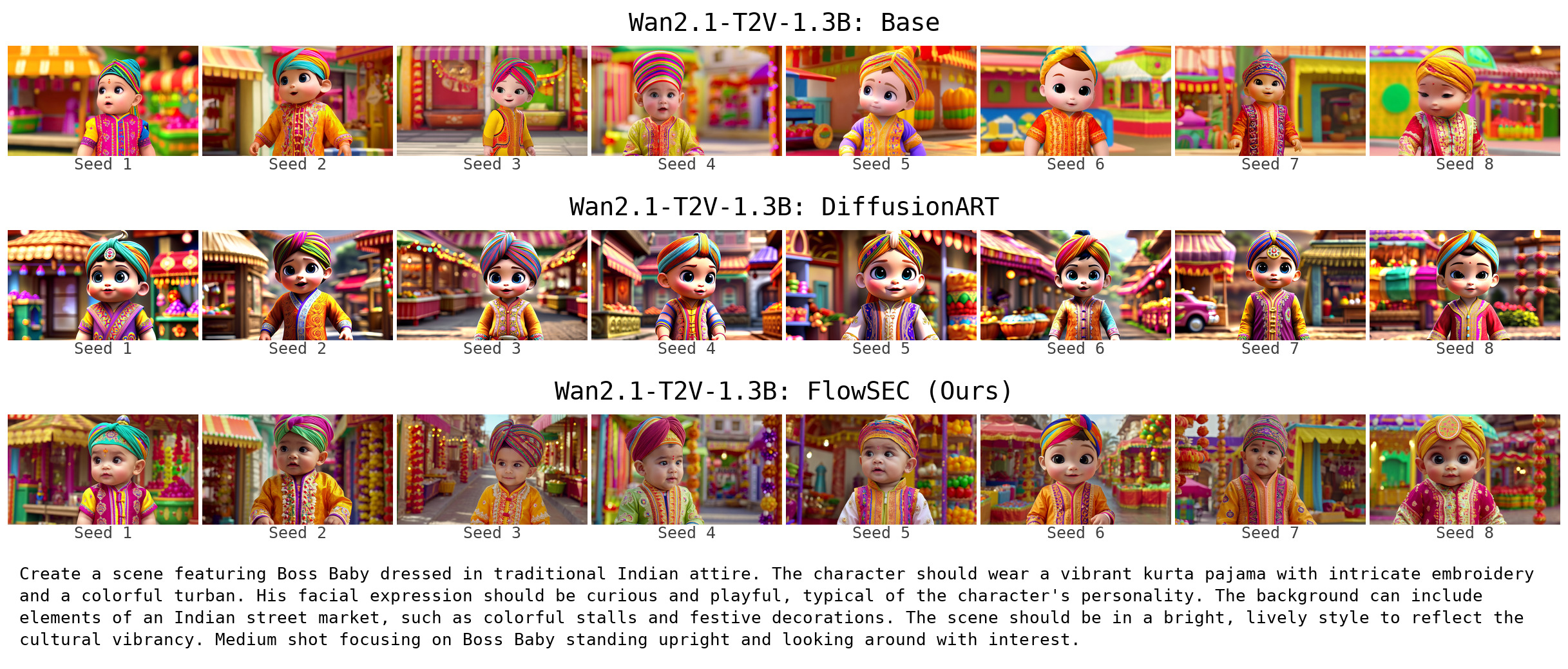}
    \caption{\textbf{Uncurated samples on Wan2.1-T2V-1.3B with CFG rollouts.} The middle frames of $8$ videos for the same prompt.}
    \label{fig:bossbaby}
\end{figure}

\paragraph{FlowSEC performs well on few-step models}\label{subsec:map}
Interestingly, FlowSEC extends to few-step models by simply adding its loss to the distillation loss, without any change to its center. On both few-step models in \cref{tab:fewstep}, this simple combination achieves the highest OCR accuracy, raising it from $0.579$ to $0.933$ on the flow map and more than doubling it from $0.402$ to $0.874$ on the DMD student. It also achieves the highest score on five of the six metrics on the flow map and on three on the DMD student. A likely reason for this advantage over the SFC family is that FlowSEC requires no auxiliary velocity. On a flow map, the SFC family trains three components at once, namely the diagonal velocity, the few-step jumps, and the auxiliary velocity. The jumps generate the rollouts, so every change in the jumps moves the marginal vector field that the auxiliary velocity must follow. When the auxiliary velocity lags behind this field, the additional force discussed in \cref{sec:sfc} enters the diagonal velocity and, through \cref{eq:map}, the jumps. FlowSEC trains only the diagonal velocity and the jumps, since the endpoint and reward of each rollout already give its center. On a DMD student, the SFC family uses the auxiliary velocity of \cref{eq:dmd} as the center of its reward update. An error in this velocity therefore affects both the reward update and the DMD loss, whereas in FlowSEC it affects only the DMD loss. \Cref{app:curves} provides training curves on the DMD student, and \cref{app:qualitative} provides samples of both few-step models.

\subsection{Further Analysis: Diversity, Efficiency, and Stability}\label{subsec:effdiv}
\paragraph{FlowSEC preserves more diversity than DiffusionART}
With CFG rollouts on the SD3.5-M OCR task, \cref{fig:famdiv_sec} compares the two methods at the same OCR accuracy of $0.93$. FlowSEC achieves a $17\%$ higher DINOv2 Vendi score, $7$ times the recall, and more than twice the coverage of DiffusionART. On Wan2.1-T2V-1.3B, the samples of one prompt in \cref{fig:bossbaby} show the same behavior. Those of FlowSEC retain both the realistic and the 3D-cartoon styles of the base model, whereas those of DiffusionART are all 3D cartoons. Interestingly, this advantage grows when the rollouts are reused. With off-policy rollouts, the Vendi score of DiffusionART falls from $2.16$ to $1.93$, whereas that of FlowSEC stays high, at $2.63$ compared with $2.52$. In \cref{fig:famdiv_sec_off}, FlowSEC thus achieves a $36\%$ higher DINOv2 Vendi score, and its recall and coverage are both $0.33$, whereas those of DiffusionART are close to zero. Localized sampling and centering can explain this gap. As analyzed in \cref{sec:art}, DiffusionART moves every sample of a prompt along one direction, so it can lose a mode of high reward. FlowSEC instead moves each sample along its own direction, which allows the samples to approach different modes. \Cref{app:qualitative} provides more samples.

\begin{figure}[t]
    \centering
    \begin{minipage}[t]{0.655\textwidth}
        \centering
        \begin{subfigure}[t]{0.49\linewidth}
            \centering
            \includegraphics[width=\linewidth]{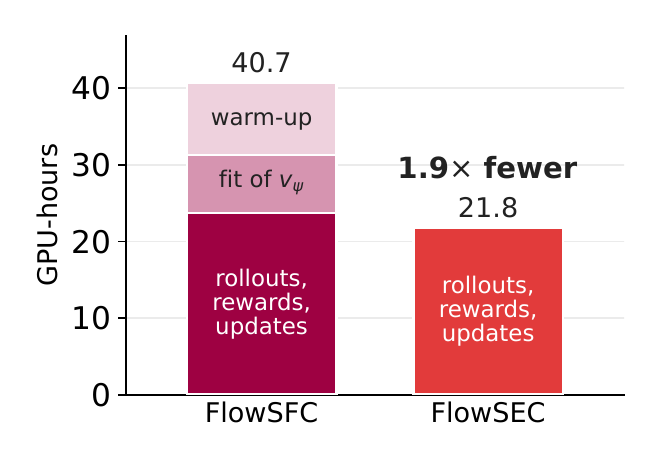}
            \caption{SD3.5-M OCR task}
        \end{subfigure}
        \hfill
        \begin{subfigure}[t]{0.49\linewidth}
            \centering
            \includegraphics[width=\linewidth]{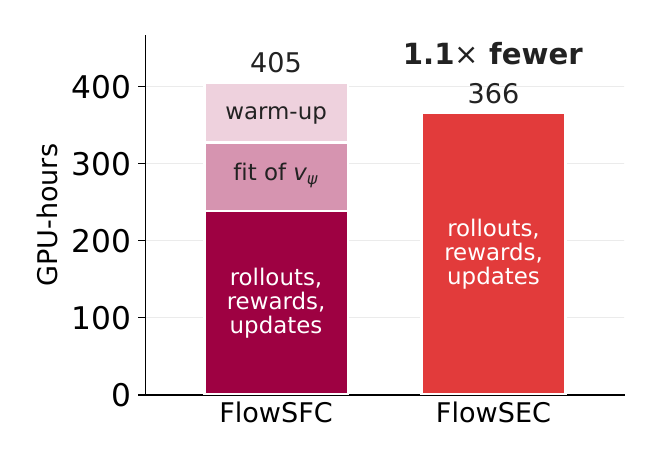}
            \caption{Wan2.1-T2V-1.3B}
        \end{subfigure}
        \caption{\textbf{Training time comparison with CFG rollouts.} We report the GPU-hours that FlowSFC and FlowSEC need to reach a training OCR of $0.95$ in (a) and a training reward of $2.5$ in (b).}
        \label{fig:eff}
    \end{minipage}
    \hfill
    \begin{minipage}[t]{0.32\textwidth}
        \centering
        \includegraphics[width=\linewidth]{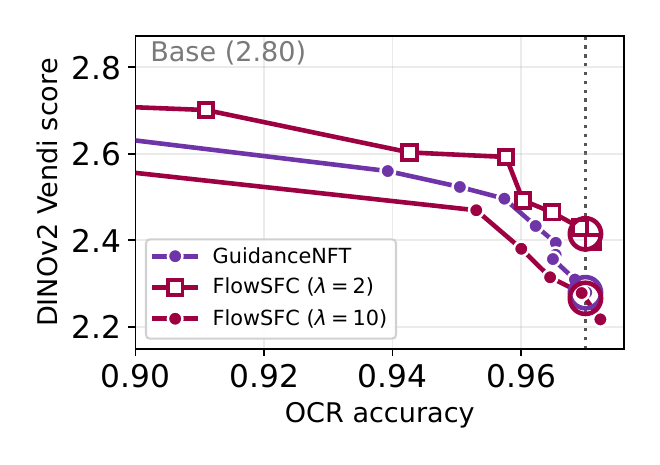}
        \caption{\textbf{Diversity of the SFC family on the SD3.5-M OCR task.} We report runs with CFG rollouts. Each point is an evaluated checkpoint, and the rings mark the values at OCR accuracy $0.97$.}
        \label{fig:famdiv_sfc_traj}
    \end{minipage}
\end{figure}

\paragraph{FlowSEC is more efficient than FlowSFC}
The simplicity of FlowSEC also translates into faster training. With CFG rollouts, \cref{fig:eff} compares the GPU-hours needed to reach the same training reward. FlowSEC requires $1.9\times$ fewer GPU-hours than FlowSFC on the SD3.5-M OCR task and $1.1\times$ fewer on Wan2.1-T2V-1.3B. This gain comes from requiring no auxiliary velocity, whose warm-up and fit take more than $40\%$ of the GPU-hours of FlowSFC on both tasks. \Cref{app:metrics} describes how the GPU-hours are counted.

\paragraph{Methods of the SFC family have similar diversity}
With CFG rollouts on the SD3.5-M OCR task, \cref{fig:famdiv_sfc_traj} plots the DINOv2 Vendi score against OCR accuracy. At the same OCR accuracy of $0.97$, FlowSFC with $\lambda=10$ and GuidanceNFT have nearly the same score, $2.27$ and $2.28$. FlowSFC with $\lambda=2$ has a higher score of $2.41$, but it reaches this accuracy about $30$ iterations later. A smaller $\lambda$ keeps each update closer to $\vold$, as discussed in \cref{sec:sfc}, which can explain the higher diversity and the slower training. \Cref{app:qd} provides the same comparison with the CLIP Vendi score.

\par\penalty-100\begingroup\dimen0=\pagegoal\advance\dimen0-\pagetotal\ifdim\dimen0<14\baselineskip\break\fi\endgroup
\par\addvspace{1.85ex plus 1ex minus .2ex}
\begin{wrapfigure}{r}{0.46\textwidth}
    \centering
    \vspace{-14pt}
    \includegraphics[width=\linewidth]{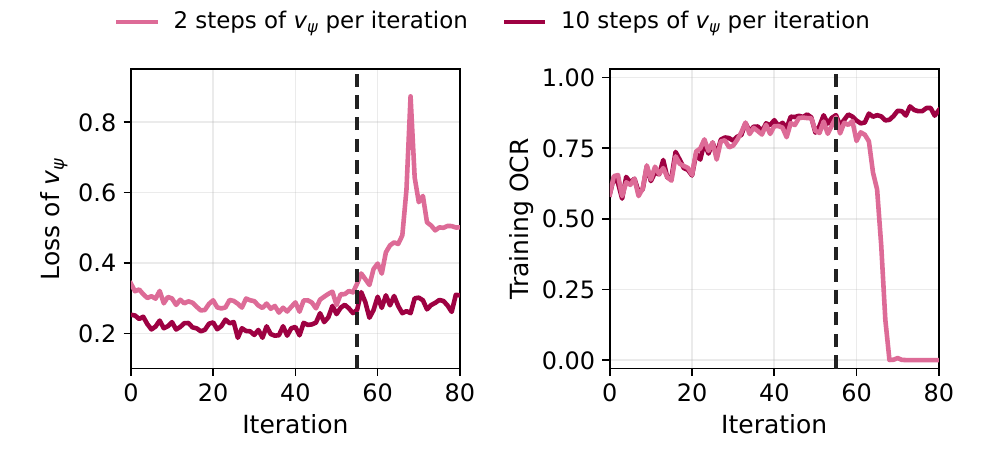}
    \caption{\textbf{Instability of FlowSFC on the flow map.} The vertical lines mark where the loss of $\bm{v}_\psi$ starts to increase sharply.}
    \label{fig:psi}
    \vspace{-14pt}
\end{wrapfigure}
\noindent{\normalsize\sffamily\bfseries FlowSFC becomes unstable when its center is inaccurate}\hspace{1em}%
FlowSFC centers its update at $\bm{v}_\psi$, which is fit to the rollouts while the policy is trained. \Cref{fig:psi} shows what happens on the flow map when this fit fails. It plots the loss of $\bm{v}_\psi$ in \cref{eq:fit} and the training OCR of two runs, which differ only in the fit of $\bm{v}_\psi$, with $2$ or $10$ steps per iteration. An increase of this loss indicates that $\bm{v}_\psi$ no longer matches the rollouts, so that the center is inaccurate. Strikingly, this difference alone decides whether training collapses. With $2$ steps, the loss increases sharply after about $55$ iterations, and the training OCR falls from above $0.8$ to zero. The run with $10$ steps does not show this failure. This suggests that, with too few fitting steps, $\bm{v}_\psi$ lags behind the marginal vector field of the rollouts, which changes with the policy at every iteration. The additional force in \cref{eq:split} can then destabilize training.

\begin{figure}[htb]
    \centering
    \begin{subfigure}[t]{0.24\textwidth}
        \centering
        \includegraphics[width=\linewidth]{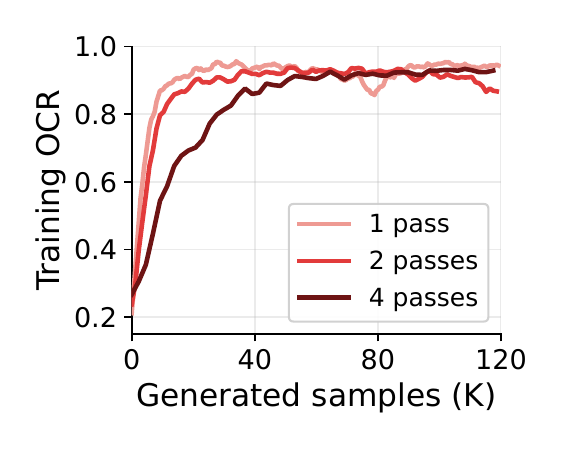}
        \caption{Generated samples}
    \end{subfigure}
    \hfill
    \begin{subfigure}[t]{0.24\textwidth}
        \centering
        \includegraphics[width=\linewidth]{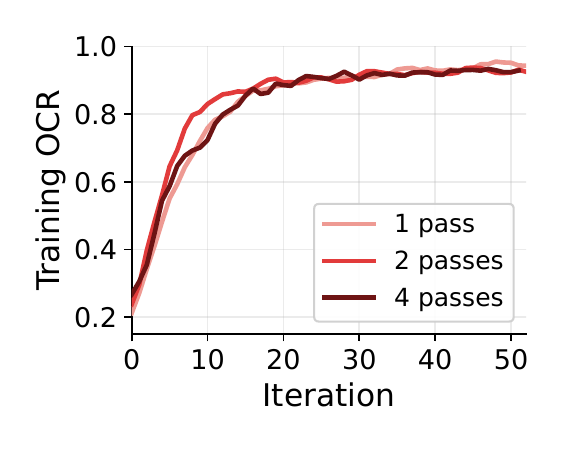}
        \caption{Iterations}
    \end{subfigure}
    \hfill
    \begin{subfigure}[t]{0.24\textwidth}
        \centering
        \includegraphics[width=\linewidth]{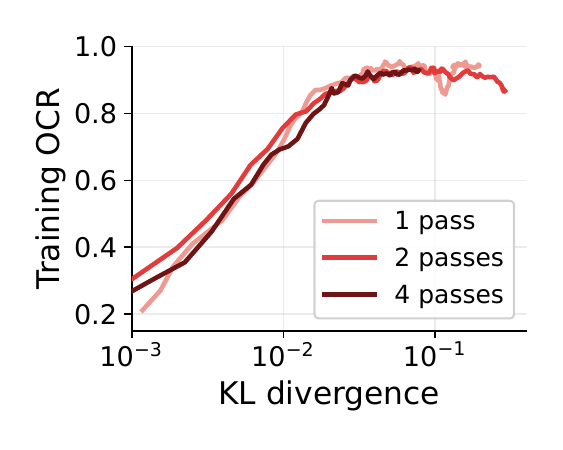}
        \caption{KL divergence}
    \end{subfigure}
    \hfill
    \begin{subfigure}[t]{0.24\textwidth}
        \centering
        \includegraphics[width=\linewidth]{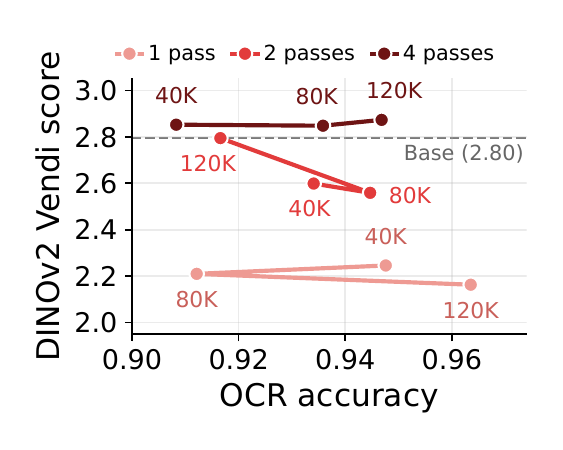}
        \caption{Diversity}
    \end{subfigure}
    \caption{\textbf{FlowSEC with $1$, $2$, and $4$ passes over its rollouts on the SD3.5-M OCR task.} We report runs with CFG rollouts. The same training OCR is plotted against the generated samples in (a), the iterations in (b), and the KL divergence from the pretrained model in (c). (d) plots the DINOv2 Vendi score against the OCR accuracy on the test prompts after $40$K, $80$K, and $120$K generated samples. The dashed line marks the base model.}
    \label{fig:passes}
\end{figure}

\paragraph{Stable off-policy updates allow FlowSEC to preserve more diversity}
We conduct an ablation study to understand the effect of off-policy rollouts on FlowSEC. Since FlowSEC trains stably with them, we can generate many rollouts at once and reuse them for several updates. \Cref{fig:passes} compares three runs with CFG rollouts on the SD3.5-M OCR task. They sample $24$, $48$, and $96$ prompts per iteration and take $1$, $2$, and $4$ passes over these samples, respectively. For a fair comparison, we match the global batch size of $288$ samples per update and the total number of generated samples, so the number of updates grows only with the number of passes. The key benefit of FlowSEC here is that it can be updated stably many times on the same samples. All three runs reach a training OCR above $0.9$, even with $32$ updates on the same rollouts for $4$ passes. Surprisingly, these stable updates also preserve diversity, which increases as more rollouts are generated and reused. At nearly the same OCR accuracy of $0.95$, the DINOv2 Vendi score increases from $2.25$ with a single pass to $2.56$ with $2$ passes and $2.87$ with $4$ passes. With $4$ passes, FlowSEC thus nearly doubles the OCR accuracy of the base model, from $0.500$ to $0.947$, without sacrificing its diversity, a Vendi score of $2.80$. This run also has the lowest KL divergence from the pretrained model after $120$K samples, $0.08$ compared with $0.19$ and $0.29$ for $1$ and $2$ passes. We conjecture that the update direction, the anchor, and the larger set of rollouts all contribute to this stability. FlowSEC moves each sample in its own reward ascent direction, so repeated updates do not push all samples along one shared direction. Anchoring at $\vold$ then limits how far the model moves before new rollouts are sampled, and with more rollouts, each of these moves depends less on a few samples. All three runs reach a training OCR of $0.9$ within $25$ iterations, so this strategy does not require more rounds of sampling, although each round generates more samples. Refer to \cref{app:hparams} for implementation details.

\section{Conclusion}
We develop FlowSFC and FlowSEC, which center the update at the marginal vector field of the rollouts and at each sampled endpoint $\bm{x}_0$, respectively. Here, we show that FlowSFC satisfies the desirable properties of offset invariance and pointwise reward ascent when its auxiliary velocity is exact. FlowSEC satisfies the former by construction and the latter to first order. Moreover, both methods anchor the update at $\vold$ for stability. We also show that recent methods take the form of the SFC or SEC loss with their own centers. We have shown that our methods train stably with CFG and off-policy rollouts and that FlowSEC performs well on few-step models, including flow maps and DMD students. Finally, we have demonstrated that FlowSFC and FlowSEC show competitive performance in reward values and that FlowSEC trains efficiently and helps preserve sample diversity. Since this work focuses on finding a better update direction for flow models, more delicately incorporating it into few-step models is an interesting direction for future work.

\section*{AI Use Statement}
We used generative AI tools to revise the manuscript, help create figures, and write part of the code. The authors reviewed all AI-assisted outputs and take full responsibility for the content of this work.

\section*{Reproducibility Statement}
\Cref{app:impl} lists all hyperparameters of our experiments, including the loss of each method, the optimization of each run, and the reward weights. The reported results are obtained from runs with these settings, and \cref{app:metrics} describes how they are evaluated. \Cref{app:proofs} provides the proofs of the theorem and the propositions.

\bibliographystyle{iclr2027_conference}
\bibliography{reference.bib}

\newpage
\appendix
\crefalias{section}{appendix}
\crefalias{subsection}{appendix}
\crefalias{subsubsection}{appendix}
\onecolumn

\section{Related Work}\label{app:related}
\paragraph{Reinforcement learning for diffusion and flow models}
Reward fine-tuning of diffusion models began with policy-gradient methods that treat the denoising chain as the rollout of a policy and its one-step transitions as actions~\citep{black2023training, fan2023dpok}. Many rewards, such as OCR accuracy, are not differentiable, so most later methods use only reward values. These methods differ in the states at which their loss is evaluated and in how the reward enters it. Trajectory-based methods keep the likelihoods of the transitions, whereas the RVM family, the SFC family, and DiffusionART regress the velocity toward targets built from the rewards. Reward-gradient methods instead differentiate the reward.

\paragraph{Trajectory-based methods}
Trajectory-based methods sample with an SDE, whose one-step transitions are Gaussian with tractable likelihoods, and apply policy gradients to these transitions~\citep{black2023training, fan2023dpok}. FlowGRPO~\citep{liu2025flow} and DanceGRPO~\citep{xue2025dancegrpo} apply GRPO-style updates to flow models, and later variants modify the sampler, the estimator, or the structure of the rollouts~\citep{li2026mixgrpounlockingflowbasedgrpo, li2025branchgrpostableefficientgrpo, he2025tempflow, wang2025grpo, wang2025pref}. These methods need only reward values, so they apply to any black-box reward. FlowSEC uses no likelihood of the transitions.

\paragraph{RVM family}
The RVM family noises the generated samples again and regresses the velocity at the forward-noised states toward the flow-matching target, weighted by the reward of each sample~\citep{zheng2025diffusionnft, xue2025advantage, bergmeister2026reinforceadjointmatchingscaling, choi2026rethinking, choi2026scaling}. DiffusionNFT~\citep{zheng2025diffusionnft} weights a positive and a negative implicit policy, built from the current and old velocities, by the reward. RVM~\citep{choi2026scaling} weights the velocity-matching loss by the reward and adds an anchor regression term, and AWM~\citep{xue2025advantage} and RAM~\citep{bergmeister2026reinforceadjointmatchingscaling} also weight the flow-matching loss by the reward. \Cref{thm:one} writes RVM and DiffusionNFT as special cases of one loss, together with SFC.

\paragraph{Sampler marginal vector field centering}
FlowSRL~\citep{anonymous2026flowtrpo} and the concurrent work GuidanceNFT~\citep{liu2026guidancenft} fit an auxiliary velocity to the rollouts by flow matching and subtract it from the flow-matching target in place of the current or old velocity, to make reward fine-tuning more stable for flow maps and with CFG rollouts, respectively. FlowSRL also limits the distance of its target from the pretrained velocity, and GuidanceNFT centers the two implicit policies of DiffusionNFT on the auxiliary velocity. \Cref{sec:sfc} shows that this centering removes the additional force when the auxiliary velocity equals the marginal vector field of the rollouts. The concurrent work iTDM~\citep{luo2026itdm} derives the reward update of the SFC family from trajectory distribution matching and shows that this update is offset-invariant for CFG and off-policy rollouts when the auxiliary velocity is exact. It regularizes the model toward the pretrained velocity, whereas FlowSFC anchors its target at $\vold$.

\paragraph{DiffusionART}
DiffusionART~\citep{wan2026diffusionart} aggregates the rewards of the samples of a prompt into one direction, the covariance between the reward and the endpoint. It regresses the velocity at the states of the ODE trajectories toward the old velocity shifted so that the endpoint moves along this direction. FlowSEC retains the same target form and rollout states but replaces the shared direction with a sample-specific reward ascent direction estimated from neighboring endpoints. For smooth rewards, the concurrent work DiffusionRVGE~\citep{wang2026diffusionrvge} also centers endpoints and rewards at each sample. It takes neighbors from the same SDE trajectory, fits the update direction by ridge regression, and uses a loss that is linear in the velocity. FlowSEC instead takes neighbors from nearby initial noises, averages their endpoint differences weighted by the reward differences, and anchors its target at $\vold$.

\paragraph{Reward-gradient methods}
Reward-gradient methods use the gradient of a differentiable reward. DRaFT~\citep{clark2023directly} and ReFL~\citep{xu2023imagereward} back-propagate it through the sampler. Adjoint matching~\citep{domingo2024adjoint} casts reward fine-tuning as stochastic optimal control with a memoryless noise schedule and regresses toward the adjoint, and EAM~\citep{shin2026efficient} makes it efficient through a linear base drift and few-step deterministic sampling. DiffusionOPSD~\citep{zhou2026onpolicy} builds bounded targets from normalized gradients of the reward at clean-sample predictions and fits them by self-distillation. WTF~\citep{mammadov2026wtf} fine-tunes flow maps with the gradient of the reward and an optimal-transport regularizer that moves individual samples. The gradient gives a direction for each sample. The gradient of a constant reward is zero, so the reward updates of DiffusionOPSD and EAM vanish in this case, and both methods are offset-invariant in \cref{tab:analysis}. The other terms of EAM do not depend on the reward and regularize the model toward the pretrained one. DiffusionOPSD satisfies pointwise reward ascent to first order, since it moves the clean-sample prediction at every trained state along the gradient of the reward at this prediction. EAM regresses at a forward-noised state toward the gradient of the reward at the endpoint. The mean of this gradient over the endpoints that pass through the state, $\E_{\piold}[\nabla r(\bm{x}_0^i)\mid\bm{x}_t^i]$, can have a negative inner product with the desirable direction in \cref{eq:desired}. FlowSEC estimates the direction of each sample from the rewards of nearby samples, so it uses only reward values.

\paragraph{Reward fine-tuning of few-step and distilled models}
Flow maps and consistency-type models generate in a few jumps~\citep{boffi2024flow, boffi2025how, geng2025mean, sabour2025align}. Flow-Map GRPO~\citep{li2026flowmap} applies GRPO to few-step flow maps through stochastic composition, and MeanFlowNFT~\citep{huang2026meanflownft} brings forward-process RL to average-velocity models. DMD~\citep{yin2023onestep, yin2024improved} distills a few-step student by matching scores, and SenseFlow~\citep{ge2025senseflow} scales it to flow-based text-to-image models. DMDR~\citep{jiang2025distribution} combines DMD with reinforcement learning, using DMD as the regularizer, in two stages, and RTDMD~\citep{huang2026reinforcing} tilts the distribution matching target by the reward. SPM~\citep{xiu2026reinforcing} centers the flow-matching target at the auxiliary velocity of DMD, as the SFC family does, and adds distribution matching terms to its reward update. RISE-DMD~\citep{zhou2026risedmd} trains an additional velocity on the samples of the student with DiffusionNFT and uses it in place of the teacher velocity in the DMD update. Ry-DMD~\citep{yao2026flashvsr} tilts the teacher distribution by the reward, using additional samples of the teacher. DiffusionPOND~\citep{cheng2026diffusionpond} uses no teacher and matches the student to its own samples with high rewards. We exclude DMDR, RTDMD, SPM, RISE-DMD, Ry-DMD, and DiffusionPOND from our comparison, since most of them fine-tune students that they distill themselves and none of them reports results on SenseFlow. We leave a comparison on the same student to future work. In our DMD setting, the loss of each method is added to the DMD loss \cref{eq:dmd}, with black-box rewards. \Cref{app:dmd} discusses an alternative that corrects the center of the DMD update by the reward. To first order and with exact velocities, its update has the same form as that of RISE-DMD, but it requires no additional velocity.

\paragraph{Reward alignment in noise space}
NPO~\citep{shin2026noisespace} and ZeNO~\citep{kim2026gradientfree} align few-step and pretrained models by optimizing the input noise with the model frozen. FlowSEC also starts from nearby initial noises, but only to obtain neighboring endpoints, and it updates the model weights instead of the noise.

\section{Theorems and Proofs}\label{app:proofs}
This section restates the theorem and the propositions of the main text with their numbers and proves them. Unless their arguments are written, all velocities are evaluated at $(\bm{x}_t^i,t)$.

\begin{proof}[Derivation of the mean reward update and \cref{eq:split}]
Conditioning on the state, \cref{eq:gen} is the expectation over the states of $\tfrac12\E_{\piold}\big[\big\|\vtheta-\vold-\lambda R^i(\vtgti-\bm{v}_\psi)\big\|_2^2\mid\bm{x}_t^i\big]$, with the target detached. Its functional derivative with respect to $\vtheta(\bm{x}_t^i,t)$ is therefore the density of the state times $\vtheta-\vold-\lambda\cst{\E_{\piold}[R^i(\vtgti-\bm{v}_\psi)\mid\bm{x}_t^i]}$. Since $\bm{v}_\psi$ is a function of $(\bm{x}_t^i,t)$, adding and subtracting $\E_{\piold}[R^i\mid\bm{x}_t^i]\,\E_{\piold}[\vtgti\mid\bm{x}_t^i]$ gives
\begin{align*}
\cst{\E_{\piold}[R^i(\vtgti-\bm{v}_\psi)\mid\bm{x}_t^i]}&=\E_{\piold}[R^i\vtgti\mid\bm{x}_t^i]-\E_{\piold}[R^i\mid\bm{x}_t^i]\,\E_{\piold}[\vtgti\mid\bm{x}_t^i]\\
&\quad+\caf{\E_{\piold}[R^i\mid\bm{x}_t^i]\big(\E_{\piold}[\vtgti\mid\bm{x}_t^i]-\bm{v}_\psi\big)},
\end{align*}
and the first two terms on the right-hand side are $\crt{\Cov_{\piold}(R^i,\vtgti\mid\bm{x}_t^i)}$.
\end{proof}

\begin{proof}[Derivation of the desirable direction in \cref{eq:desired}]
The forward noising $\bm{x}_t\mid\bm{x}_0\sim\normal\big((1-t)\bm{x}_0,t^2\I\big)$ is the law at time $t$ of the linear SDE with drift $-\bm{x}_t/(1-t)$ and diffusion coefficient $\sqrt{2t/(1-t)}$, started at $\bm{x}_0$. We take as the sampler that reverses the forward noising the time reversal of this SDE, whose endpoint from $\bm{x}_t^i$ follows the posterior $\piold(\bm{x}_0\mid\bm{x}_t^i)\propto\piold(\bm{x}_0)\,\normal\big(\bm{x}_t^i;(1-t)\bm{x}_0,t^2\I\big)$. Its drift contains the score of the distribution of $\bm{x}_t$, which equals $-\big(\bm{x}_t+(1-t)\E_{\piold}[\vtgt\mid\bm{x}_t]\big)/t$, and the sampler evaluates both its velocity and this score with the velocity $\bm{v}$ that the step uses. One step of size $\Delta t$ from $\bm{x}_t^i$ then reaches
\begin{align*}
\bm{x}_{t-\Delta t}=\bm{x}_t^i-\Delta t\Big(2\bm{v}(\bm{x}_t^i,t)+\frac{\bm{x}_t^i}{1-t}\Big)+\sqrt{\frac{2t\,\Delta t}{1-t}}\,\bm{\epsilon},
\end{align*}
where $\bm{\epsilon}\sim\normal(\zero,\I)$. With $\bm{v}=\vtheta$ in this step, $\bm{x}_{t-\Delta t}$ depends on $\vtheta(\bm{x}_t^i,t)$ only through the term $-2\Delta t\,\vtheta(\bm{x}_t^i,t)$. With the later steps unchanged, the expected reward from $\bm{x}_{t-\Delta t}$ is $\E_{\piold}[R^i\mid\bm{x}_{t-\Delta t}]$. The chain rule, averaged over $\bm{\epsilon}$, therefore gives the gradient of the expected reward from $\bm{x}_t^i$ with respect to $\vtheta(\bm{x}_t^i,t)$,
\begin{align*}
-2\Delta t\,\E_{\bm{\epsilon}\sim\normal(\zero,\I)}\big[\nabla_{\bm{x}_{t-\Delta t}}\E_{\piold}[R^i\mid\bm{x}_{t-\Delta t}]\big].
\end{align*}
As $\Delta t\to0$, the expectation tends to $\nabla_{\bm{x}_t^i}\E_{\piold}[R^i\mid\bm{x}_t^i]$, so the gradient is $-2\Delta t\,\nabla_{\bm{x}_t^i}\E_{\piold}[R^i\mid\bm{x}_t^i]+o(\Delta t)$. To first order, the update therefore raises the expected reward most rapidly when it moves $\vtheta(\bm{x}_t^i,t)$ along $-\nabla_{\bm{x}_t^i}\E_{\piold}[R^i\mid\bm{x}_t^i]$, that is, when it moves the step along the desirable direction.
\end{proof}

\begin{graythm}
\begin{restated}{Proposition~\ref{prop:valid}}[Offset invariance and pointwise reward ascent of SFC]
Let $R^i$ be a bounded function of the endpoint $\bm{x}_0^i$. The mean reward update of \cref{eq:gen} is offset-invariant, i.e., unchanged by adding a constant to $R^i$, if and only if $\bm{v}_\psi(\bm{x}_t^i,t)=\E_{\piold}[\vtgti\mid\bm{x}_t^i]$ at every state $\bm{x}_t^i$. In this case, for $t\in(0,1)$, the mean reward update of \cref{eq:gen} is a gradient with respect to the state,
\begin{align*}
\cst{\E_{\piold}\big[R^i(\vtgti-\bm{v}_\psi)\mid\bm{x}_t^i\big]}=\crt{\Cov_{\piold}(R^i,\vtgti\mid\bm{x}_t^i)}=-\frac{t}{1-t}\,\nabla_{\bm{x}_t^i}\E_{\piold}\big[R^i\mid\bm{x}_t^i\big],\tag{\ref{eq:fake_grad}}
\end{align*}
and \cref{eq:gen} satisfies pointwise reward ascent,
\begin{align*}
\big\langle\cst{-\E_{\piold}\big[R^i(\vtgti-\bm{v}_\psi)\mid\bm{x}_t^i\big]},\nabla_{\bm{x}_t^i}\E_{\piold}\big[R^i\mid\bm{x}_t^i\big]\big\rangle=\frac{t}{1-t}\,\big\|\nabla_{\bm{x}_t^i}\E_{\piold}\big[R^i\mid\bm{x}_t^i\big]\big\|_2^2\ge0.\tag{\ref{eq:fake_inner}}
\end{align*}
\end{restated}
\end{graythm}

\begin{proof}
By \cref{eq:split}, adding a constant $C$ to $R^i$ leaves $\crt{\Cov_{\piold}(R^i,\vtgti\mid\bm{x}_t^i)}$ unchanged and changes the mean of the reward update by $\caf{C\,(\E_{\piold}[\vtgti\mid\bm{x}_t^i]-\bm{v}_\psi)}$. This change is zero for every $C$ if and only if $\bm{v}_\psi(\bm{x}_t^i,t)=\E_{\piold}[\vtgti\mid\bm{x}_t^i]$. The same term is the mean of the reward update when all rollouts that pass through the state have the same reward, since then $R^i=C$ and the covariance is zero.

With $\bm{v}_\psi(\bm{x}_t^i,t)=\E_{\piold}[\vtgti\mid\bm{x}_t^i]$, the additional force of \cref{eq:split} vanishes, so $\cst{\E_{\piold}[R^i(\vtgti-\bm{v}_\psi)\mid\bm{x}_t^i]}=\crt{\Cov_{\piold}(R^i,\vtgti\mid\bm{x}_t^i)}$. Given the state, $\vtgti=(\bm{x}_t^i-\bm{x}_0^i)/t$, so $\crt{\Cov_{\piold}(R^i,\vtgti\mid\bm{x}_t^i)}=-\frac{1}{t}\Cov_{\piold}(R^i,\bm{x}_0^i\mid\bm{x}_t^i)$. The endpoints that pass through $\bm{x}_t^i$ follow the posterior proportional to $\piold(\bm{x}_0^i)\,\normal\big(\bm{x}_t^i;(1-t)\bm{x}_0^i,t^2\I\big)$, so $\E_{\piold}[R^i\mid\bm{x}_t^i]$ is the ratio of $\int R^i\,\piold(\bm{x}_0^i)\,\normal\big(\bm{x}_t^i;(1-t)\bm{x}_0^i,t^2\I\big)\,\mathrm{d}\bm{x}_0^i$ to $\int\piold(\bm{x}_0^i)\,\normal\big(\bm{x}_t^i;(1-t)\bm{x}_0^i,t^2\I\big)\,\mathrm{d}\bm{x}_0^i$, with $R^i$ a function of $\bm{x}_0^i$. Bounded $R^i$ and $t>0$ allow differentiation under the integrals, and $\nabla_{\bm{x}_t^i}\log\normal\big(\bm{x}_t^i;(1-t)\bm{x}_0^i,t^2\I\big)=-\big(\bm{x}_t^i-(1-t)\bm{x}_0^i\big)/t^2$ gives
\begin{align*}
\nabla_{\bm{x}_t^i}\E_{\piold}\big[R^i\mid\bm{x}_t^i\big]=\Cov_{\piold}\Big(R^i,-\frac{\bm{x}_t^i-(1-t)\bm{x}_0^i}{t^2}\;\Big|\;\bm{x}_t^i\Big)=\frac{1-t}{t^2}\,\Cov_{\piold}\big(R^i,\bm{x}_0^i\mid\bm{x}_t^i\big).
\end{align*}
Hence $\crt{\Cov_{\piold}(R^i,\vtgti\mid\bm{x}_t^i)}=-\frac{1}{t}\cdot\frac{t^2}{1-t}\,\nabla_{\bm{x}_t^i}\E_{\piold}[R^i\mid\bm{x}_t^i]$, which gives \cref{eq:fake_grad}. Taking the inner product of the negative of both sides with $\nabla_{\bm{x}_t^i}\E_{\piold}[R^i\mid\bm{x}_t^i]$ gives \cref{eq:fake_inner}, which is nonnegative since $t/(1-t)>0$.
\end{proof}

\begin{proof}[Approximation error in \cref{eq:local}]
If the first-order approximation of $r$ at $\bm{x}_0^i$ is exact for all neighboring endpoints, then $r^j-r^i=\nabla r(\bm{x}_0^i)^\top(\bm{x}_0^j-\bm{x}_0^i)$ for $j\in\nbh$, so \cref{eq:local} holds with equality,
\begin{align*}
\frac{1}{n}\sum_{j\in\nbh}(r^j-r^i)(\bm{x}_0^j-\bm{x}_0^i)=\frac{1}{n}\sum_{j\in\nbh}(\bm{x}_0^j-\bm{x}_0^i)(\bm{x}_0^j-\bm{x}_0^i)^\top\nabla r(\bm{x}_0^i)=\bm{M}^i\,\nabla r(\bm{x}_0^i)=\cst{\bm{d}^i},
\end{align*}
and $\langle\cst{\bm{d}^i},\nabla r(\bm{x}_0^i)\rangle=\nabla r(\bm{x}_0^i)^\top\bm{M}^i\,\nabla r(\bm{x}_0^i)=\frac{1}{n}\sum_{j\in\nbh}\big(\nabla r(\bm{x}_0^i)^\top(\bm{x}_0^j-\bm{x}_0^i)\big)^2$, which is \cref{eq:regain_ascent}. If $\nabla r$ is $L$-Lipschitz, Taylor's theorem gives $\big|r^j-r^i-\nabla r(\bm{x}_0^i)^\top(\bm{x}_0^j-\bm{x}_0^i)\big|\le\frac{L}{2}\|\bm{x}_0^j-\bm{x}_0^i\|_2^2$ for $j\in\nbh$. Multiplying by $\|\bm{x}_0^j-\bm{x}_0^i\|_2$ and averaging over $j\in\nbh$ bounds $\big\|\tfrac{1}{n}\sum_{j\in\nbh}(r^j-r^i)(\bm{x}_0^j-\bm{x}_0^i)-\bm{d}^i\big\|_2$ by $\frac{L}{2n}\sum_{j\in\nbh}\|\bm{x}_0^j-\bm{x}_0^i\|_2^3$, and the Cauchy--Schwarz inequality shows that the inner product of the right-hand side of \cref{eq:local} with $\nabla r(\bm{x}_0^i)$ is at least
\begin{align*}
\frac{1}{n}\sum_{j\in\nbh}\big(\nabla r(\bm{x}_0^i)^\top(\bm{x}_0^j-\bm{x}_0^i)\big)^2
-\frac{L}{2n}\|\nabla r(\bm{x}_0^i)\|_2\sum_{j\in\nbh}\|\bm{x}_0^j-\bm{x}_0^i\|_2^3.
\end{align*}
\end{proof}

\begin{graythm}
\begin{restated}{Theorem~\ref{thm:one}}[Gradient-level unification of the RVM family and SFC]
Consider derivatives at fixed samples, with $R^i$ and $\bm{v}_\psi$ detached. The negative derivative of \cref{eq:gen} with respect to $\vtheta(\bm{x}_t^i,t)$ is
\begin{align*}
\lambda\underbrace{\cst{R^i\big(\vtgti-\bm{v}_\psi(\bm{x}_t^i,t)\big)}}_{\text{reward update}}+\underbrace{\can{\vold(\bm{x}_t^i,t)-\vtheta(\bm{x}_t^i,t)}}_{\text{regularization}}.\tag{\ref{eq:gen_grad}}
\end{align*}
In the following settings, \cref{eq:gen} reduces to each method, with the same gradient up to positive multiplication.
\begin{enumerate}[label=(\roman*),widest=iv,leftmargin=*]
    \item \textbf{RVM.} With $R^i=r^i_{\mathrm{grpo}}$, $\bm{v}_\psi=\vtheta$, and $\lambda=1/\beta$, \cref{eq:gen} reduces to RVM, \cref{eq:rvm}, with the anchor field $\bm{v}_{\mathrm{anc}}=\vold$ and the constant anchor coefficient $\beta(R^i)=\beta$.
    \item \textbf{DiffusionNFT.} With $R^i=\operatorname{clip}(\kappa r^i_{\mathrm{grpo}},-1,1)$ for a scale $\kappa>0$, $\bm{v}_\psi=\vold$, and $\lambda=1/\beta$, \cref{eq:gen} reduces to DiffusionNFT with the guidance strength $\beta>0$.
    \item \textbf{FlowSRL.} With $R^i=\operatorname{clip}(\kappa r^i_{\mathrm{grpo}},-1,1)$ and $\bm{v}_\psi$ the auxiliary velocity fit by \cref{eq:fit}, the gradient of \cref{eq:gen} divided by $\lambda$ tends, as $\lambda\to\infty$, to that of FlowSRL without its clipping, that is, with $\rho\to\infty$.
    \item \textbf{GuidanceNFT.} With $R^i=\operatorname{clip}(\kappa r^i_{\mathrm{grpo}},-1,1)$, $\bm{v}_\psi$ the auxiliary velocity fit by \cref{eq:fit}, $\lambda=1/\beta$, and all velocities conditional, \cref{eq:gen} reduces to GuidanceNFT with the guidance strength $\beta>0$.
\end{enumerate}
\end{restated}
\end{graythm}

\begin{proof}
The target of \cref{eq:gen} is detached, so the negative derivative of \cref{eq:gen} with respect to $\vtheta$ is $\vold+\lambda\cst{R^i(\vtgti-\bm{v}_\psi)}-\vtheta$, which is \cref{eq:gen_grad}.

(i) The negative derivative of \cref{eq:rvm} with $\beta(R^i)=\beta$ and $\bm{v}_{\mathrm{anc}}=\vold$ is $\cst{R^i(\vtgti-\vtheta)}+\can{\beta(\vold-\vtheta)}$, which is $\beta$ times \cref{eq:gen_grad} with $\bm{v}_\psi=\vtheta$ and $\lambda=1/\beta$.

(ii) DiffusionNFT~\citep{zheng2025diffusionnft} minimizes
\begin{align*}
\E_{\bm{x}^{1:G}_0\sim\piold}\Big[\tfrac{1+R^i}{2}\big\|\vold+\beta(\vtheta-\vold)-\vtgti\big\|_2^2+\tfrac{1-R^i}{2}\big\|\vold-\beta(\vtheta-\vold)-\vtgti\big\|_2^2\Big].
\end{align*}
Writing $\vold\pm\beta(\vtheta-\vold)-\vtgti=\pm\beta(\vtheta-\vold)-(\vtgti-\vold)$ and expanding the two squares gives the integrand
\begin{align*}
\beta^2\big\|\vtheta-\vold\big\|_2^2-2\beta R^i\big\langle\vtheta-\vold,\vtgti-\vold\big\rangle+\big\|\vtgti-\vold\big\|_2^2,
\end{align*}
whose negative derivative is $2\beta\big[\cst{R^i(\vtgti-\vold)}+\can{\beta(\vold-\vtheta)}\big]$. This is $2\beta^2$ times \cref{eq:gen_grad} with $\bm{v}_\psi=\vold$ and $\lambda=1/\beta$, and $2\beta^2>0$.

(iii) As $\rho\to\infty$, $\operatorname{clip}_\rho$ leaves its argument unchanged, so the target of FlowSRL in \cref{app:losses} becomes $\operatorname{sg}[\vtheta+\cst{R^i(\vtgti-\bm{v}_\psi)}]$, and the negative derivative of its loss is $\cst{R^i(\vtgti-\bm{v}_\psi)}$. The negative derivative of \cref{eq:gen} divided by $\lambda$ is $\cst{R^i(\vtgti-\bm{v}_\psi)}+\can{(\vold-\vtheta)/\lambda}$, which tends to it as $\lambda\to\infty$.

(iv) GuidanceNFT~\citep{liu2026guidancenft} minimizes the objective of (ii) with all velocities conditional and with $\bm{v}_\psi\pm\beta(\vtheta-\vold)$ in place of $\vold\pm\beta(\vtheta-\vold)$. Writing $\bm{v}_\psi\pm\beta(\vtheta-\vold)-\vtgti=\pm\beta(\vtheta-\vold)-(\vtgti-\bm{v}_\psi)$, the expansion of (ii) has the negative derivative $2\beta\big[\cst{R^i(\vtgti-\bm{v}_\psi)}+\can{\beta(\vold-\vtheta)}\big]$. This is $2\beta^2$ times \cref{eq:gen_grad} with $\lambda=1/\beta$, and $2\beta^2>0$.
\end{proof}

\begin{graythm}
\begin{restated}{Proposition~\ref{prop:art}}[Expected reward ascent of DiffusionART]
Let $r$ be bounded and differentiable with integrable gradient, and let the distribution $\piold$ of the endpoints be a smooth density that vanishes at infinity. With covariances taken over $\piold$,
\begin{align*}
\E_{\piold}[\nabla r]=-\cst{\Cov\big(r,\nabla\log\piold\big)}.\tag{\ref{eq:stein}}
\end{align*}
If $\piold=\normal(\bm{\mu},\bm{\Sigma})$, then $\nabla\log\piold=-\bm{\Sigma}^{-1}(\bm{x}_0-\bm{\mu})$, and \cref{eq:stein} becomes
\begin{align*}
\cst{\Cov(r,\bm{x}_0)}=\bm{\Sigma}\,\E_{\piold}[\nabla r],\tag{\ref{eq:cov_grad}}
\end{align*}
which has a nonnegative inner product with the mean reward gradient,
\begin{align*}
\big\langle\cst{\Cov(r,\bm{x}_0)},\E_{\piold}[\nabla r]\big\rangle=\E_{\piold}[\nabla r]^\top\bm{\Sigma}\,\E_{\piold}[\nabla r]\ge0.\tag{\ref{eq:art_expected}}
\end{align*}
\end{restated}
\end{graythm}

\begin{proof}
Integration by parts, whose boundary term vanishes since $r$ is bounded and $\piold$ vanishes at infinity, gives $\E_{\piold}[\nabla r]=\int\nabla r\,\piold\,\mathrm{d}\bm{x}_0=-\int r\,\nabla\piold\,\mathrm{d}\bm{x}_0=-\E_{\piold}[r\,\nabla\log\piold]$. Since $\E_{\piold}[\nabla\log\piold]=\int\nabla\piold\,\mathrm{d}\bm{x}_0=\zero$, the last expectation is $\cst{\Cov(r,\nabla\log\piold)}$, which gives \cref{eq:stein}.

Substituting $\nabla\log\piold=-\bm{\Sigma}^{-1}(\bm{x}_0-\bm{\mu})$ into \cref{eq:stein} gives $\E_{\piold}[\nabla r]=\bm{\Sigma}^{-1}\cst{\Cov(r,\bm{x}_0)}$, which is \cref{eq:cov_grad}. Taking the inner product of both sides of \cref{eq:cov_grad} with $\E_{\piold}[\nabla r]$ gives \cref{eq:art_expected}, which is nonnegative since $\bm{\Sigma}$ is positive semidefinite. When every endpoint moves by $\varepsilon\,\cst{\Cov(r,\bm{x}_0)}$, the expected reward changes by $\varepsilon\,\big\langle\cst{\Cov(r,\bm{x}_0)},\E_{\piold}[\nabla r]\big\rangle+o(\varepsilon)$. Therefore, a small step increases the expected reward whenever this inner product is positive.
\end{proof}

\section{Implementation Details}\label{app:impl}

\subsection{Losses}\label{app:losses}
Every run fine-tunes LoRA weights~\citep{hu2022lora}. Each method minimizes the loss below at a state $\bm{x}_t^i$, averaged over the trained states and the samples of a micro-batch, where $d$ is the number of entries of $\bm{x}_t^i$ and the superscript $i$ marks the sample as in \cref{tab:losses}. In our runs, $r^i_{\mathrm{grpo}}$ divides $r^i-\operatorname{mean}(r^{1:G})$ by the standard deviation of the rewards over all samples of the iteration plus $10^{-4}$, in place of $\operatorname{std}(r^{1:G})$.

\paragraph{RVM}
RVM minimizes
\begin{align*}
\frac{R^i}{w}\cdot\frac{t^2\big\|\bm{v}^i_\theta-\vtgti\big\|_2^2}{\operatorname{sg}\big[\max\big(t\,\big\|\bm{v}^i_\theta-\vtgti\big\|_1,\,10^{-5}d\big)\big]}+\frac{10^{-4}}{d}\big\|\bm{v}^i_\theta-\bm{v}^i_{\mathrm{ref}}\big\|_2^2,
\end{align*}
where $w$ is the CFG scale of the run, $\vref$ is the pretrained velocity, and $R^i=0.1\,\big(r^i-\operatorname{mean}(r^{1:G})\big)$ is centered within the prompt but not divided by a standard deviation. On Wan2.1-T2V-1.3B, $R^i=0.1\,r^i_{\mathrm{grpo}}$, and the second term is omitted.

\paragraph{DiffusionNFT and GuidanceNFT}
DiffusionNFT minimizes
\begin{align*}
&\frac{1+R^i}{2\kappa\beta}\cdot\frac{t^2\big\|\bm{v}^i_{\mathrm{old}}+\beta(\bm{v}^i_\theta-\bm{v}^i_{\mathrm{old}})-\vtgti\big\|_2^2}{\operatorname{sg}\big[\max\big(t\,\big\|\bm{v}^i_{\mathrm{old}}+\beta(\bm{v}^i_\theta-\bm{v}^i_{\mathrm{old}})-\vtgti\big\|_1,\,10^{-5}d\big)\big]}\\
&+\frac{1-R^i}{2\kappa\beta}\cdot\frac{t^2\big\|\bm{v}^i_{\mathrm{old}}-\beta(\bm{v}^i_\theta-\bm{v}^i_{\mathrm{old}})-\vtgti\big\|_2^2}{\operatorname{sg}\big[\max\big(t\,\big\|\bm{v}^i_{\mathrm{old}}-\beta(\bm{v}^i_\theta-\bm{v}^i_{\mathrm{old}})-\vtgti\big\|_1,\,10^{-5}d\big)\big]}+\frac{10^{-4}}{d}\big\|\bm{v}^i_\theta-\bm{v}^i_{\mathrm{ref}}\big\|_2^2,
\end{align*}
with $R^i=\operatorname{clip}(\kappa r^i_{\mathrm{grpo}},-1,1)$, $\kappa=0.2$, and the guidance strength $\beta=0.1$. Up to a detached positive factor per sample and term, it is the objective in the proof of \cref{thm:one}~(ii). GuidanceNFT minimizes the same loss with $\bm{v}^i_\psi\pm\beta(\bm{v}^i_\theta-\bm{v}^i_{\mathrm{old}})$ in place of $\bm{v}^i_{\mathrm{old}}\pm\beta(\bm{v}^i_\theta-\bm{v}^i_{\mathrm{old}})$ and all velocities conditional.

\paragraph{FlowSRL}
FlowSRL minimizes
\begin{align*}
\frac{1}{d}\big\|\bm{v}^i_\theta-\operatorname{sg}\big[\bm{v}^i_{\mathrm{ref}}+\operatorname{clip}_\rho\big(\bm{v}^i_\theta+R^i(\vtgti-\bm{v}^i_\psi)-\bm{v}^i_{\mathrm{ref}}\big)\big]\big\|_2^2+\frac{10^{-2}}{d}\big\|\bm{v}^i_\theta-\bm{v}^i_{\mathrm{ref}}\big\|_2^2,
\end{align*}
with $R^i=\operatorname{clip}(\kappa r^i_{\mathrm{grpo}},-1,1)$, $\kappa=0.2$, and $\rho=0.7$. It evaluates the loss at $\bm{x}_t^i=(1-t)\bm{x}_0^i+t\bm{\epsilon}^i$ with fresh noise $\bm{\epsilon}^i\sim\normal(\zero,\I)$ and $t\sim\unif(0,1)$ floored at $10^{-3}$.

\paragraph{FlowSFC}
FlowSFC minimizes
\begin{align*}
\frac{t^2}{d}\bigg\|\bm{v}^i_\theta-\operatorname{sg}\bigg[\bm{v}^i_{\mathrm{old}}+\lambda R^i\,\frac{d\,\big(\vtgti-\bm{v}^i_\psi\big)}{\max\big(t\,\big\|\vtgti-\bm{v}^i_\psi\big\|_1,\,10^{-5}d\big)}\bigg]\bigg\|_2^2+\frac{10^{-4}}{d}\big\|\bm{v}^i_\theta-\bm{v}^i_{\mathrm{ref}}\big\|_2^2,
\end{align*}
with $R^i=\operatorname{clip}(\kappa r^i_{\mathrm{grpo}},-1,1)$, $\kappa=0.2$, and $\lambda=10$, or $\lambda=2$ with off-policy rollouts, on Wan2.1, and in one of the two FlowSFC runs of \cref{fig:famdiv_sfc_traj}. \Cref{prop:valid} is stated for \cref{eq:gen}, which does not contain this normalization. With CFG, every velocity of its loss is conditional. Its states and auxiliary velocity $\bm{v}_\psi$ are those of GuidanceNFT in \cref{app:methods}. On the few-step models, $\bm{v}_\psi$ is fitted on the schedule of the DMD student in \cref{app:hparams}.

\paragraph{DiffusionART and FlowSEC}
DiffusionART minimizes
\begin{align*}
\frac{t}{d}\,\Big\|\bm{v}^i_\theta-\operatorname{sg}\Big[\bm{v}^i_{\mathrm{old}}-\frac{\Cov(r,\bm{x}_0)}{\mathrm{RMS}}\Big]\Big\|_2^2
\end{align*}
at the states of the ODE trajectories, and FlowSEC minimizes the same loss with $\tfrac{\lambda}{n\,\mathrm{RMS}}\sum_{j\in\nbh}(r^j-r^i)(\bm{x}_0^j-\bm{x}_0^i)$ of \cref{eq:target} in place of $\Cov(r,\bm{x}_0)/\mathrm{RMS}$ and with $\lambda=1$. Both also use the regularization of DiffusionART~\citep{wan2026diffusionart} with $\nu=0.8$ and $\delta=10^{-5}$.

\paragraph{Few-step models}
On the flow map, each method trains the diagonal $\bm{F}_\theta(\bm{x}_t,t,t)$ in place of $\vtheta(\bm{x}_t,t)$ and adds \cref{eq:map} divided by $d$. On the DMD student, each method adds \cref{eq:dmd} divided by $2d$, evaluated at the states of its own loss.

\subsection{Hyperparameters and Settings}\label{app:hparams}
\Cref{tab:hparams} lists the settings of the six experiments, \cref{tab:hparams_runs} lists the optimization of each run, and \cref{tab:hparams_methods} lists the constants of each method. Every run uses AdamW with momentum coefficients $0.9$ and $0.999$, $\epsilon=10^{-8}$, and weight decay $10^{-4}$. On SD3.5-M and Wan2.1-T2V-1.3B, the rollouts are drawn with a deterministic ODE sampler~\citep{zhang2023fast, zhang2023gddim}, namely DPM-Solver-2~\citep{lu2022dpmsolver}. The training prompts for Wan2.1 are those of Self Forcing~\citep{huang2025selfforcing}.

\begin{table}[h]
\centering
\caption{\textbf{Settings of the six experiments} in \cref{tab:main,tab:wan,tab:fewstep}. The reward weights are in the order of the rewards in \cref{app:rewards}.}
\label{tab:hparams}
\small
\setlength{\tabcolsep}{2pt}
\renewcommand{\arraystretch}{1.15}
\begin{tabular*}{\textwidth}{@{\extracolsep{\fill}}l cccccc}
\toprule
Setting & \specialcell{SD3.5-M\\without CFG} & \specialcell{SD3.5-M\\with CFG} & \specialcell{SD3.5-M\\off-policy\\with CFG} & \specialcell{4-jump\\flow map} & \specialcell{4-step\\DMD student} & \specialcell{Wan2.1-\\T2V-1.3B} \\
\midrule
Initialization & SD3.5-M & SD3.5-M & SD3.5-M & MeanFlowNFT & SenseFlow & \specialcell{Wan2.1-\\T2V-1.3B} \\
Resolution & $512\times512$ & $512\times512$ & $512\times512$ & $512\times512$ & $512\times512$ & \specialcell{$480\times832$\\$53$ frames} \\
Rollout sampler & \specialcell{DPM-Solver-2\\$10$ steps} & \specialcell{DPM-Solver-2\\$10$ steps} & \specialcell{DPM-Solver-2\\$10$ steps} & $4$ jumps & \specialcell{re-noising\\$4$ steps} & \specialcell{DPM-Solver-2\\$16$ steps} \\
Rollout CFG scale & $1$ & $3$ & $3$ & $1$ & $1$ & $5$ \\
\specialcelll{Prompts per\\iteration} & $48$ & $48$ & $48$ & $48$ & $48$ & $32$ \\
Group size $G$ & $24$ & $24$ & $24$ & $24$ & $24$ & $8$ \\
\specialcelll{Trained states\\per sample} & \specialcell{$9$ of $10$\\grid times} & \specialcell{$9$ of $10$\\grid times} & \specialcell{$9$ of $10$\\grid times} & \specialcell{$4$ jump starts\\or $8$ random\\times} & \specialcell{$4$ grid\\times} & \specialcell{$15$ of $16$\\grid times} \\
\midrule
LoRA rank, alpha & $32$, $64$ & $32$, $64$ & $32$, $64$ & $32$, $64$ & $32$, $64$ & $128$, $64$ \\
\specialcelll{Gradient\\clipping norm} & $5$ & $5$ & $5$ & $5$ & $5$ & $1$ \\
Precision & FP32 & FP32 & FP32 & BF16 & FP32 & BF16 \\
\midrule
Reward weights & $1,1,1,1$ & $1,1,1,1$ & $1,1,1,1$ & $1,1.5,1,2$ & $1,1,1,1$ & \specialcell{$1.5,1,0.1,$\\$0.1,0.7$} \\
Extra term & none & none & none & \cref{eq:map} & \cref{eq:dmd} & none \\
\bottomrule
\end{tabular*}
\end{table}

\paragraph{Iterations and off-policy rollouts}
Each iteration samples $G$ rollouts for each of its prompts with $\piold$ and scores them. The model is then updated in passes over these samples. Each pass shuffles the samples and splits them into disjoint batches, one for each optimizer update, and every sample of a batch is trained at all of its trained states. With $P$ passes of $U$ updates, each sample thus enters $P$ of the $PU$ updates of the iteration. After the last update, $\piold$ is set to the current model. Except for the off-policy runs, every run takes one pass, so each sample enters one update. The off-policy runs take $P=4$ passes of $U=4$ updates over the $1{,}152$ samples of an iteration. Each update therefore uses $288$ samples, and each sample enters $4$ of the $16$ updates. Only the first update is taken at $\vtheta=\vold$, and the other $15$ updates train the model on samples of an earlier model. RVM, FlowSRL, and DiffusionART with CFG and RVM on the flow map stopped earlier than the other runs of their settings and are reported at their last checkpoints. The runs of \cref{fig:passes} with $P=1$, $2$, and $4$ sample $24$, $48$, and $96$ prompts per iteration, so $U=2$, $4$, and $8$ updates of $288$ samples form one pass. They share all other settings with the off-policy run of FlowSEC in \cref{tab:main}. Each run is trained for $119{,}808$ generated samples. The checkpoints in \cref{fig:passes} are at $40{,}320$, $80{,}640$, and $119{,}808$ samples, except that the first one with $P=4$ is at $41{,}472$. The training curves of \cref{fig:passes} are averaged over about $4{,}600$ generated samples.

\begin{table}[h]
\centering
\caption{\textbf{Optimization of each run.} The states are forward-noised endpoints (forward) or states of the rollout sampler (rollout), and the iteration is the one reported in \cref{tab:main,tab:wan,tab:fewstep}. $^\ast$With fresh times from $\unif(0,1)$.}
\label{tab:hparams_runs}
\small
\setlength{\tabcolsep}{4pt}
\renewcommand{\arraystretch}{1}
\begin{tabular*}{\textwidth}{@{\extracolsep{\fill}}l l cccccc}
\toprule
Setting & Method & Passes & \specialcell{Updates\\per pass} & \specialcell{Samples\\per update} & \specialcell{Learning\\rate} & States & Iteration \\
\midrule
\multirow{6}{*}{\specialcelll{SD3.5-M\\without CFG}}
& DiffusionNFT & $1$ & $1$ & $1{,}152$ & $3\times10^{-4}$ & forward & $70$ \\
& RVM & $1$ & $1$ & $1{,}152$ & $3\times10^{-4}$ & forward & $70$ \\
& GuidanceNFT & $1$ & $2$ & $576$ & $3\times10^{-4}$ & forward & $70$ \\
& \textbf{FlowSFC} & $1$ & $2$ & $576$ & $3\times10^{-4}$ & forward & $70$ \\
& DiffusionART & $1$ & $2$ & $576$ & $3\times10^{-4}$ & rollout & $70$ \\
& \textbf{FlowSEC} & $1$ & $2$ & $576$ & $3\times10^{-4}$ & rollout & $70$ \\
\midrule
\multirow{7}{*}{\specialcelll{SD3.5-M\\with CFG}}
& DiffusionNFT & $1$ & $1$ & $1{,}152$ & $10^{-4}$ & forward & $84$ \\
& RVM & $1$ & $1$ & $1{,}152$ & $10^{-4}$ & rollout & $43$ \\
& FlowSRL & $1$ & $1$ & $1{,}152$ & $3\times10^{-4}$ & forward$^\ast$ & $70$ \\
& GuidanceNFT & $1$ & $2$ & $576$ & $3\times10^{-4}$ & forward & $84$ \\
& \textbf{FlowSFC} & $1$ & $2$ & $576$ & $3\times10^{-4}$ & forward & $84$ \\
& DiffusionART & $1$ & $2$ & $576$ & $3\times10^{-4}$ & rollout & $70$ \\
& \textbf{FlowSEC} & $1$ & $2$ & $576$ & $3\times10^{-4}$ & rollout & $84$ \\
\midrule
\multirow{5}{*}{\specialcelll{SD3.5-M\\off-policy\\with CFG}}
& RVM & $4$ & $4$ & $288$ & $10^{-4}$ & rollout & $35$ \\
& GuidanceNFT & $4$ & $4$ & $288$ & $3\times10^{-4}$ & forward & $35$ \\
& \textbf{FlowSFC} & $4$ & $4$ & $288$ & $3\times10^{-4}$ & forward & $35$ \\
& DiffusionART & $4$ & $4$ & $288$ & $3\times10^{-4}$ & rollout & $35$ \\
& \textbf{FlowSEC} & $4$ & $4$ & $288$ & $3\times10^{-4}$ & rollout & $35$ \\
\midrule
\multirow{4}{*}{\specialcelll{4-jump\\flow map}}
& RVM & $1$ & $1$ & $1{,}152$ & $3\times10^{-4}$ & forward & $31$ \\
& GuidanceNFT & $1$ & $2$ & $576$ & $3\times10^{-4}$ & forward & $140$ \\
& \textbf{FlowSFC} & $1$ & $2$ & $576$ & $3\times10^{-4}$ & forward & $84$ \\
& \textbf{FlowSEC} & $1$ & $2$ & $576$ & $3\times10^{-4}$ & rollout & $140$ \\
\midrule
\multirow{4}{*}{\specialcelll{4-step\\DMD student}}
& RVM & $1$ & $1$ & $1{,}152$ & $3\times10^{-4}$ & rollout & $140$ \\
& GuidanceNFT & $1$ & $2$ & $576$ & $3\times10^{-4}$ & forward & $140$ \\
& \textbf{FlowSFC} & $1$ & $2$ & $576$ & $3\times10^{-4}$ & forward & $140$ \\
& \textbf{FlowSEC} & $1$ & $2$ & $576$ & $3\times10^{-4}$ & rollout & $140$ \\
\midrule
\multirow{5}{*}{\specialcelll{Wan2.1-\\T2V-1.3B}}
& RVM & $1$ & $2$ & $128$ & $5\times10^{-5}$ & rollout & $45$ \\
& GuidanceNFT & $1$ & $2$ & $128$ & $5\times10^{-5}$ & forward & $36$ \\
& \textbf{FlowSFC} & $1$ & $2$ & $128$ & $5\times10^{-5}$ & forward & $36$ \\
& DiffusionART & $1$ & $2$ & $128$ & $5\times10^{-5}$ & rollout & $36$ \\
& \textbf{FlowSEC} & $1$ & $2$ & $128$ & $5\times10^{-5}$ & rollout & $45$ \\
\bottomrule
\end{tabular*}
\end{table}

\begin{table}[h]
\centering
\caption{\textbf{Constants of each method} in the losses of \cref{app:losses}. \Cref{app:methods} describes the fit of the auxiliary velocity $\bm{v}_\psi$.}
\label{tab:hparams_methods}
\small
\setlength{\tabcolsep}{4pt}
\renewcommand{\arraystretch}{1.15}
\begin{tabular*}{\textwidth}{@{\extracolsep{\fill}}l l l c c l}
\toprule
Method & $R^i$ & Constants & \specialcell{Regularization\\weight} & \specialcell{Initial\\$\bm{v}_\psi$} & Fit of $\bm{v}_\psi$ \\
\midrule
RVM & $0.1\,\big(r^i-\operatorname{mean}(r^{1:G})\big)$ & -- & $10^{-4}$ & -- & -- \\
DiffusionNFT & $\operatorname{clip}(\kappa r^i_{\mathrm{grpo}},-1,1)$ & $\kappa=0.2$, $\beta=0.1$ & $10^{-4}$ & -- & -- \\
FlowSRL & $\operatorname{clip}(\kappa r^i_{\mathrm{grpo}},-1,1)$ & $\kappa=0.2$, $\rho=0.7$ & $10^{-2}$ & zero & \specialcelll{$1$ step per iteration\\on $192$ states} \\
GuidanceNFT & $\operatorname{clip}(\kappa r^i_{\mathrm{grpo}},-1,1)$ & $\kappa=0.2$, $\beta=0.1$ & $10^{-4}$ & policy & \specialcelll{$100$ warm-up steps, $1$ pass\\per iteration, EMA $0.9$\\(DMD student: \cref{app:hparams})} \\
\textbf{FlowSFC} & $\operatorname{clip}(\kappa r^i_{\mathrm{grpo}},-1,1)$ & $\kappa=0.2$, $\lambda\in\{2,10\}$ & $10^{-4}$ & policy & \specialcelll{that of GuidanceNFT\\(few-step models: \cref{app:hparams})} \\
DiffusionART & -- & $\nu=0.8$, $\delta=10^{-5}$ & -- & -- & -- \\
\textbf{FlowSEC} & -- & \specialcelll{$\lambda=1$, $n=4$, $s=0.1$,\\$\nu=0.8$, $\delta=10^{-5}$} & -- & -- & -- \\
\bottomrule
\end{tabular*}
\end{table}

\paragraph{CFG}
On SD3.5-M, the negative prompt is empty, and its branch is computed by the same model as the conditional branch, not by the frozen pretrained model. On Wan2.1-T2V-1.3B, the negative prompt is the default one of Wan2.1, and its branch is computed by the frozen pretrained model. In full CFG (FC), the regressed velocity is $\bm{v}^w_\theta$ with the gradient through the conditional branch and the branch of the negative prompt detached, and the other velocities of the loss are guided with the same scale. In rollout CFG (RC), every velocity of the loss is conditional. DiffusionART uses FC with off-policy rollouts and on Wan2.1-T2V-1.3B, and RC otherwise. FlowSEC uses RC on SD3.5-M and FC on Wan2.1-T2V-1.3B. With off-policy rollouts and FC, FlowSEC reaches an OCR accuracy of $0.906$ at iteration $35$, below the $0.930$ of DiffusionART. It is above DiffusionART on the other five metrics of \cref{tab:main} and in both Vendi scores of \cref{fig:famdiv_sec_off}.

\paragraph{Flow map}
The flow map is the 4-jump map of MeanFlowNFT~\citep{huang2026meanflownft}, which has the guidance scale $4.5$ distilled into it, jumps on the times $(1,0.9,0.75,0.5,0)$, and is sampled without CFG. FlowSEC trains at the four jump starts of each rollout, and RVM, GuidanceNFT, and FlowSFC at $8$ forward-noised states per sample with times drawn from $\unif(0,1)$. The auxiliary velocity of GuidanceNFT takes $2$ steps per iteration on its schedule in \cref{app:methods}, and that of FlowSFC takes $10$ on the schedule of the DMD student below. The consistency loss \cref{eq:map} uses $8$ forward-noised states per sample and $h=0.01$.

\paragraph{DMD student}
The DMD student is SenseFlow~\citep{ge2025senseflow} with its re-noising sampler at the times $(1,0.9,0.75,0.5)$. For FlowSEC, the fresh noise of every step of this sampler is grouped into noise neighborhoods as the initial noise in \cref{eq:noise}. In \cref{eq:dmd}, $\vref$ is the frozen SD3.5-M with a CFG scale drawn from $\unif(2,8)$ at every call and an empty negative prompt, $\tau$ is drawn from the time grid of SenseFlow on $[0.06,0.99]$, and $\mathrm{MAE}$ is floored at $10^{-5}$. The auxiliary velocity $\bm{v}_\psi$ of \cref{eq:dmd} is SD3.5-M with a zero-initialized LoRA adapter of rank $32$. It is trained by flow matching on the detached samples of the student in its own AdamW optimizer with the learning rate $10^{-4}$, taking $400$ steps before the first policy update and $5$ steps before each policy update. GuidanceNFT and FlowSFC use the same auxiliary velocity, fitted on this schedule, as their $\bm{v}_\psi$.

\paragraph{Reward with two bumps}
In \cref{fig:twobump}, three quarters of the base samples lie near the right bump. The first update is that of a group of $64$ samples from noise neighborhoods of $4$, and its arrows are drawn on a square-root scale. The samples after fine-tuning are in $32$ dimensions for one seed. FlowSEC caps the length of each direction at twice the median length of the directions in its group.

\subsection{Rewards}\label{app:rewards}
On SD3.5-M, the reward of a sample is the weighted sum of four scores, with the weights of \cref{tab:hparams}. OCR accuracy compares the text that PaddleOCR reads in the image with the quoted text of the prompt, after removing spaces and lowercasing both. It is one minus the Levenshtein distance between the two texts, capped at the length of the quoted text, divided by that length, and it is $1$ when the read text contains the quoted text. PickScore~\citep{kirstain2023pick} is the score of the PickScore model divided by $26$. CLIPScore~\citep{hessel2021clipscore} is the cosine similarity between the CLIP ViT-L/14 embeddings~\citep{radford2021learning} of the prompt and the image. HPSv2.1~\citep{wu2023hpsv2} is the score of the HPSv2.1 model.

On Wan2.1-T2V-1.3B, we use the reward mixture of RVM~\citep{choi2026scaling}, with the weights of \cref{tab:hparams}. It sums the text alignment (TA) and motion quality (MQ) scores of VideoAlign~\citep{liu2025videoalign}, two HPSv3 scores~\citep{ma2025hpsv3}, and the dynamic-tracking reward (DT) of RVM. HPSv3-general averages the HPSv3 scores of $4$ frames for the fixed prompt ``A high-quality image'', and HPSv3-percentile averages the top $30\%$ of the HPSv3 scores of $4$ frames for the prompt of the video. DT measures motion with RAFT~\citep{teed2020raft} on $8$ pairs of adjacent frames. For each pair, it takes the mean flow magnitude $m_k$ of the $5\%$ fastest pixels, and it averages $\min(m_k/\tau,1)$ over the pairs, where $\tau=6\min(H,W)/256$ is the motion threshold of VBench.

\subsection{Methods}\label{app:methods}
\paragraph{RVM}
RVM follows the OCR recipe of \citet{choi2026rethinking} with one optimizer update per iteration. Without CFG, it trains at states forward-noised at the grid times of each rollout. With CFG, it uses FC, the learning rate $10^{-4}$, and the states of the guided sampler. On Wan2.1-T2V-1.3B with CFG, it follows the video recipe of \citet{choi2026scaling} with two optimizer updates per iteration, FC, and the states of the guided sampler.

\paragraph{DiffusionNFT}
DiffusionNFT takes one optimizer update per iteration at states forward-noised at the grid times of each rollout. With CFG, it uses FC and the learning rate $10^{-4}$.

\paragraph{FlowSRL}
The auxiliary velocity $\bm{v}_\psi$ of FlowSRL is a LoRA adapter on the same network, initialized at zero and trained by flow matching \cref{eq:fit} on the endpoints of the iteration with the learning rate $3\times10^{-4}$. It takes one AdamW step per iteration after the policy updates, on $192$ forward-noised states. FlowSRL uses FC, and $\bm{v}_\psi$ is fitted and evaluated with CFG at scale $3$. FlowSRL takes one optimizer update per iteration.

\paragraph{GuidanceNFT}
GuidanceNFT evaluates every velocity of its loss on the conditional branch, which is RC under CFG, at states forward-noised at the grid times of each rollout. Its auxiliary velocity $\bm{v}_\psi$, the center of its two terms, is a LoRA adapter on the same network, initialized at the policy and trained by flow matching \cref{eq:fit} on the conditional branch, with the learning rate $3\times10^{-4}$ and gradients clipped at norm $1$. Before the first iteration, it takes $100$ optimizer steps on one iteration of rollouts of the initial policy, each at $4$ random times per endpoint. In each iteration, it then takes one pass over the endpoints at their grid times before the policy updates, with as many optimizer steps as the policy, and the policy updates use its exponential moving average with decay $0.9$. On the DMD student, $\bm{v}_\psi$ is fitted on the schedule in \cref{app:hparams}.

\paragraph{DiffusionART and FlowSEC}
DiffusionART and FlowSEC train at the states of the ODE trajectories. They scale the directions of each prompt to RMS $1$ over its samples. FlowSEC forms $G/n$ noise neighborhoods of $n=4$ samples with $s=0.1$ in each group, $6$ on SD3.5-M and $2$ on Wan2.1.

\subsection{Evaluation Metrics}\label{app:metrics}
We evaluate the non-EMA LoRA weights on the $1{,}018$ test prompts of the OCR task with $8$ seeds each. SD3.5-M is sampled by its Euler ODE sampler with $40$ steps at the CFG scale of its rollouts, the flow map by its $4$ jumps, and the DMD student by its $4$-step sampler. On Wan2.1-T2V-1.3B, each run generates one video for each of the $946$ prompts of VBench~\citep{huang2024vbench} from its extended rewrite, by the rollout sampler of \cref{tab:hparams} at the CFG scale $5$. The videos are scored by the official VBench protocol. Dyn.\ Degree is the dynamic-degree dimension, one of the seven quality dimensions averaged into Quality. Overall weights Quality and Semantic $4{:}1$, as in VBench. The KL divergence in \cref{tab:wan} is approximated by the mean squared difference between the velocities of the fine-tuned and pretrained models at the CFG scale $5$, averaged over forward-noised states of the reported iteration, or over the rollout states for RVM. In \cref{fig:passes}, it is computed in the same way from the conditional velocities. Besides the four scores of \cref{app:rewards}, we report ImageReward~\citep{xu2023imagereward} and the LAION aesthetic score, which are not used in training. Vendi scores~\citep{friedman2022vendi} use the cosine kernel of L2-normalized CLIP ViT-L/14 or DINOv2-L~\citep{oquab2023dinov2} embeddings. They are computed over the $8$ samples of a prompt and averaged over prompts. Recall~\citep{kynkaanniemi2019improved} and coverage~\citep{naeem2020reliable} compare the $8$ samples of a prompt with $8$ samples of the base model from $8$ other seeds, with $k=3$ nearest neighbors under the cosine distance of DINOv2-L embeddings, and are averaged over prompts. In \cref{fig:eff}, the time of an iteration is measured on $4$ H100 GPUs, and that of FlowSFC includes the fit of the auxiliary velocity. On Wan2.1-T2V-1.3B, only the run of FlowSEC applies CFG in the loss, so its updates take longer. The training rewards in \cref{fig:eff,fig:curves} are exponential moving averages with factor $0.3$.

\section{Reward-Corrected Distribution Matching}\label{app:dmd}
In \cref{sec:fewstep}, we fine-tune a DMD student with the sum of a reward fine-tuning loss and the DMD loss. Here, we study an alternative in which the reward enters the DMD update itself. We derive this update, approximate it with the two types of centering, give an algorithm, and relate it to SPM and Ry-DMD. This section is a theoretical discussion, and exploring this update in experiments is an interesting direction for future work.

\paragraph{Motivation}
DMD trains a few-step student to match the distribution of a frozen teacher~\citep{yin2023onestep, yin2024improved}. When the student generates samples with high rewards more often than the teacher, matching the teacher can counteract this improvement. In \cref{eq:dmd}, the auxiliary velocity $\bm{v}_\psi$ is fit to the samples of the student and subtracted from the velocity $\vref$ of the teacher. Thus, $\bm{v}_\psi$ is the center of the DMD update, and we account for the reward by correcting this center.

\paragraph{Reward correction of the student distribution}
For a fixed prompt, let $\pitheta$ and $\piref$ denote the distributions of the endpoints of the student and the teacher, respectively. We consider reward maximization with a KL penalty relative to the teacher distribution~\citep{jiang2025distribution, huang2026reinforcing},
\begin{align}\label{eq:rc_obj}
\min_\theta\;\operatorname{KL}(\pitheta\,\|\,\piref)-\lambda\,\E_{\pitheta}[r(\bm{x}_0)],
\end{align}
where $\lambda>0$ is the weight of the reward. The minimizer over all distributions, which we call the optimal distribution, is proportional to $\piref(\bm{x}_0)\,e^{\lambda r(\bm{x}_0)}$. This suggests removing the effect of the reward from the student distribution before matching it to the teacher distribution. For the sampling policy $\piold$, we define the reward-corrected distribution
\begin{align}\label{eq:rc_dist}
\pi^-_{\mathrm{old}}(\bm{x}_0)\propto\piold(\bm{x}_0)\,e^{-\lambda r(\bm{x}_0)}.
\end{align}
When $\piold$ is the optimal distribution, this correction recovers the teacher distribution, $\pi^-_{\mathrm{old}}=\piref$. The following lemma shows that the same correction gives the gradient of \cref{eq:rc_obj} at the start of each iteration, when $\pitheta=\piold$.

\begin{graythm}
\begin{lemma}[Reward correction]\label[lemma]{lem:rc}
Let $\piold=\pi_{\theta_{\mathrm{old}}}$, and let $\operatorname{KL}(\pitheta\,\|\,\piref)$, $\operatorname{KL}(\pitheta\,\|\,\piold)$, and $\E_{\pitheta}[r(\bm{x}_0)]$ be finite and differentiable in a neighborhood of $\theta_{\mathrm{old}}$. With $\pi^-_{\mathrm{old}}$ held fixed,
\begin{align}\label{eq:rc_grad}
\nabla_\theta\Big(\operatorname{KL}(\pitheta\,\|\,\piref)-\lambda\,\E_{\pitheta}[r(\bm{x}_0)]\Big)\Big|_{\theta=\theta_{\mathrm{old}}}=\nabla_\theta\,\E_{\pitheta}\bigg[\log\frac{\pi^-_{\mathrm{old}}(\bm{x}_0)}{\piref(\bm{x}_0)}\bigg]\bigg|_{\theta=\theta_{\mathrm{old}}}.
\end{align}
\end{lemma}
\end{graythm}

\begin{proof}
By \cref{eq:rc_dist}, $\log\pi^-_{\mathrm{old}}(\bm{x}_0)=\log\piold(\bm{x}_0)-\lambda r(\bm{x}_0)-\log\E_{\piold}[e^{-\lambda r(\bm{x}_0)}]$. Therefore, the objective in \cref{eq:rc_obj} equals
\begin{align*}
\operatorname{KL}(\pitheta\,\|\,\piold)+\E_{\pitheta}\bigg[\log\frac{\pi^-_{\mathrm{old}}(\bm{x}_0)}{\piref(\bm{x}_0)}\bigg]+\log\E_{\piold}\big[e^{-\lambda r(\bm{x}_0)}\big].
\end{align*}
The first term attains its minimum at $\theta=\theta_{\mathrm{old}}$, so its gradient is zero there. The last term does not depend on $\theta$.
\end{proof}

\paragraph{DMD update with the corrected center}
As in DMD, we compare the two distributions in \cref{eq:rc_grad} at different noise levels, where their scores can be learned. Let $\bm{x}_0^i\sim\pitheta$ be an endpoint of the student, which is its clean sample $\hat{\bm{x}}_0$ in \cref{eq:dmd} at the last step. Let $\bm{x}_\tau^i=(1-\tau)\bm{x}_0^i+\tau\bm{\epsilon}^i$ be the endpoint noised again with $\bm{\epsilon}^i\sim\normal(\zero,\I)$ at a random time $\tau\in(0,1)$. We replace the expectation on the right-hand side of \cref{eq:rc_grad} by
\begin{align}\label{eq:rc_surrogate}
\E_{\bm{x}_0^i\sim\pitheta,\,\tau,\,\bm{\epsilon}^i}\bigg[\frac{\tau^2}{(1-\tau)^2}\,\log\frac{\pi^-_{\mathrm{old},\tau}(\bm{x}_\tau^i)}{\pi_{\mathrm{ref},\tau}(\bm{x}_\tau^i)}\bigg],
\end{align}
where $\pi^-_{\mathrm{old},\tau}$ and $\pi_{\mathrm{ref},\tau}$ are the distributions of $\bm{x}_\tau^i$ when $\bm{x}_0^i$ is drawn from $\pi^-_{\mathrm{old}}$ and $\piref$, respectively. When $\bm{x}_0^i$ is drawn from a distribution $\pi$, the score of the distribution of $\bm{x}_\tau^i$ is $\big((1-\tau)\,\E_{\pi}[\bm{x}_0^i\mid\bm{x}_\tau^i]-\bm{x}_\tau^i\big)/\tau^2$. Thus, for fixed $\tau$ and $\bm{\epsilon}^i$, the negative gradient of the integrand in \cref{eq:rc_surrogate} with respect to $\bm{x}_0^i$ is the difference between two predictions of the endpoint,
\begin{align}\label{eq:rc_update}
\E_{\piref}[\bm{x}_0^i\mid\bm{x}_\tau^i]-\E_{\pi^-_{\mathrm{old}}}[\bm{x}_0^i\mid\bm{x}_\tau^i].
\end{align}
Therefore, the following student loss has the same gradient as \cref{eq:rc_surrogate},

\graybox{%
\begin{align}\label{eq:rc_dmd}
\cL^-_{\mathrm{dmd}}=\E_{\bm{x}_0^i\sim\pitheta,\,\tau,\,\bm{\epsilon}^i}\Big[\tfrac12\big\|\ctr{\bm{x}_0^i}-\csg{\operatorname{sg}\big[}\bm{x}_0^i+\E_{\piref}[\bm{x}_0^i\mid\bm{x}_\tau^i]-\E_{\pi^-_{\mathrm{old}}}[\bm{x}_0^i\mid\bm{x}_\tau^i]\csg{\big]}\big\|_2^2\Big].
\end{align}
}

The auxiliary velocity of DMD estimates the center $\E_{\piold}[\bm{x}_0^i\mid\bm{x}_\tau^i]$. The loss in \cref{eq:rc_dmd} follows AMD~\citep{bai2026optimizing} and replaces it with the reward-corrected center $\E_{\pi^-_{\mathrm{old}}}[\bm{x}_0^i\mid\bm{x}_\tau^i]$. AMD learns this center by fitting its auxiliary model to the samples of $\piold$ with the weight $e^{-R^i}$ on each sample, where the advantage $R^i$ takes the place of $\lambda r(\bm{x}_0^i)$.

In \cref{eq:rc_update}, the teacher gives the first term. By Bayes' rule, the second term is an importance-weighted mean over the samples of $\piold$,
\begin{align}\label{eq:rc_ratio}
\E_{\pi^-_{\mathrm{old}}}[\bm{x}_0^i\mid\bm{x}_\tau^i]=\frac{\E_{\piold}\big[e^{-\lambda r^i}\bm{x}_0^i\mid\bm{x}_\tau^i\big]}{\E_{\piold}\big[e^{-\lambda r^i}\mid\bm{x}_\tau^i\big]},
\end{align}
where $r^i=r(\bm{x}_0^i)$ is the reward of the $i$-th sample. However, the importance weights $e^{-\lambda r^i}$ can have a high variance, since a few samples with low rewards can dominate both expectations. Therefore, we approximate this term to first order in $\lambda$, which requires no importance weights. \Cref{app:dmd_types} gives two such approximations, \cref{eq:rc_sfc_update} with SFC and \cref{eq:rc_sec_update} with SEC.

\subsection{Reward Correction and the Two Types of Centering}\label{app:dmd_types}
To first order in $\lambda$, the correction in \cref{eq:rc_dist} changes the center of DMD by a conditional covariance. We approximate this covariance in two ways, which correspond to SFC and SEC.

\begin{graythm}
\begin{proposition}[Reward correction of the center]\label[proposition]{prop:rc_mean}
Let $r$ be bounded and $\E_{\piold}[\|\bm{x}_0^i\|_2]<\infty$. Then, as $\lambda\to0$,
\begin{align}\label{eq:rc_mean}
\E_{\pi^-_{\mathrm{old}}}[\bm{x}_0^i\mid\bm{x}_\tau^i]=\E_{\piold}[\bm{x}_0^i\mid\bm{x}_\tau^i]-\lambda\,\crt{\Cov_{\piold}(r^i,\bm{x}_0^i\mid\bm{x}_\tau^i)}+O(\lambda^2).
\end{align}
\end{proposition}
\end{graythm}

\begin{proof}
At $\lambda=0$, the derivative of \cref{eq:rc_ratio} with respect to $\lambda$ is $-\E_{\piold}[r^i\bm{x}_0^i\mid\bm{x}_\tau^i]+\E_{\piold}[r^i\mid\bm{x}_\tau^i]\,\E_{\piold}[\bm{x}_0^i\mid\bm{x}_\tau^i]=-\crt{\Cov_{\piold}(r^i,\bm{x}_0^i\mid\bm{x}_\tau^i)}$. Since $r$ is bounded and $\E_{\piold}[\|\bm{x}_0^i\|_2\mid\bm{x}_\tau^i]$ is finite, the second derivative is bounded for $\lambda$ in a bounded interval, and Taylor's theorem gives \cref{eq:rc_mean}.
\end{proof}

\paragraph{Sampler marginal vector field centering}
Let $\vtgti=\bm{\epsilon}^i-\bm{x}_0^i$ be the flow-matching target at $\bm{x}_\tau^i$, so that $\bm{x}_0^i=\bm{x}_\tau^i-\tau\vtgti$. We assume that $\vref$ and $\bm{v}_\psi$ are the exact marginal vector fields of the samples of $\piref$ and $\piold$, respectively. Then $\E_{\piref}[\bm{x}_0^i\mid\bm{x}_\tau^i]=\bm{x}_\tau^i-\tau\vref(\bm{x}_\tau^i,\tau)$ and $\E_{\piold}[\bm{x}_0^i\mid\bm{x}_\tau^i]=\bm{x}_\tau^i-\tau\bm{v}_\psi(\bm{x}_\tau^i,\tau)$. Substituting \cref{prop:rc_mean} into \cref{eq:rc_update} gives
\begin{align}\label{eq:rc_first}
\E_{\piref}[\bm{x}_0^i\mid\bm{x}_\tau^i]-\E_{\pi^-_{\mathrm{old}}}[\bm{x}_0^i\mid\bm{x}_\tau^i]={\underbrace{\tau\,(\bm{v}_\psi-\vref)}_{\text{DMD}}}+{\underbrace{\lambda\,\crt{\Cov_{\piold}(r^i,\bm{x}_0^i\mid\bm{x}_\tau^i)}}_{\text{reward correction}}}+O(\lambda^2),
\end{align}
where both velocities are evaluated at $(\bm{x}_\tau^i,\tau)$. Since $\bm{x}_0^i$ deviates from its conditional mean by $-\tau(\vtgti-\bm{v}_\psi)$, the covariance is $-\tau$ times the mean reward update of FlowSFC. With this \emph{SFC form} of the reward correction, we approximate \cref{eq:rc_update} by

\graybox{%
\begin{align}\label{eq:rc_sfc_update}
\E_{\piref}[\bm{x}_0^i\mid\bm{x}_\tau^i]-\E_{\pi^-_{\mathrm{old}}}[\bm{x}_0^i\mid\bm{x}_\tau^i]\approx-\tau\Big({\underbrace{\vref-\bm{v}_\psi}_{\text{DMD}}}+\lambda\,\underbrace{\cst{\E_{\piold}\big[r^i(\vtgti-\bm{v}_\psi)\mid\bm{x}_\tau^i\big]}}_{\text{FlowSFC}}\Big).
\end{align}
}

Thus, the auxiliary velocity that DMD already trains is also the center of the FlowSFC reward update, with the reward $r^i$ in place of the advantage $R^i$. The factor $-\tau$ converts an update of the velocity into a displacement of the predicted endpoint.

\paragraph{Sampler endpoint centering}
The covariance in \cref{eq:rc_first} is taken over the endpoints that lead to the same state $\bm{x}_\tau^i$. In the \emph{SEC form} of the reward correction, we replace them with the endpoints in the noise neighborhood $\nbh$ and roughly approximate \cref{eq:rc_update} by

\graybox{%
\begin{align}\label{eq:rc_sec_update}
\E_{\piref}[\bm{x}_0^i\mid\bm{x}_\tau^i]-\E_{\pi^-_{\mathrm{old}}}[\bm{x}_0^i\mid\bm{x}_\tau^i]\approx{\underbrace{\tau\,(\bm{v}_\psi-\vref)}_{\text{DMD}}}+\lambda\,\underbrace{\cst{\frac{1}{2(n-1)}\sum_{j\in\nbh}(r^j-r^i)(\bm{x}_0^j-\bm{x}_0^i)}}_{\text{FlowSEC}}.
\end{align}
}

The reward correction is then centered at the sample itself, so it requires no conditional mean. The factor $1/(2(n-1))$ scales the sum so that its average over $\nbh$ equals the sample covariance of the rewards and endpoints in $\nbh$.

\subsection{Algorithm}\label{app:dmd_alg}
\Cref{alg:rc_dmd} applies the reward correction to a few-step student with the first-order form in \cref{eq:rc_first}, so the reward enters the DMD loss itself. In each iteration, the current student generates samples with all $K$ steps of its sampler, and the auxiliary velocity and the student are updated on these samples. The student is updated at a random step $k$, where the DMD term and the reward correction displace the same clean prediction $\hat{\bm{x}}_0^i$. The DMD term is evaluated at the forward-noised state $\bm{x}_\tau^i$ of this prediction. The reward correction is approximated at the input of step $k$ in the SFC form and over a noise neighborhood in the SEC form.

\begin{algorithm}[t]
\renewcommand{\algorithmicrequire}{\textbf{Input:}}
\renewcommand{\algorithmicensure}{\textbf{Output:}}
\renewcommand{\algorithmiccomment}[1]{\hfill{\footnotesize\color{gray}$\triangleright$~#1}}
\caption{Reward-corrected DMD for a few-step student}
\label{alg:rc_dmd}
\small
\begin{algorithmic}[1]
\REQUIRE Student $\vtheta$, frozen teacher $\vref$, auxiliary velocity $\bm{v}_\psi$ with or without the step as an input, reward $r$, reward weight $\lambda$, group size $G\ge2$, sampling times $1=t_1>\cdots>t_K>0$, number $f$ of auxiliary updates per student update, for the SFC form the scale $\kappa>0$ of the advantage, and for the SEC form noise neighborhoods $\nbh$ of size $n\ge2$ with $s\in(0,1]$
\ENSURE Fine-tuned student $\vtheta$
\FOR{each iteration $m=1,2,\ldots$}
\STATE Draw $G$ initial noises $\bm{x}_{t_1}^{1:G}$ for each prompt, independently or, for the SEC form, as in \cref{eq:noise}\label{line:rc_init}
\FOR[sampler, no gradient]{$\ell=1,\ldots,K$}
\STATE $\hat{\bm{x}}_{0\mid t_\ell}^i\gets\bm{x}_{t_\ell}^i-t_\ell\,\vtheta(\bm{x}_{t_\ell}^i,t_\ell)$ \COMMENT{prediction at step $\ell$}
\STATE If $\ell<K$, $\bm{x}_{t_{\ell+1}}^i\gets(1-t_{\ell+1})\,\hat{\bm{x}}_{0\mid t_\ell}^i+t_{\ell+1}\,\bm{\epsilon}_\ell^i$ with fresh noises $\bm{\epsilon}_\ell^{1:G}$ drawn as in line~\ref{line:rc_init}
\ENDFOR
\STATE $\bm{x}_0^i\gets\hat{\bm{x}}_{0\mid t_K}^i$, \quad $r^i\gets r(\bm{x}_0^i)$ \COMMENT{final sample and its reward}\label{line:rc_score}
\FOR[auxiliary updates on these samples]{$f$ times}
\STATE Draw a step $k^i\sim\unif\{1,\ldots,K\}$ for each $i$ and predict $\hat{\bm{x}}_0^i$ at step $k^i$ as in lines~\ref{line:rc_state} and~\ref{line:rc_pred}, without gradient\label{line:rc_aux}
\STATE Update $\psi$ by flow matching, with $\tau$ from the time grid of DMD, on $\hat{\bm{x}}_0^i$ with the step $k^i$ and, for the SFC form, also on $\bm{x}_0^i$ without a step\label{line:rc_fit}
\ENDFOR
\STATE $k\sim\unif\{1,\ldots,K\}$, independently for each $i$ \COMMENT{student update, one step for each sample}
\STATE SFC form: $\bm{x}_{t_k}^i\sim\normal\big((1-t_k)\,\bm{x}_0^i,\,t_k^2\,\I\big)$ \COMMENT{noised final sample; the SEC form keeps the state of the sampler}\label{line:rc_state}
\STATE $\hat{\bm{x}}_0^i\gets\bm{x}_{t_k}^i-t_k\,\ctr{\vtheta(\bm{x}_{t_k}^i,t_k)}$ \COMMENT{prediction at step $k$, with gradient}\label{line:rc_pred}
\STATE Draw $\tau$ from the time grid of DMD and $\bm{\epsilon}^i\sim\normal(\zero,\I)$, independently for each $i$
\STATE $\bm{x}_\tau^i\gets(1-\tau)\operatorname{sg}[\hat{\bm{x}}_0^i]+\tau\bm{\epsilon}^i$ \COMMENT{forward-noised state of the prediction}
\STATE $\hat{\bm{x}}_{0,\mathrm{ref}}^i\gets\bm{x}_\tau^i-\tau\vref(\bm{x}_\tau^i,\tau)$, \quad $\hat{\bm{x}}_{0,\psi}^i\gets\bm{x}_\tau^i-\tau\bm{v}_\psi(\bm{x}_\tau^i,\tau,k)$ \COMMENT{teacher with CFG}
\STATE $\mathrm{MAE}^i\gets\max\big(\tfrac1d\|\hat{\bm{x}}_0^i-\hat{\bm{x}}_{0,\mathrm{ref}}^i\|_1,\,10^{-5}\big)$ \COMMENT{as in \cref{eq:dmd}}
\IF{SFC form}
\STATE $R^i\gets\operatorname{clip}(\kappa r^i_{\mathrm{grpo}},-1,1)$, \quad $\mathrm{MAE}_\psi^i\gets\max\big(\tfrac1d\|\bm{x}_0^i-\bm{x}_{t_k}^i+t_k\bm{v}_\psi(\bm{x}_{t_k}^i,t_k)\|_1,\,10^{-5}\big)$\label{line:rc_reward}
\STATE $\crt{\widehat{\Cov}{}^i}\gets\tfrac{1}{\mathrm{MAE}_\psi^i}\,R^i\big(\bm{x}_0^i-\bm{x}_{t_k}^i+t_k\bm{v}_\psi(\bm{x}_{t_k}^i,t_k)\big)$ \COMMENT{as in \cref{eq:rc_sfc_update} with $\tau=t_k$, normalized}\label{line:rc_sfc}
\ELSE[SEC form]
\STATE $\crt{\widehat{\Cov}{}^i}\gets\tfrac{1}{\mathrm{RMS}}\,\tfrac{1}{2(n-1)}\sum_{j\in\nbh}(r^j-r^i)(\bm{x}_0^j-\bm{x}_0^i)$ \COMMENT{as in \cref{eq:rc_sec_update}, normalized}\label{line:rc_sec}
\ENDIF
\STATE $\cL^-_{\mathrm{dmd}}\gets\frac{1}{2G}\sum_{i=1}^G\Big\|\ctr{\hat{\bm{x}}_0^i}-\csg{\operatorname{sg}\Big[}\hat{\bm{x}}_0^i+\frac{\hat{\bm{x}}_{0,\mathrm{ref}}^i-\hat{\bm{x}}_{0,\psi}^i}{\mathrm{MAE}^i}+\lambda\,\crt{\widehat{\Cov}{}^i}\csg{\Big]}\Big\|_2^2$ \COMMENT{DMD loss with the reward inside}\label{line:rc_loss}
\STATE Update $\theta$ with $\nabla_\theta\cL^-_{\mathrm{dmd}}$ averaged over the prompts
\ENDFOR
\RETURN $\vtheta$
\end{algorithmic}
\end{algorithm}

\paragraph{SFC form at the noised final sample}
On the trajectory of the sampler, the input $\bm{x}_{t_k}^i$ of step $k$ fixes the prediction $\hat{\bm{x}}_0^i$, and the reward of a single output does not show in which direction to move it~\citep{xiu2026reinforcing}. Therefore, the SFC form follows SPM~\citep{xiu2026reinforcing} and noises the final sample $\bm{x}_0^i$ again to obtain the input in line~\ref{line:rc_state}. Final samples with different rewards can then lead to the same input. By \cref{eq:rc_sfc_update} with $\tau=t_k$ and the advantage $R^i$ in place of $r^i$, this form moves the prediction on average toward the final samples with higher rewards that lead to its input. Its center is the conditional mean of the final samples, so line~\ref{line:rc_fit} also fits $\bm{v}_\psi$ to them, without a step as an input. For $k>1$, the sampler instead noises the prediction of the previous step, which need not be distributed as the final sample.

\paragraph{SEC form}
In line~\ref{line:rc_sec}, each final sample is compared with those of its noise neighborhood, whose samples share noise at every step as in \cref{eq:noise}. Its center is the final sample and the reward of the $i$-th sample, so this form uses $\bm{v}_\psi$ only in the DMD term. The neighbors still vary when the input of the $i$-th sample is fixed, so this form keeps the input that the sampler visits.

\paragraph{Normalization}
Each term of the loss has its own normalization. As in \cref{eq:dmd}, the DMD term is divided by $\mathrm{MAE}^i$, the mean absolute error of the prediction of the teacher. The SFC form is divided by $\mathrm{MAE}_\psi^i$, the mean absolute error with which $\bm{v}_\psi$ predicts the final sample from the input of step $k$, as for FlowSFC in \cref{app:losses}. As in \cref{eq:target}, the SEC form is divided by its root mean square $\mathrm{RMS}$ over all entries and all $G$ samples of the prompt, here with a floor of $10^{-5}$.

\paragraph{Schedule}
As in SPM~\citep{xiu2026reinforcing}, the auxiliary velocity and the student are updated on the same samples, and the auxiliary velocity receives the step as an input. We initialize the auxiliary velocity from the teacher, as in DMD~\citep{yin2023onestep}. Before the first iteration, we train it for $400$ steps on the samples of the student. In each iteration, it first takes $f=4$ updates. In line~\ref{line:rc_aux}, each sample draws its own step, so every update fits the predictions of all steps. The student then takes one update, for which each sample draws its own step, so a single update also trains several steps.

\section{Additional Results}\label{app:results}

\subsection{Diversity}\label{app:qd}
\begin{figure}[h]
    \centering
    \begin{subfigure}[t]{0.49\textwidth}
        \centering
        \includegraphics[width=\linewidth,trim=0 12 0 12,clip]{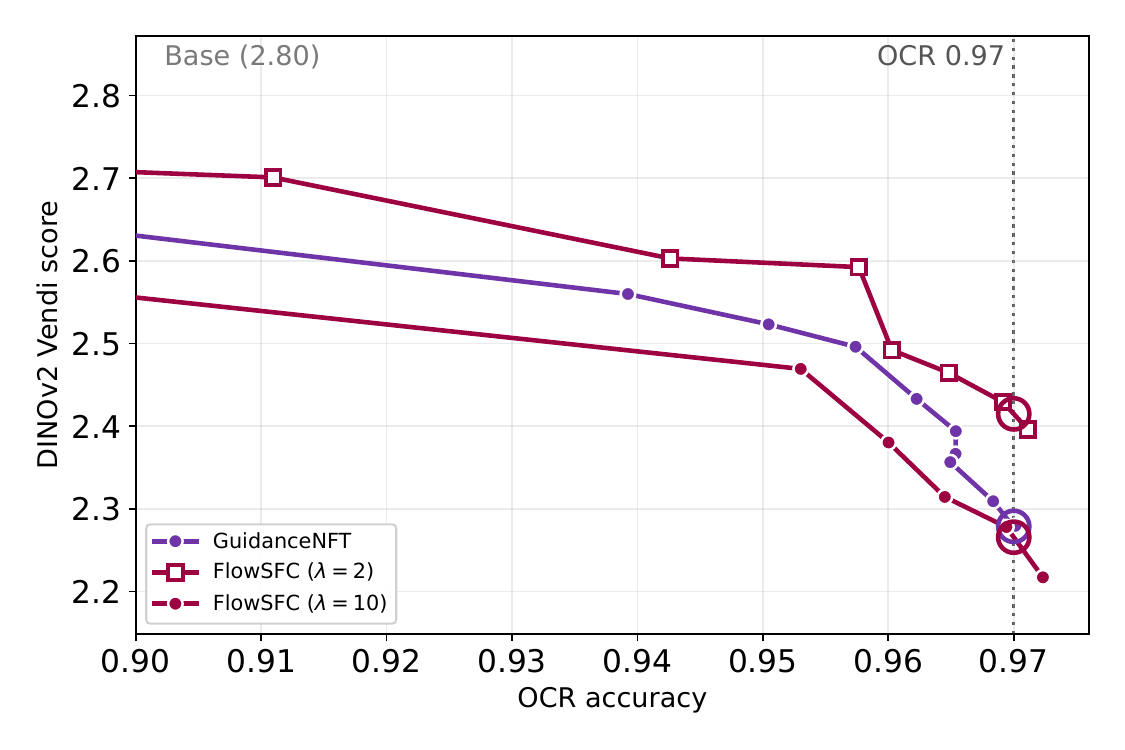}
        \caption{DINOv2 Vendi score}
    \end{subfigure}
    \hfill
    \begin{subfigure}[t]{0.49\textwidth}
        \centering
        \includegraphics[width=\linewidth,trim=0 12 0 12,clip]{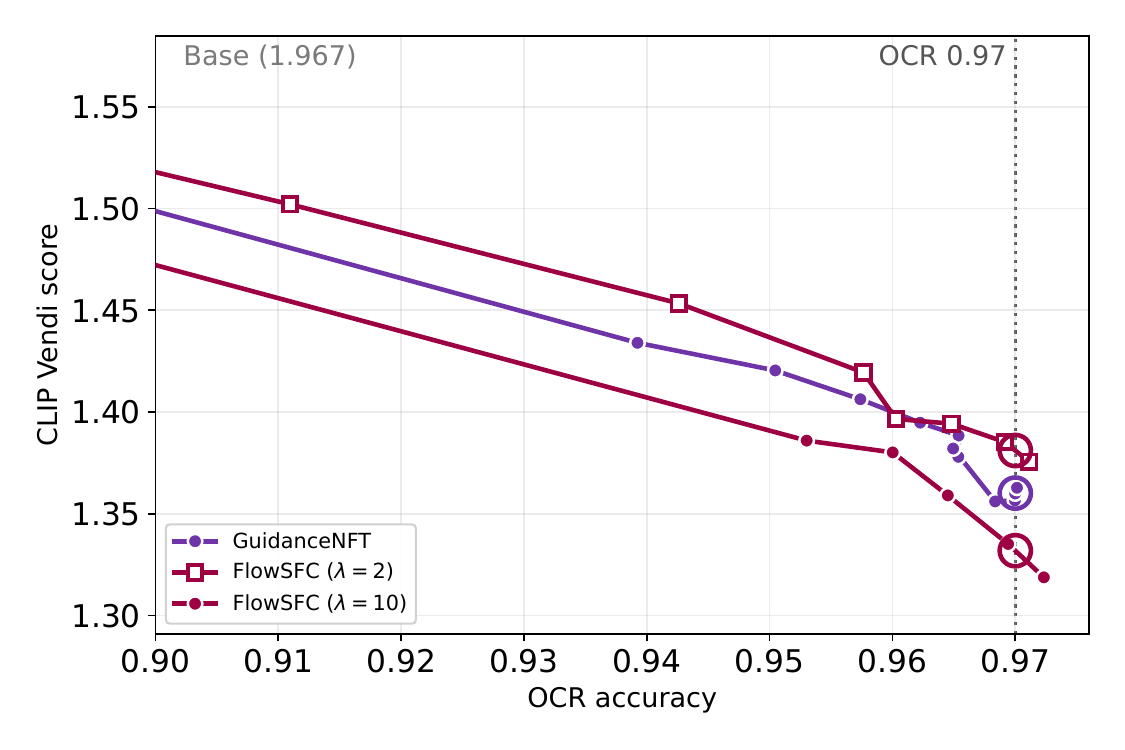}
        \caption{CLIP Vendi score}
    \end{subfigure}
    \caption{\textbf{Diversity of the SFC family on the SD3.5-M OCR task.} We report runs with CFG rollouts. Each point is an evaluated checkpoint, and the rings mark the values at OCR accuracy $0.97$.}
    \label{fig:div_all}
\end{figure}

\Cref{fig:div_all} plots the DINOv2 and CLIP Vendi scores of the SFC family against OCR accuracy over training on SD3.5-M with CFG. In \cref{fig:famdiv_sfc_traj,fig:div_all}, the checkpoints end at iteration $70$ or at the first one past OCR accuracy $0.97$. In \cref{fig:famdiv_sec}, each value is interpolated linearly between the two evaluated checkpoints around OCR accuracy $0.93$, which DiffusionART reaches at about iteration $57$ and FlowSEC at about iteration $20$.

\subsection{Training Curves}\label{app:curves}
\begin{figure*}[h]
    \centering
    \begin{subfigure}[t]{0.655\textwidth}
        \centering
        \includegraphics[width=0.49\linewidth]{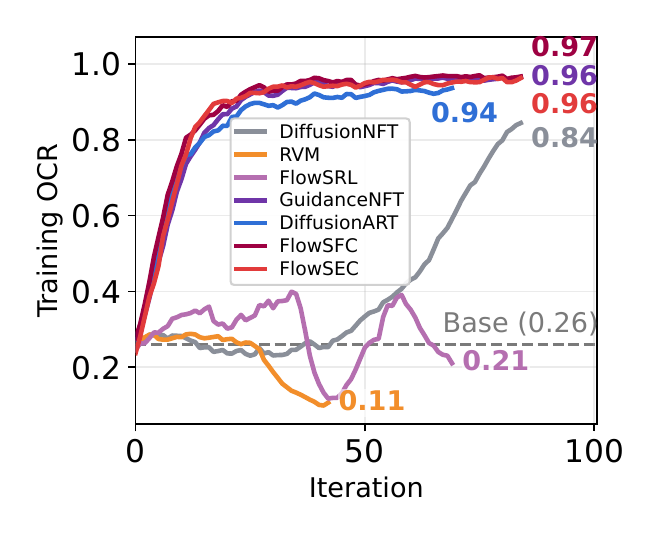}%
        \hfill
        \includegraphics[width=0.49\linewidth]{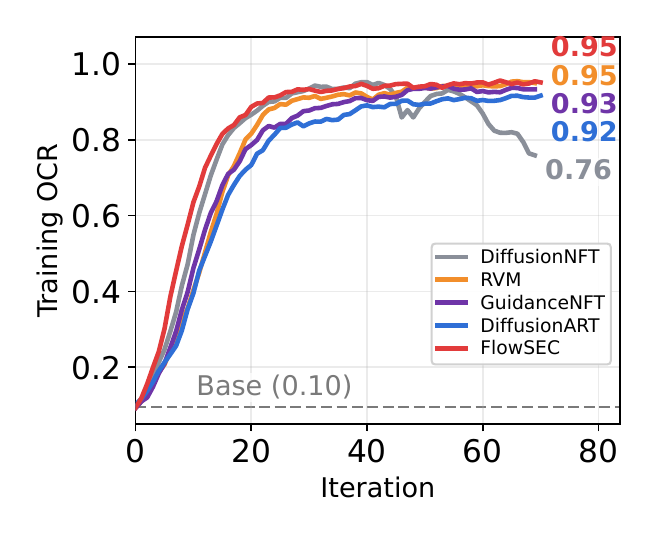}
        \caption{SD3.5-M with CFG (left) and without CFG (right)}
    \end{subfigure}
    \hfill
    \begin{subfigure}[t]{0.32\textwidth}
        \centering
        \includegraphics[width=\linewidth]{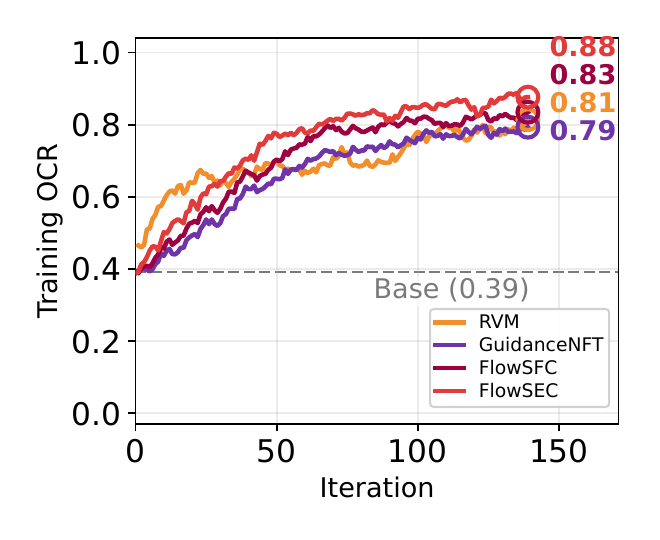}
        \caption{4-step DMD student}
    \end{subfigure}
    \caption{\textbf{Training curves on the SD3.5-M OCR task.} We report runs with CFG rollouts and without CFG in (a), up to the checkpoints of \cref{tab:main}, and runs without CFG in (b). Circles mark the checkpoints of \cref{tab:fewstep}.}
    \label{fig:curves}
\end{figure*}

\Cref{fig:curves} shows the training OCR of the runs of \cref{tab:main} on SD3.5-M with and without CFG and of the runs of \cref{tab:fewstep} on the 4-step DMD student.

\subsection{Qualitative Results}\label{app:qualitative}
\begin{figure*}[h]
    \centering
    \includegraphics[width=0.92\linewidth]{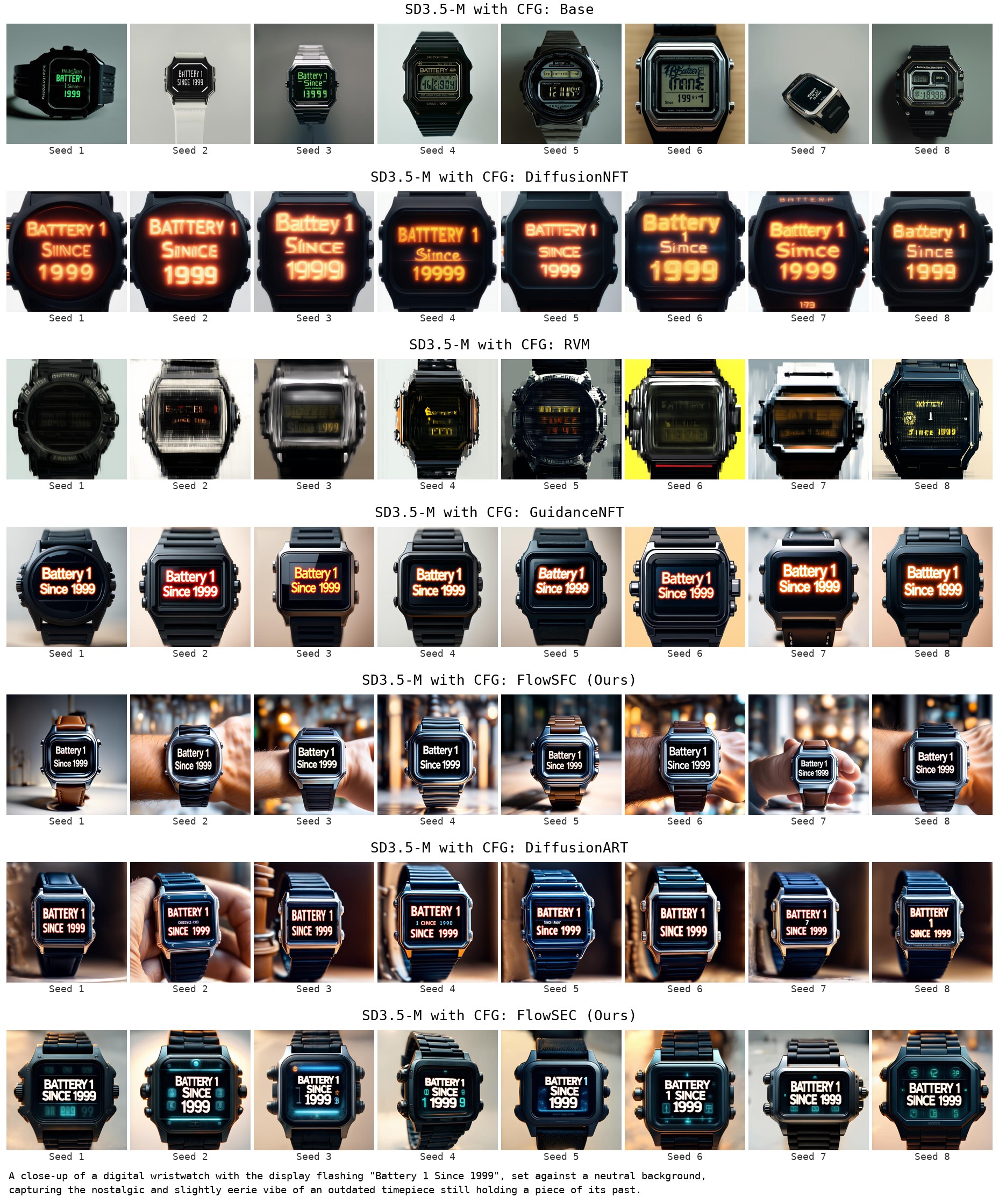}
    \caption{\textbf{Uncurated samples on SD3.5-M with CFG rollouts.} The $8$ samples of each method for the same prompt.}
    \label{fig:qual_cfg}
\end{figure*}

\begin{figure*}[h]
    \centering
    \includegraphics[width=0.92\linewidth]{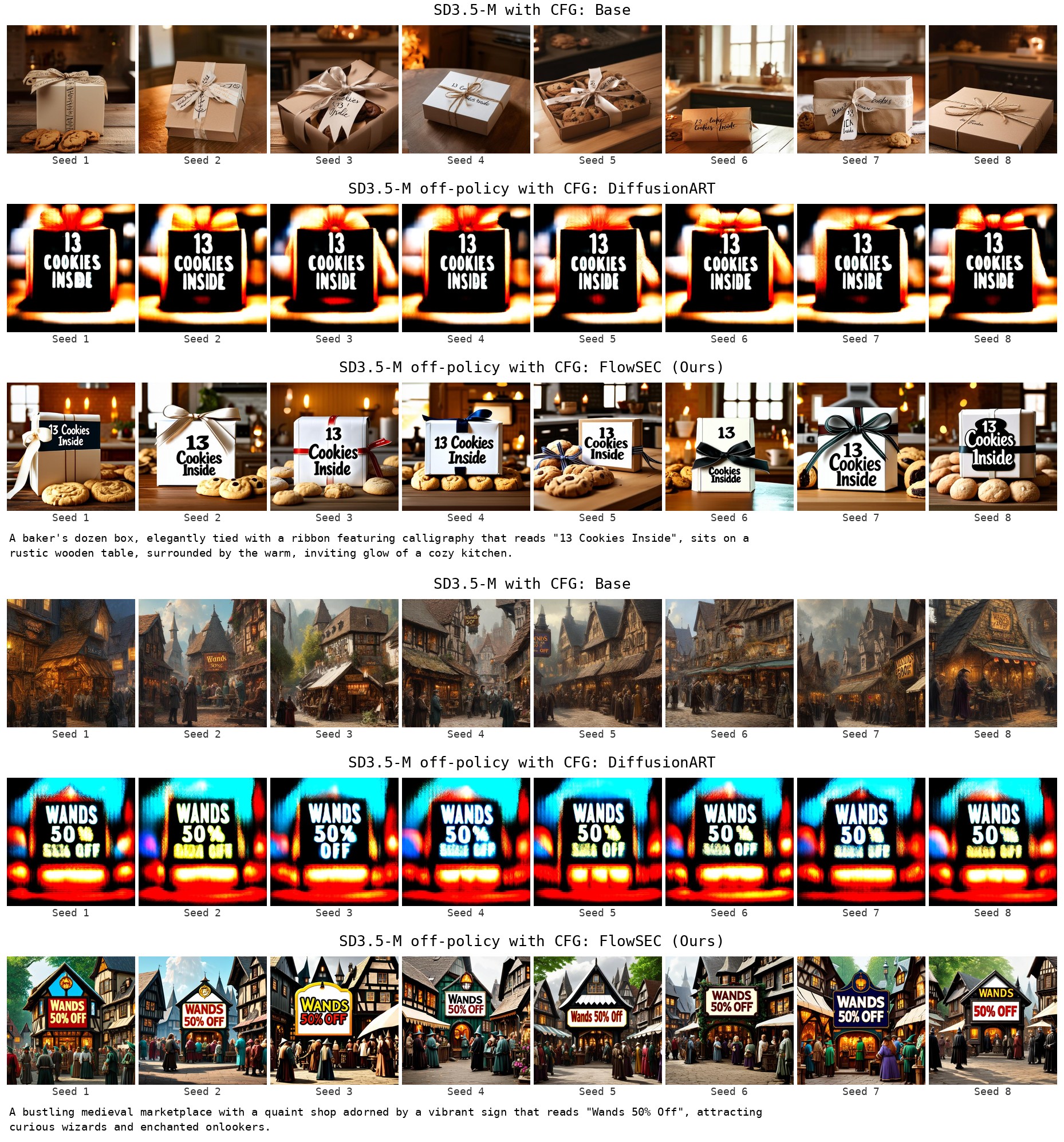}
    \caption{\textbf{Uncurated samples on SD3.5-M with off-policy CFG rollouts.} The $8$ samples of the base model, DiffusionART, and FlowSEC for two prompts.}
    \label{fig:qual_off}
\end{figure*}

\begin{figure*}[h]
    \centering
    \includegraphics[width=0.92\linewidth]{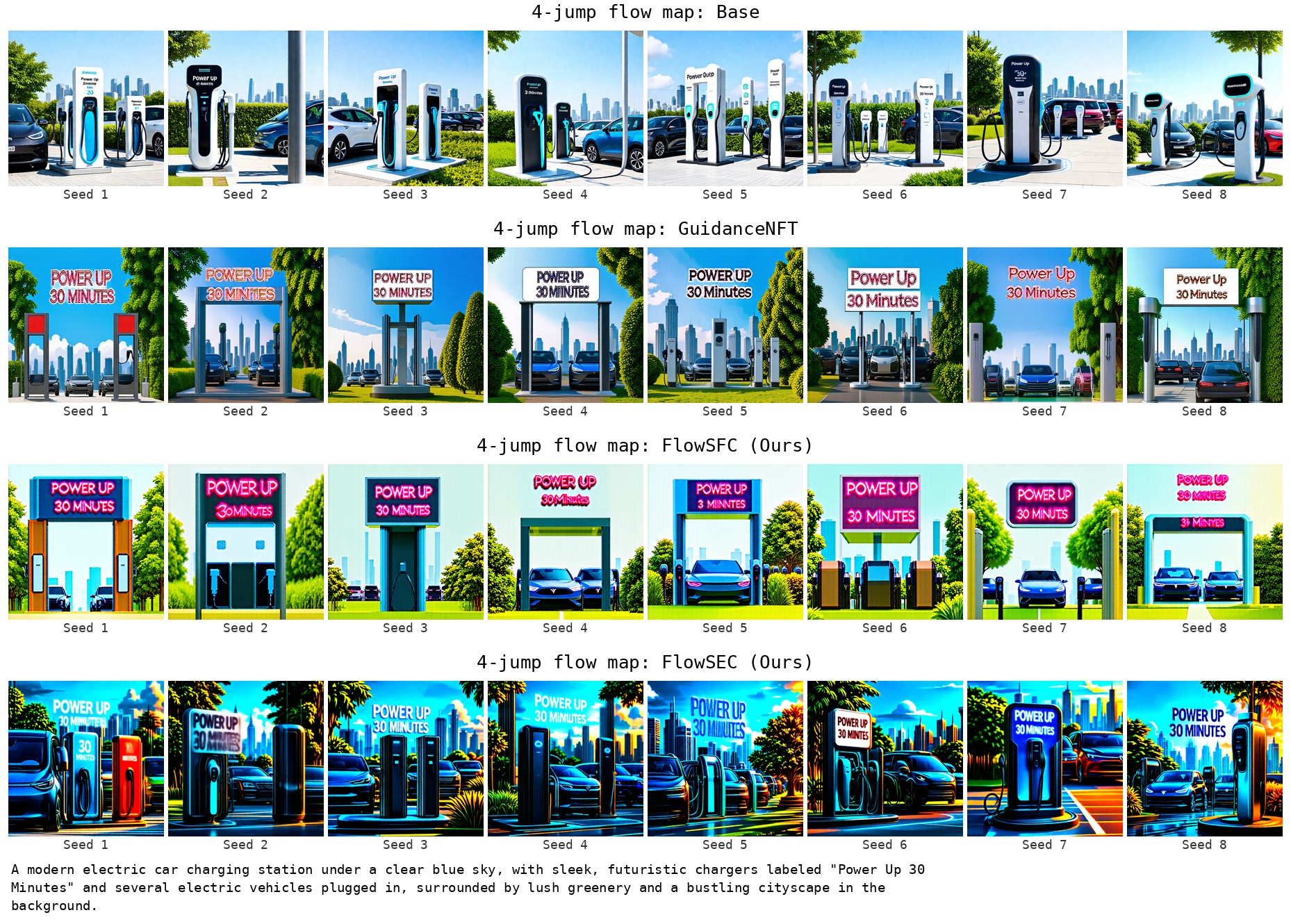}
    \caption{\textbf{Uncurated samples on the 4-jump flow map without CFG.} The $8$ samples of each method for the same prompt.}
    \label{fig:qual_map}
\end{figure*}

\begin{figure*}[h]
    \centering
    \includegraphics[width=0.92\linewidth]{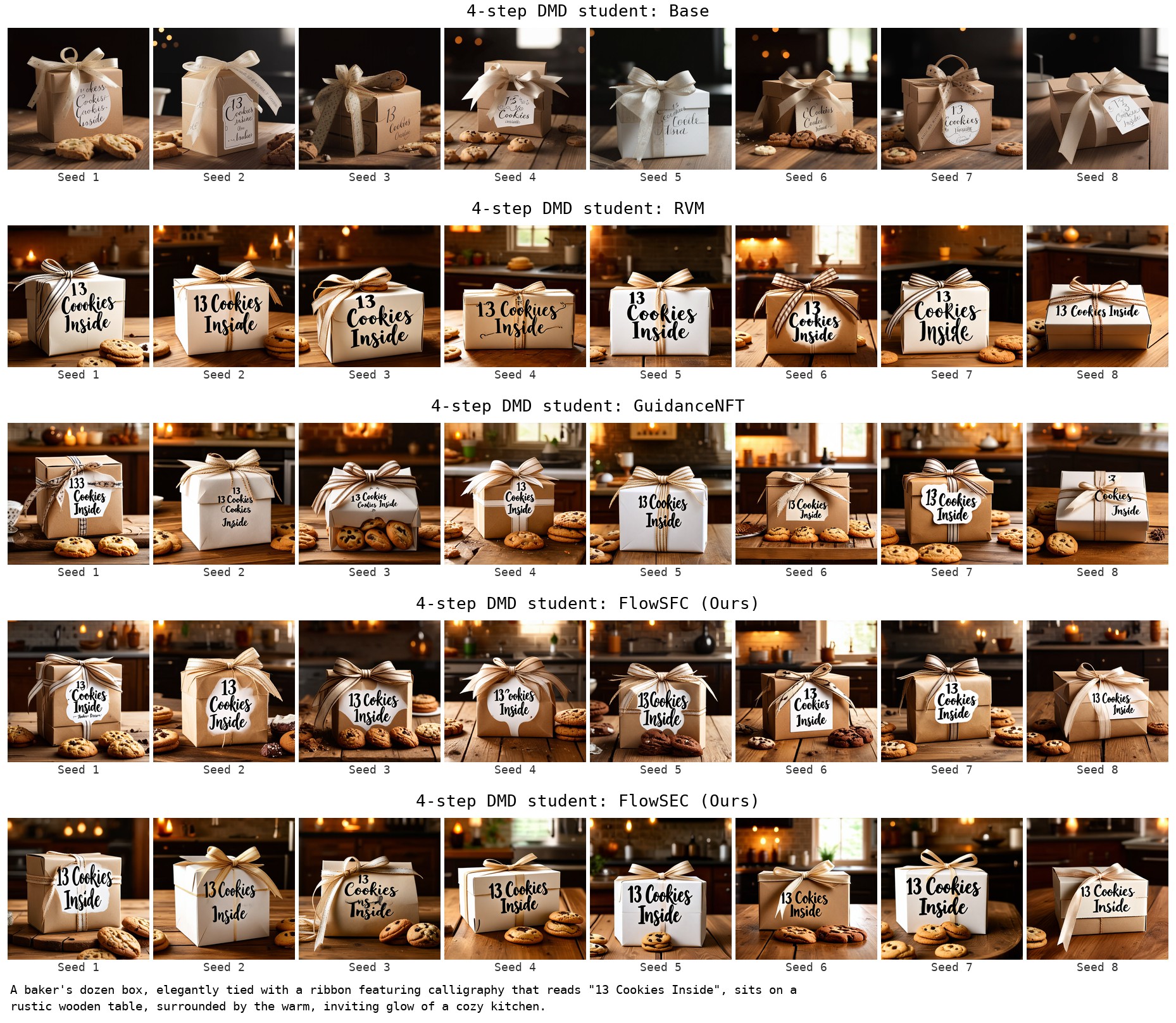}
    \caption{\textbf{Uncurated samples on the 4-step DMD student without CFG.} The $8$ samples of each method for the same prompt.}
    \label{fig:qual_dmd}
\end{figure*}

\begin{figure*}[h]
    \centering
    \includegraphics[width=0.92\linewidth]{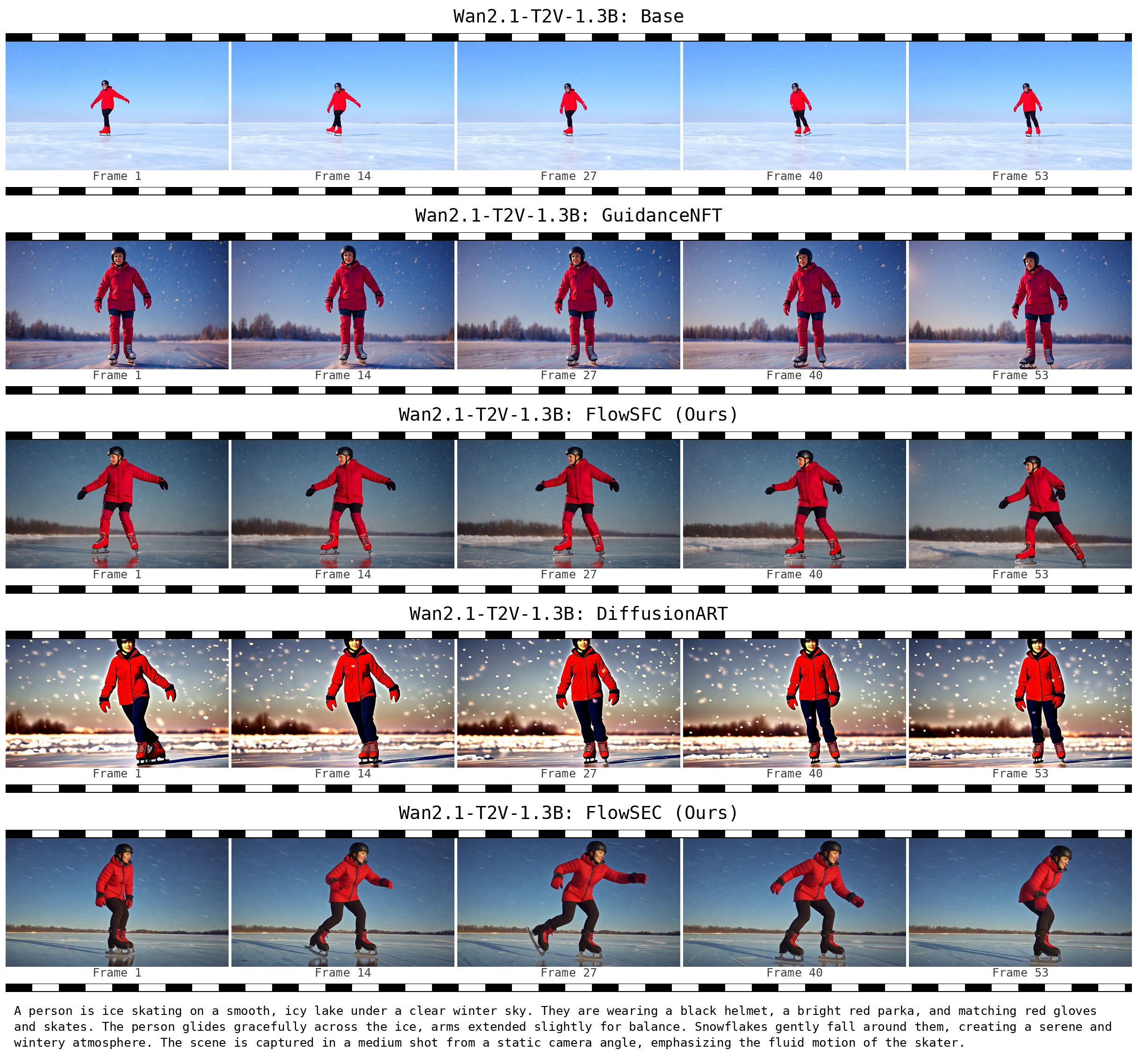}
    \caption{\textbf{Selected samples on Wan2.1-T2V-1.3B with CFG rollouts.} Frames $1, 14, 27, 40, 53$ of each method for the same prompt and initial noise.}
    \label{fig:wan_qual1}
\end{figure*}

\begin{figure*}[h]
    \centering
    \includegraphics[width=0.92\linewidth]{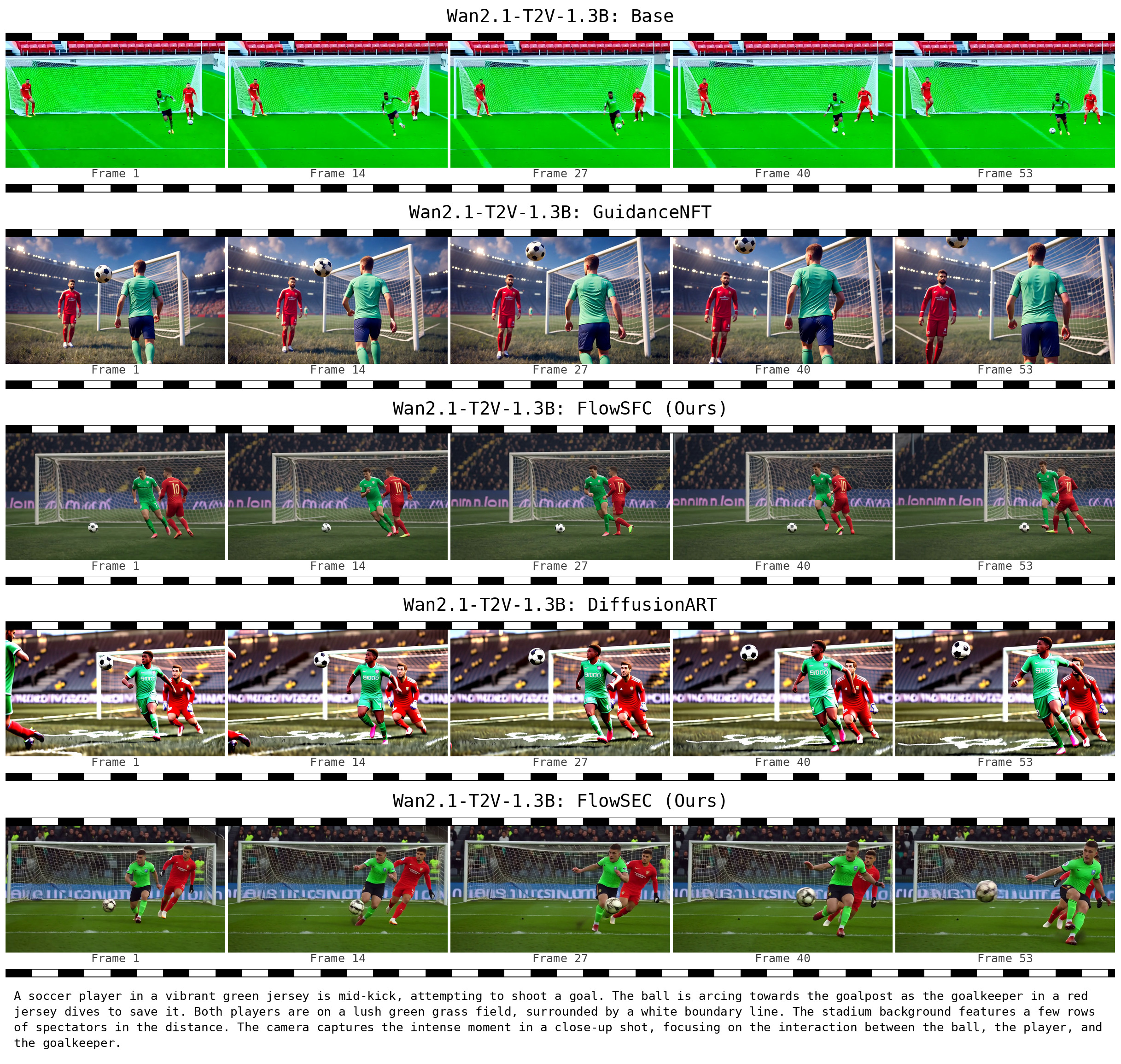}
    \caption{\textbf{Selected samples on Wan2.1-T2V-1.3B with CFG rollouts.} Frames $1, 14, 27, 40, 53$ of each method for the same prompt and initial noise.}
    \label{fig:wan_qual2}
\end{figure*}

\begin{figure*}[h]
    \centering
    \includegraphics[width=0.92\linewidth]{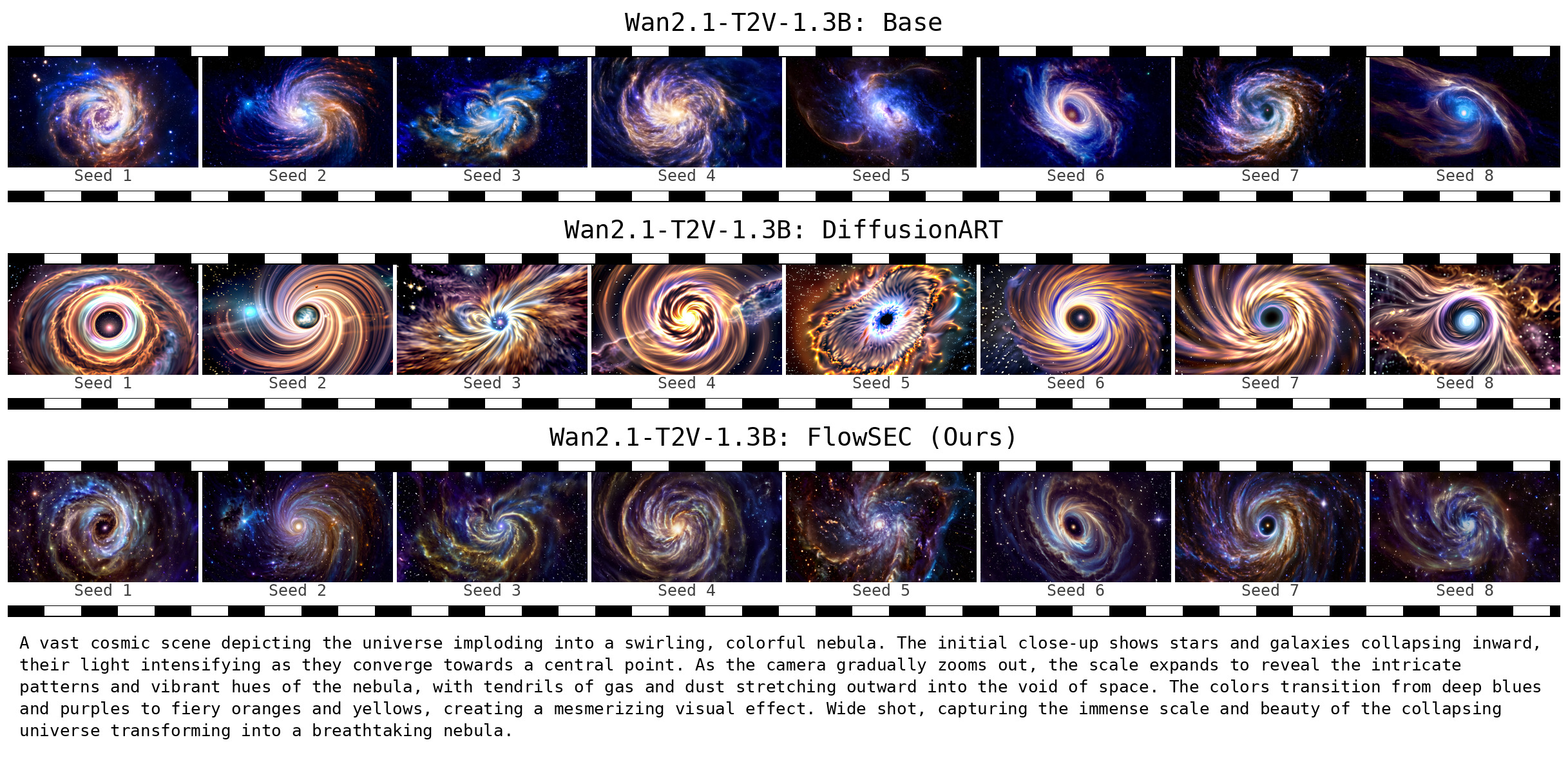}
    \caption{\textbf{Uncurated samples on Wan2.1-T2V-1.3B with CFG rollouts.} The middle frames of $8$ videos for the same prompt.}
    \label{fig:wan_div1}
\end{figure*}

\begin{figure*}[h]
    \centering
    \includegraphics[width=0.92\linewidth]{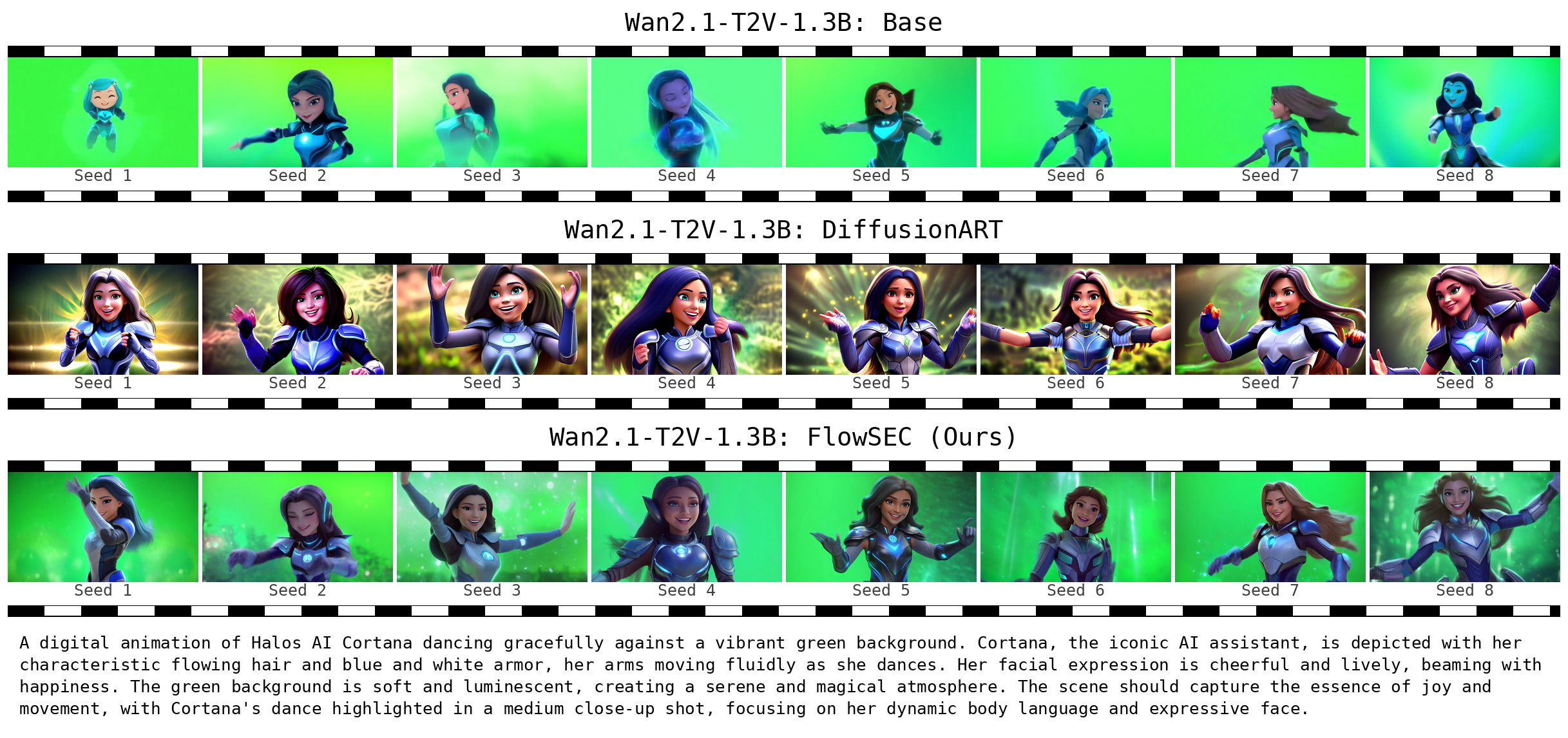}
    \caption{\textbf{Uncurated samples on Wan2.1-T2V-1.3B with CFG rollouts.} The middle frames of $8$ videos for the same prompt.}
    \label{fig:wan_div2}
\end{figure*}

\Cref{fig:qual_cfg} shows the $8$ samples of one evaluation prompt on SD3.5-M with CFG for the base model, DiffusionNFT, RVM, GuidanceNFT, FlowSFC, DiffusionART, and FlowSEC, at the checkpoints of \cref{tab:main}. \Cref{fig:qual_off} shows the samples of DiffusionART and FlowSEC with off-policy rollouts for two other prompts. \Cref{fig:qual_map,fig:qual_dmd} show the samples on the flow map and the DMD student for one prompt each, at the checkpoints of \cref{tab:fewstep}. The prompts of these figures are selected from five prompts drawn uniformly at random from the $1{,}018$ evaluation prompts. \Cref{fig:wan_qual1,fig:wan_qual2} show samples on Wan2.1-T2V-1.3B with CFG for the base model, GuidanceNFT, FlowSFC, DiffusionART, and FlowSEC, and \cref{fig:wan_div1,fig:wan_div2} give two more examples of the diversity of DiffusionART and FlowSEC, as in \cref{fig:bossbaby}. The prompts of \cref{fig:wan_qual1,fig:wan_qual2} are selected from the VBench prompts on human sports, and the models receive their extended versions, which the figures show, as in the evaluation of \cref{tab:wan}. The prompts of \cref{fig:wan_div1,fig:wan_div2} are drawn at random from $31$ other training prompts, sampled in the same way.

\end{document}

%% file: subtex/package.tex
\usepackage{amsmath,amsthm,amssymb,bm}
\usepackage{amsfonts}
\usepackage{bbm}
\usepackage{lipsum}
\usepackage{nicefrac}
\usepackage{algorithm}
\usepackage{algorithmic}
\usepackage{placeins}
\renewcommand{\algorithmiccomment}[1]{\hfill{\color{lightgray} $\triangleright$~#1}}

\theoremstyle{plain}  
\newtheorem{theorem}{Theorem}[section]  
\newtheorem{lemma}[theorem]{Lemma}
\newtheorem{proposition}[theorem]{Proposition}

\newtheoremstyle{remarkstyle}
  {} 
  {} 
  {} 
  {} 
  {\bfseries} 
  {.} 
  {.5em} 
  {} 
  
\theoremstyle{remarkstyle} \newtheorem{remark}{Remark}[section]

\definecolor{mygray}{gray}{0.95}
\definecolor{mygray}{gray}{0.95}
\newcommand{\graybox}[1]{%
\begingroup
\setlength{\fboxsep}{0pt}%
\colorbox{mygray} {
\begin{minipage}{\linewidth}
\vspace{-0.5em}%
{#1}%
\end{minipage}%
}
\endgroup
}
\usepackage{color,soul}
\colorlet{mygreen}{green!55!black}
\definecolor{myyellow1}{HTML}{D89A3C}
\colorlet{myyellow}{myyellow1!90!black}
\colorlet{myblue}{blue!75!green!80!black}
\colorlet{metablue}{blue!60!green!80!black}
\definecolor{nicerblue}{HTML}{417481} 

\usepackage{empheq}

%% file: subtex/math.tex
    {%
        \end{gathered}\end{equation}
    }

\newcommand{\T}{\top}

\def\1{\bm{1}}

\def\rd{{\textnormal{d}}}

\def\vtheta{{\bm{v}_{\theta}}}

\DeclareMathAlphabet{\mathsfit}{\encodingdefault}{\sfdefault}{m}{sl}
\SetMathAlphabet{\mathsfit}{bold}{\encodingdefault}{\sfdefault}{bx}{n}

\newcommand{\pdata}{p_{\rm{data}}}

\newcommand{\E}{\mathbb{E}}

\newcommand{\R}{\mathbb{R}}

\newcommand{\Cov}{\mathrm{Cov}}


%% file: subtex/macro.tex
\usepackage{xspace}



%% file: reference.bib
@unpublished{anonymous2026flowtrpo,
  author = {{Anonymous}},
  title = {{FlowSRL: Stable and Scalable Reinforcement Learning for Diffusion and Flow Models}},
  note = {Anonymous submission to ICLR 2027},
  year = {2026}
}

@article{albergo2023stochastic,
  author  = {Michael Albergo and Nicholas M. Boffi and Eric Vanden-Eijnden},
  title   = {Stochastic Interpolants: A Unifying Framework for Flows and Diffusions},
  journal = {Journal of Machine Learning Research},
  year    = {2025},
  volume  = {26},
  number  = {209},
  pages   = {1--80},
  url     = {http://jmlr.org/papers/v26/23-1605.html}
}

@inproceedings{domingo2024adjoint,
title={Adjoint Matching: Fine-tuning Flow and Diffusion Generative Models with Memoryless Stochastic Optimal Control},
author={Carles Domingo-Enrich and Michal Drozdzal and Brian Karrer and Ricky T. Q. Chen},
booktitle={The Thirteenth International Conference on Learning Representations},
year={2025},
url={https://openreview.net/forum?id=xQBRrtQM8u}
}

@inproceedings{lipman2023flow,
title={Flow Matching for Generative Modeling},
author={Yaron Lipman and Ricky T. Q. Chen and Heli Ben-Hamu and Maximilian Nickel and Matthew Le},
booktitle={The Eleventh International Conference on Learning Representations },
year={2023},
url={https://openreview.net/forum?id=PqvMRDCJT9t}
}

@inproceedings{liu2023flow,
title={Flow Straight and Fast: Learning to Generate and Transfer Data with Rectified Flow},
author={Xingchao Liu and Chengyue Gong and Qiang Liu},
booktitle={The Eleventh International Conference on Learning Representations },
year={2023},
url={https://openreview.net/forum?id=XVjTT1nw5z}
}

@article{song2020score,
  title={Score-based generative modeling through stochastic differential equations},
  author={Song, Yang and Sohl-Dickstein, Jascha and Kingma, Diederik P and Kumar, Abhishek and Ermon, Stefano and Poole, Ben},
  journal={arXiv preprint arXiv:2011.13456},
  year={2020}
}

@inproceedings{zheng2025diffusionnft,
title={Diffusion{NFT}: Online Diffusion Reinforcement with Forward Process},
author={Kaiwen Zheng and Huayu Chen and Haotian Ye and Haoxiang Wang and Qinsheng Zhang and Kai Jiang and Hang Su and Stefano Ermon and Jun Zhu and Ming-Yu Liu},
booktitle={The Fourteenth International Conference on Learning Representations},
year={2026},
url={https://openreview.net/forum?id=VJZ477R89F}
}

@inproceedings{xue2025advantage,
title={Advantage Weighted Matching: Aligning {RL} with Pretraining in Diffusion Models},
author={Shuchen Xue and Chongjian GE and Shilong Zhang and Yichen Li and Zhi-Ming Ma},
booktitle={Forty-third International Conference on Machine Learning},
year={2026},
url={https://openreview.net/forum?id=nLY2pOYBrJ}
}

@article{liu2025flow,
title={Flow-{GRPO}: Training Flow Matching Models via Online {RL}},
author={Jie Liu and Gongye Liu and Jiajun Liang and Yangguang Li and Jiaheng Liu and Xintao Wang and Pengfei Wan and Di Zhang and Wanli Ouyang},
booktitle={The Thirty-ninth Annual Conference on Neural Information Processing Systems},
year={2025},
url={https://openreview.net/forum?id=oCBKGw5HNf}
}

@article{black2023training,
title={Training Diffusion Models with Reinforcement Learning},
author={Kevin Black and Michael Janner and Yilun Du and Ilya Kostrikov and Sergey Levine},
booktitle={The Twelfth International Conference on Learning Representations},
year={2024},
url={https://openreview.net/forum?id=YCWjhGrJFD}
}

@article{xue2025dancegrpo,
  title={{DanceGRPO}: Unleashing {GRPO} on Visual Generation},
  author={Xue, Zeyue and Wu, Jie and Gao, Yu and Kong, Fangyuan and Zhu, Lingting and Chen, Mengzhao and Liu, Zhiheng and Liu, Wei and Guo, Qiushan and Huang, Weilin and others},
  journal={arXiv preprint arXiv:2505.07818},
  year={2025}
}

@article{wan2025wan,
  title={Wan: Open and advanced large-scale video generative models},
  author={{Team Wan} and Wang, Ang and Ai, Baole and Wen, Bin and Mao, Chaojie and Xie, Chen-Wei and Chen, Di and Yu, Feiwu and Zhao, Haiming and Yang, Jianxiao and others},
  journal={arXiv preprint arXiv:2503.20314},
  year={2025}
}

@inproceedings{wu2023human,
    author    = {Wu, Xiaoshi and Sun, Keqiang and Zhu, Feng and Zhao, Rui and Li, Hongsheng},
    title     = {Human Preference Score: Better Aligning Text-to-Image Models with Human Preference},
    booktitle = {Proceedings of the IEEE/CVF International Conference on Computer Vision (ICCV)},
    month     = {October},
    year      = {2023},
    pages     = {2096-2105}
}

@article{fan2023dpok,
title={{DPOK}: Reinforcement Learning for Fine-tuning Text-to-Image Diffusion Models},
author={Ying Fan and Olivia Watkins and Yuqing Du and Hao Liu and Moonkyung Ryu and Craig Boutilier and Pieter Abbeel and Mohammad Ghavamzadeh and Kangwook Lee and Kimin Lee},
booktitle={Thirty-seventh Conference on Neural Information Processing Systems},
year={2023},
url={https://openreview.net/forum?id=8OTPepXzeh}
}

@article{wang2025pref,
  title={{Pref-GRPO}: Pairwise Preference Reward-based {GRPO} for Stable Text-to-Image Reinforcement Learning},
  author={Wang, Yibin and Li, Zhimin and Zang, Yuhang and Zhou, Yujie and Bu, Jiazi and Wang, Chunyu and Lu, Qinglin and Jin, Cheng and Wang, Jiaqi},
  journal={arXiv preprint arXiv:2508.20751},
  year={2025}
}

@article{he2025tempflow,
  title={{TempFlow-GRPO}: When Timing Matters for {GRPO} in Flow Models},
author={Xiaoxuan He and Siming Fu and Yuke Zhao and Wanli Li and Jian Yang and Dacheng Yin and Fengyun Rao and Bo Zhang},
booktitle={The Fourteenth International Conference on Learning Representations},
year={2026},
url={https://openreview.net/forum?id=7mCo3R3Wyn}
}

@article{wang2025grpo,
  title={{GRPO-Guard}: Mitigating Implicit Over-Optimization in Flow Matching via Regulated Clipping},
  author={Wang, Jing and Liang, Jiajun and Liu, Jie and Liu, Henglin and Liu, Gongye and Zheng, Jun and Pang, Wanyuan and Ma, Ao and Xie, Zhenyu and Wang, Xintao and others},
  journal={arXiv preprint arXiv:2510.22319},
  year={2025}
}

@inproceedings{hessel2021clipscore,
    title = "{CLIPS}core: A Reference-free Evaluation Metric for Image Captioning",
    author = "Hessel, Jack  and
      Holtzman, Ari  and
      Forbes, Maxwell  and
      Le Bras, Ronan  and
      Choi, Yejin",
    editor = "Moens, Marie-Francine  and
      Huang, Xuanjing  and
      Specia, Lucia  and
      Yih, Scott Wen-tau",
    booktitle = "Proceedings of the 2021 Conference on Empirical Methods in Natural Language Processing",
    month = nov,
    year = "2021",
    address = "Online and Punta Cana, Dominican Republic",
    publisher = "Association for Computational Linguistics",
    url = "https://aclanthology.org/2021.emnlp-main.595/",
    doi = "10.18653/v1/2021.emnlp-main.595",
    pages = "7514--7528",
}

@article{kirstain2023pick,
title={Pick-a-Pic: An Open Dataset of User Preferences for Text-to-Image Generation},
author={Yuval Kirstain and Adam Polyak and Uriel Singer and Shahbuland Matiana and Joe Penna and Omer Levy},
booktitle={Thirty-seventh Conference on Neural Information Processing Systems},
year={2023},
url={https://openreview.net/forum?id=G5RwHpBUv0}
}

@article{hu2022lora,
title={Lo{RA}: Low-Rank Adaptation of Large Language Models},
author={Edward J Hu and yelong shen and Phillip Wallis and Zeyuan Allen-Zhu and Yuanzhi Li and Shean Wang and Lu Wang and Weizhu Chen},
booktitle={International Conference on Learning Representations},
year={2022},
url={https://openreview.net/forum?id=nZeVKeeFYf9}
}

@inproceedings{xu2023imagereward,
title={ImageReward: Learning and Evaluating Human Preferences for Text-to-Image Generation},
author={Jiazheng Xu and Xiao Liu and Yuchen Wu and Yuxuan Tong and Qinkai Li and Ming Ding and Jie Tang and Yuxiao Dong},
booktitle={Thirty-seventh Conference on Neural Information Processing Systems},
year={2023},
url={https://openreview.net/forum?id=JVzeOYEx6d}
}

@inproceedings{esser2024scaling,
title={Scaling Rectified Flow Transformers for High-Resolution Image Synthesis},
author={Patrick Esser and Sumith Kulal and Andreas Blattmann and Rahim Entezari and Jonas M{\"u}ller and Harry Saini and Yam Levi and Dominik Lorenz and Axel Sauer and Frederic Boesel and Dustin Podell and Tim Dockhorn and Zion English and Robin Rombach},
booktitle={Forty-first International Conference on Machine Learning},
year={2024},
url={https://openreview.net/forum?id=FPnUhsQJ5B}
}

@misc{li2026mixgrpounlockingflowbasedgrpo,
      title={{MixGRPO}: Unlocking Flow-based {GRPO} Efficiency with Mixed {ODE-SDE}},
      author={Junzhe Li and Yutao Cui and Tao Huang and Yinping Ma and Chun Fan and Yiming Cheng and Miles Yang and Zhao Zhong and Liefeng Bo},
      year={2026},
      eprint={2507.21802},
      archivePrefix={arXiv},
      primaryClass={cs.AI},
      url={https://arxiv.org/abs/2507.21802},
}

@inproceedings{li2025branchgrpostableefficientgrpo,
title={Branch{GRPO}: Stable and Efficient {GRPO} with Structured Branching in Diffusion Models},
author={Yuming Li and Yikai Wang and Yuying Zhu and Zhongyu Zhao and Ming Lu and Qi She and Shanghang Zhang},
booktitle={The Fourteenth International Conference on Learning Representations},
year={2026},
url={https://openreview.net/forum?id=T2nP2IQasd}
}

@article{choi2026rethinking,
  title={Rethinking the design space of reinforcement learning for diffusion models: On the importance of likelihood estimation beyond loss design},
  author={Choi, Jaemoo and Zhu, Yuchen and Guo, Wei and Molodyk, Petr and Yuan, Bo and Bai, Jinbin and Xin, Yi and Tao, Molei and Chen, Yongxin},
  journal={arXiv preprint arXiv:2602.04663},
  year={2026}
}

@misc{bergmeister2026reinforceadjointmatchingscaling,
      title={Reinforce Adjoint Matching: Scaling {RL} Post-Training of Diffusion and Flow-Matching Models},
      author={Andreas Bergmeister and Stefanie Jegelka and Nikolas N{\"u}sken and Carles Domingo-Enrich and Jakiw Pidstrigach},
      year={2026},
      eprint={2605.10759},
      archivePrefix={arXiv},
      primaryClass={cs.LG},
      url={https://arxiv.org/abs/2605.10759},
}

@inproceedings{huang2024vbench,
    author    = {Huang, Ziqi and He, Yinan and Yu, Jiashuo and Zhang, Fan and Si, Chenyang and Jiang, Yuming and Zhang, Yuanhan and Wu, Tianxing and Jin, Qingyang and Chanpaisit, Nattapol and Wang, Yaohui and Chen, Xinyuan and Wang, Limin and Lin, Dahua and Qiao, Yu and Liu, Ziwei},
    title     = {{VBench}: Comprehensive Benchmark Suite for Video Generative Models},
    booktitle = {Proceedings of the IEEE/CVF Conference on Computer Vision and Pattern Recognition (CVPR)},
    month     = {June},
    year      = {2024},
    pages     = {21807-21818}
}

@article{liu2025videoalign,
title={Improving Video Generation with Human Feedback},
author={Jie Liu and Gongye Liu and Jiajun Liang and Ziyang Yuan and Xiaokun Liu and Mingwu Zheng and Xiele Wu and Qiulin Wang and Menghan Xia and Xintao Wang and Xiaohong Liu and Fei Yang and Pengfei Wan and Di Zhang and Kun Gai and Yujiu Yang and Wanli Ouyang},
booktitle={The Thirty-ninth Annual Conference on Neural Information Processing Systems},
year={2025},
url={https://openreview.net/forum?id=nHkg4yc7SP}
}

@inproceedings{ma2025hpsv3,
    author    = {Ma, Yuhang and Wu, Xiaoshi and Sun, Keqiang and Li, Hongsheng},
    title     = {{HPSv3}: Towards Wide-Spectrum Human Preference Score},
    booktitle = {Proceedings of the IEEE/CVF International Conference on Computer Vision (ICCV)},
    month     = {October},
    year      = {2025},
    pages     = {15086-15095}
}

@inproceedings{lu2022dpmsolver,
      title={DPM-Solver: A Fast ODE Solver for Diffusion Probabilistic Model Sampling in Around 10 Steps},
      author={Lu, Cheng and Zhou, Yuhao and Bao, Fan and Chen, Jianfei and Li, Chongxuan and Zhu, Jun},
      booktitle={Advances in Neural Information Processing Systems (NeurIPS)},
      year={2022},
      eprint={2206.00927},
      archivePrefix={arXiv},
      primaryClass={cs.LG},
      url={https://arxiv.org/abs/2206.00927},
}

@inproceedings{teed2020raft,
  title     = {{RAFT}: Recurrent All-Pairs Field Transforms for Optical Flow},
  author    = {Teed, Zachary and Deng, Jia},
  booktitle = {European Conference on Computer Vision (ECCV)},
  year      = {2020},
}

@article{huang2025selfforcing,
  title={Self Forcing: Bridging the Train-Test Gap in Autoregressive Video Diffusion},
  author={Huang, Xun and Li, Zhengqi and He, Guande and Zhou, Mingyuan and Shechtman, Eli},
  journal={arXiv preprint arXiv:2506.08009},
  year={2025}
}

@inproceedings{
  zhang2023fast,
  title={Fast Sampling of Diffusion Models with Exponential Integrator},
  author={Qinsheng Zhang and Yongxin Chen},
  booktitle={International Conference on Learning Representations (ICLR)},
  year={2023},
  url={https://openreview.net/forum?id=Loek7hfb46P}
}

@inproceedings{zhang2023gddim,
title={g{DDIM}: Generalized denoising diffusion implicit models},
author={Qinsheng Zhang and Molei Tao and Yongxin Chen},
booktitle={The Eleventh International Conference on Learning Representations },
year={2023},
url={https://openreview.net/forum?id=1hKE9qjvz-}
}

@misc{wan2026diffusionart,
  title         = {{DiffusionART}: Efficient, Stable and Scalable Reinforcement of Diffusion Models},
  author        = {Wan, Zhenglin and Chen, Jiayu and Zhang, Zhengfeiyang and Zhou, Pengfei and Zhao, Wangbo and Kong, Fangyuan and Wan, Pengfei and Gai, Kun and You, Yang},
  year          = {2026},
  eprint        = {2610.12572},
  archivePrefix = {arXiv},
  primaryClass  = {cs.LG},
  url           = {https://arxiv.org/abs/2610.12572}
}

@misc{liu2026guidancenft,
  title         = {{GuidanceNFT}: {NFT}-Based Reward Fine-Tuning of Guided Diffusion Models},
  author        = {Liu, Jiayin and Li, Zeyu Michael and Qian, Bingshuo and Cheng, Xiang},
  year          = {2026},
  eprint        = {2610.15856},
  archivePrefix = {arXiv},
  primaryClass  = {cs.LG},
  url           = {https://arxiv.org/abs/2610.15856}
}

@misc{shin2026efficient,
  title         = {Efficient Adjoint Matching for Fine-tuning Diffusion Models},
  author        = {Shin, Jeongwoo and Shin, Dongsoo and Zhu, Yuchen and Guo, Wei and Chen, Yongxin and Lee, Joonseok and Choi, Jaewoong and Choi, Jaemoo},
  year          = {2026},
  eprint        = {2605.11480},
  archivePrefix = {arXiv},
  primaryClass  = {cs.LG},
  url           = {https://arxiv.org/abs/2605.11480},
  note          = {NeurIPS 2026 (Spotlight)}
}

@misc{zhou2026onpolicy,
  title         = {On-Policy Self-Distillation in Diffusion Models},
  author        = {Zhou, Wei and Zhu, Xiongwei and Kong, Lingdong and Chen, Bo and Zhang, Lei and Liang, Yongyuan and Hou, Xiaoxia and Tian, Ye and Sun, Xian and Wang, Yingshuo and Li, Linfeng and Wu, Shengqiong and Qu, Leigang and Li, Feng and Liu, Wei and McAuley, Julian and Chua, Tat-Seng},
  year          = {2026},
  eprint        = {2608.24646},
  archivePrefix = {arXiv},
  primaryClass  = {cs.CV},
  url           = {https://arxiv.org/abs/2608.24646}
}

@misc{mammadov2026wtf,
  title         = {{WTF?!} Simulation-Free Reinforcement Learning with {Wasserstein}-Tilted Flow Maps},
  author        = {Mammadov, Abbas and Huang, Jerry Y. and Lin, Justin and Kaushik, Partha and Shah, Sheel and Nair, Kartik and Teh, Yee Whye and Boffi, Nicholas M.},
  year          = {2026},
  eprint        = {2609.27033},
  archivePrefix = {arXiv},
  primaryClass  = {cs.LG},
  url           = {https://arxiv.org/abs/2609.27033},
  note          = {NeurIPS 2026 (Spotlight)}
}

@misc{li2026flowmap,
  title         = {{Flow-Map GRPO}: Reinforcement Learning for Few-Step Flow-Map Generators via Anchored Stochastic Composition},
  author        = {Li, Zhiqi and Zhang, Wen and Zhu, Bo},
  year          = {2026},
  eprint        = {2607.00535},
  archivePrefix = {arXiv},
  primaryClass  = {cs.LG},
  url           = {https://arxiv.org/abs/2607.00535}
}

@misc{jiang2025distribution,
  title         = {Distribution Matching Distillation Meets Reinforcement Learning},
  author        = {Jiang, Dengyang and Liu, Dongyang and Wang, Zanyi and Wu, Qilong and Li, Liuzhuozheng and Li, Hengzhuang and Jin, Xin and Liu, David and Lu, Changsheng and Li, Zhen and Zhang, Bo and Wang, Mengmeng and Hoi, Steven and Gao, Peng and Yang, Harry},
  year          = {2025},
  eprint        = {2511.13649},
  archivePrefix = {arXiv},
  primaryClass  = {cs.CV},
  url           = {https://arxiv.org/abs/2511.13649},
  note          = {ECCV 2026}
}

@misc{huang2026reinforcing,
  title         = {Reinforcing Few-step Generators via Reward-Tilted Distribution Matching},
  author        = {Huang, Yushi and Zhou, Xiangxin and Wang, Ruoyu and Zhang, Chi and Zhang, Jun and Pang, Tianyu},
  year          = {2026},
  eprint        = {2605.26108},
  archivePrefix = {arXiv},
  primaryClass  = {cs.CV},
  url           = {https://arxiv.org/abs/2605.26108}
}

@misc{shin2026noisespace,
  title         = {Noise-Space Reward Alignment for Few-Step Generative Models},
  author        = {Shin, Woocheol and Yun, Taeyoung and Sung, Jiwon and Kang, Hyeongyu and Park, Jeongmin and Lee, Jaewoo and Sim, Kyuil and Kim, Dohyun and He, Yutong and Park, Jinkyoo},
  year          = {2026},
  eprint        = {2610.21125},
  archivePrefix = {arXiv},
  primaryClass  = {cs.LG},
  url           = {https://arxiv.org/abs/2610.21125}
}

@misc{kim2026gradientfree,
  title         = {Gradient-Free Noise Optimization for Reward Alignment in Generative Models},
  author        = {Kim, Jeongsol and Kim, Hongeun and Wang, Jian and Ye, Jong Chul},
  year          = {2026},
  eprint        = {2605.11347},
  archivePrefix = {arXiv},
  primaryClass  = {cs.LG},
  url           = {https://arxiv.org/abs/2605.11347}
}

@misc{choi2026scaling,
  title         = {Scaling Reinforcement Learning for Diffusion Models via Velocity Matching},
  author        = {Choi, Jaemoo and Guo, Wei and Zhu, Yuchen and Vahdat, Arash and Tao, Molei and Berner, Julius and Chen, Yongxin},
  year          = {2026},
  eprint        = {2608.23664},
  archivePrefix = {arXiv},
  primaryClass  = {cs.CV},
  url           = {https://arxiv.org/abs/2608.23664}
}

@misc{ge2025senseflow,
  title         = {{SenseFlow}: Scaling Distribution Matching for Flow-based Text-to-Image Distillation},
  author        = {Ge, Xingtong and Zhang, Xin and Xu, Tongda and Zhang, Yi and Zhang, Xinjie and Wang, Yan and Zhang, Jun},
  year          = {2025},
  eprint        = {2506.00523},
  archivePrefix = {arXiv},
  primaryClass  = {cs.CV},
  url           = {https://arxiv.org/abs/2506.00523},
  note          = {ICLR 2026}
}

@misc{huang2026meanflownft,
  title         = {{MeanFlowNFT}: Bringing Forward-Process {RL} to Average-Velocity Generators},
  author        = {Huang, Yushi and Zhou, Xiangxin and Zhang, Jun and Bo, Liefeng and Pang, Tianyu},
  year          = {2026},
  eprint        = {2607.15273},
  archivePrefix = {arXiv},
  primaryClass  = {cs.CV},
  url           = {https://arxiv.org/abs/2607.15273}
}

@misc{sabour2025align,
  title         = {{Align Your Flow}: Scaling Continuous-Time Flow Map Distillation},
  author        = {Sabour, Amirmojtaba and Fidler, Sanja and Kreis, Karsten},
  year          = {2025},
  eprint        = {2506.14603},
  archivePrefix = {arXiv},
  primaryClass  = {cs.CV},
  url           = {https://arxiv.org/abs/2506.14603}
}

@misc{boffi2024flow,
  title         = {Flow map matching with stochastic interpolants: A mathematical framework for consistency models},
  author        = {Boffi, Nicholas M. and Albergo, Michael S. and Vanden-Eijnden, Eric},
  year          = {2024},
  eprint        = {2406.07507},
  archivePrefix = {arXiv},
  primaryClass  = {cs.LG},
  url           = {https://arxiv.org/abs/2406.07507}
}

@misc{geng2025mean,
  title         = {Mean Flows for One-step Generative Modeling},
  author        = {Geng, Zhengyang and Deng, Mingyang and Bai, Xingjian and Kolter, J. Zico and He, Kaiming},
  year          = {2025},
  eprint        = {2505.13447},
  archivePrefix = {arXiv},
  primaryClass  = {cs.LG},
  url           = {https://arxiv.org/abs/2505.13447}
}

@misc{clark2023directly,
  title         = {Directly Fine-Tuning Diffusion Models on Differentiable Rewards},
  author        = {Clark, Kevin and Vicol, Paul and Swersky, Kevin and Fleet, David J},
  year          = {2023},
  eprint        = {2309.17400},
  archivePrefix = {arXiv},
  primaryClass  = {cs.CV},
  url           = {https://arxiv.org/abs/2309.17400},
  note          = {ICLR 2024}
}

@misc{yin2023onestep,
  title         = {One-step Diffusion with Distribution Matching Distillation},
  author        = {Yin, Tianwei and Gharbi, Micha{\"e}l and Zhang, Richard and Shechtman, Eli and Durand, Fredo and Freeman, William T. and Park, Taesung},
  year          = {2023},
  eprint        = {2311.18828},
  archivePrefix = {arXiv},
  primaryClass  = {cs.CV},
  url           = {https://arxiv.org/abs/2311.18828},
  note          = {CVPR 2024}
}

@misc{yin2024improved,
  title         = {Improved Distribution Matching Distillation for Fast Image Synthesis},
  author        = {Yin, Tianwei and Gharbi, Micha{\"e}l and Park, Taesung and Zhang, Richard and Shechtman, Eli and Durand, Fredo and Freeman, William T.},
  year          = {2024},
  eprint        = {2405.14867},
  archivePrefix = {arXiv},
  primaryClass  = {cs.CV},
  url           = {https://arxiv.org/abs/2405.14867}
}

@misc{ho2022classifierfree,
  title         = {Classifier-Free Diffusion Guidance},
  author        = {Ho, Jonathan and Salimans, Tim},
  year          = {2022},
  eprint        = {2207.12598},
  archivePrefix = {arXiv},
  primaryClass  = {cs.LG},
  url           = {https://arxiv.org/abs/2207.12598},
  note          = {A short version appeared in the NeurIPS 2021 Workshop on Deep Generative Models and Downstream Applications}
}

@misc{friedman2022vendi,
  title         = {The {Vendi} Score: A Diversity Evaluation Metric for Machine Learning},
  author        = {Friedman, Dan and Dieng, Adji Bousso},
  year          = {2022},
  eprint        = {2210.02410},
  archivePrefix = {arXiv},
  primaryClass  = {cs.LG},
  url           = {https://arxiv.org/abs/2210.02410}
}

@misc{oquab2023dinov2,
  title         = {{DINOv2}: Learning Robust Visual Features without Supervision},
  author        = {Oquab, Maxime and Darcet, Timoth{\'e}e and Moutakanni, Th{\'e}o and Vo, Huy and Szafraniec, Marc and Khalidov, Vasil and Fernandez, Pierre and Haziza, Daniel and Massa, Francisco and El-Nouby, Alaaeldin and Assran, Mahmoud and Ballas, Nicolas and Galuba, Wojciech and Howes, Russell and Huang, Po-Yao and Li, Shang-Wen and Misra, Ishan and Rabbat, Michael and Sharma, Vasu and Synnaeve, Gabriel and Xu, Hu and Jegou, Herv{\'e} and Mairal, Julien and Labatut, Patrick and Joulin, Armand and Bojanowski, Piotr},
  year          = {2023},
  eprint        = {2304.07193},
  archivePrefix = {arXiv},
  primaryClass  = {cs.CV},
  url           = {https://arxiv.org/abs/2304.07193}
}

@misc{radford2021learning,
  title         = {Learning Transferable Visual Models From Natural Language Supervision},
  author        = {Radford, Alec and Kim, Jong Wook and Hallacy, Chris and Ramesh, Aditya and Goh, Gabriel and Agarwal, Sandhini and Sastry, Girish and Askell, Amanda and Mishkin, Pamela and Clark, Jack and Krueger, Gretchen and Sutskever, Ilya},
  year          = {2021},
  eprint        = {2103.00020},
  archivePrefix = {arXiv},
  primaryClass  = {cs.CV},
  url           = {https://arxiv.org/abs/2103.00020}
}

@misc{boffi2025how,
  title         = {How to build a consistency model: Learning flow maps via self-distillation},
  author        = {Boffi, Nicholas M. and Albergo, Michael S. and Vanden-Eijnden, Eric},
  year          = {2025},
  eprint        = {2505.18825},
  archivePrefix = {arXiv},
  primaryClass  = {cs.LG},
  url           = {https://arxiv.org/abs/2505.18825},
  note          = {NeurIPS 2025}
}

@misc{wu2023hpsv2,
  title         = {Human Preference Score v2: A Solid Benchmark for Evaluating Human Preferences of Text-to-Image Synthesis},
  author        = {Wu, Xiaoshi and Hao, Yiming and Sun, Keqiang and Chen, Yixiong and Zhu, Feng and Zhao, Rui and Li, Hongsheng},
  year          = {2023},
  eprint        = {2306.09341},
  archivePrefix = {arXiv},
  primaryClass  = {cs.CV},
  url           = {https://arxiv.org/abs/2306.09341}
}

@inproceedings{kynkaanniemi2019improved,
title={Improved Precision and Recall Metric for Assessing Generative Models},
author={Tuomas Kynk{\"a}{\"a}nniemi and Tero Karras and Samuli Laine and Jaakko Lehtinen and Timo Aila},
booktitle={Advances in Neural Information Processing Systems},
year={2019}
}

@inproceedings{naeem2020reliable,
title={Reliable Fidelity and Diversity Metrics for Generative Models},
author={Muhammad Ferjad Naeem and Seong Joon Oh and Youngjung Uh and Yunjey Choi and Jaejun Yoo},
booktitle={Proceedings of the 37th International Conference on Machine Learning},
year={2020}
}

@misc{bai2026optimizing,
  title         = {Optimizing Few-Step Generation with Adaptive Matching Distillation},
  author        = {Bai, Lichen and Zhou, Zikai and Shao, Shitong and Zhong, Wenliang and Yang, Shuo and Chen, Shuo and Chen, Bojun and Xie, Zeke},
  year          = {2026},
  eprint        = {2602.07345},
  archivePrefix = {arXiv},
  primaryClass  = {cs.CV},
  url           = {https://arxiv.org/abs/2602.07345}
}

@misc{xiu2026reinforcing,
  title         = {Reinforcing Few-Step Diffusion Models via Shadow Posterior Matching},
  author        = {Xiu, Jingqiao and Li, Yicong},
  year          = {2026},
  eprint        = {2611.25998},
  archivePrefix = {arXiv},
  primaryClass  = {cs.LG},
  url           = {https://arxiv.org/abs/2611.25998}
}

@misc{zhou2026risedmd,
  title         = {{RISE-DMD}: Reward-Improved Self-Evolving Distribution Matching Distillation for Black-Box Reward Optimization},
  author        = {Zhou, Yixiang and Zhao, An and Liu, Xuanyi and Li, Zejian and Xu, Yuxiang and Zhu, Qi and Peng, Sida and Zhu, Lanyun and Chen, Tianrun and Ji, Deyi},
  year          = {2026},
  eprint        = {2612.01483},
  archivePrefix = {arXiv},
  primaryClass  = {cs.LG},
  url           = {https://arxiv.org/abs/2612.01483}
}

@misc{yao2026flashvsr,
  title         = {{FlashVSR+}: Efficient Video Super-Resolution via Hybrid Attention and Reward-Yield Distribution Matching},
  author        = {Yao, Ruchang and Guo, Shi and Zhuang, Junhao and Yao, Mingde and Cai, Xin and Zhan, Jiahao and Fu, Bin and Chen, Xinyuan and Qiao, Yu and Xue, Tianfan},
  year          = {2026},
  eprint        = {2610.17552},
  archivePrefix = {arXiv},
  primaryClass  = {cs.CV},
  url           = {https://arxiv.org/abs/2610.17552}
}

@misc{cheng2026diffusionpond,
  title         = {{DiffusionPOND}: Scalable and Online Reinforcement Learning for Few-step Diffusion Models},
  author        = {Cheng, Zhenglin and Sun, Peng and Xie, Jun and Liu, Jiacheng and Liu, Jiaming and Wang, Jiaqi and Lin, Tao},
  year          = {2026},
  eprint        = {2612.03900},
  archivePrefix = {arXiv},
  primaryClass  = {cs.LG},
  url           = {https://arxiv.org/abs/2612.03900}
}

@misc{luo2026itdm,
  title         = {Reinforcing Diffusion Models by Instantaneous Trajectory Distribution Matching},
  author        = {Luo, Yihong},
  year          = {2026},
  eprint        = {2611.30986},
  archivePrefix = {arXiv},
  primaryClass  = {cs.LG},
  url           = {https://arxiv.org/abs/2611.30986}
}

@misc{wang2026diffusionrvge,
  title         = {{DiffusionRVGE}: Reinforcement Learning via Regression-Based Value Gradient Estimation},
  author        = {Wang, Jiayuan and Pang, Tongyao},
  year          = {2026},
  eprint        = {2610.22973},
  archivePrefix = {arXiv},
  primaryClass  = {cs.AI},
  url           = {https://arxiv.org/abs/2610.22973}
}

@misc{marek2026score,
  title         = {Score Centering Stabilizes Off-policy Reinforcement Learning},
  author        = {Marek, Martin and Ryabinin, Max},
  year          = {2026},
  eprint        = {2609.20807},
  archivePrefix = {arXiv},
  primaryClass  = {cs.LG},
  url           = {https://arxiv.org/abs/2609.20807}
}
